\documentclass{article}

\usepackage{microtype}
\usepackage{graphicx}
\usepackage{booktabs}
\usepackage{amsmath}
\usepackage{amssymb}
\usepackage{mathtools}
\usepackage{multirow}
\usepackage{tabularx}
\usepackage{xcolor}
\usepackage{colortbl}
\usepackage{placeins}

\definecolor{auditink}{HTML}{214E61}
\definecolor{auditmuted}{HTML}{455D69}
\newcommand{\auditdelta}[1]{\textcolor{auditink}{\ensuremath{\mathbf{#1}}}}
\newcommand{\apphi}[1]{\textcolor{auditink}{\textbf{#1}}}
\newcommand{\apppanel}[2]{\multicolumn{#1}{@{}l}{\textbf{#2}}\\[1pt]}

\newcommand{\fastrua}{Fast-RUA}
\newcommand{\captain}{\textsc{CaPtain-4B}}
\newcommand{\anchorpreempt}{Anchor Preemption}

\usepackage{algorithm}
\usepackage{algorithmic}

\let\origaddcontentsline\addcontentsline
\usepackage[preprint]{icml2027}
\let\addcontentsline\origaddcontentsline
\usepackage[bookmarks=true,bookmarksopen=true,bookmarksnumbered=true,pdfpagemode=UseOutlines,colorlinks=true]{hyperref}
\usepackage{bookmark}
\definecolor{mydarkblue}{rgb}{0,0.08,0.45}
\hypersetup{pdftitle={When Should Robot-Use Agents Forget?},pdfauthor={Yi Zhang, Linseng Zhang, Xiqiao Xiong, Xiang Fan, Hongwei Du},pdfborder=0 0 0,linkcolor=mydarkblue,citecolor=mydarkblue,filecolor=mydarkblue,urlcolor=mydarkblue}
\icmltitlerunning{When Should Robot-Use Agents Forget?}

\begin{document}

\twocolumn[
\icmltitle{When Should Robot-Use Agents Forget?}

\icmlsetsymbol{equal}{*}

\begin{icmlauthorlist}
\icmlauthor{Yi Zhang}{hitsz,equal}
\icmlauthor{Linseng Zhang}{hitsz,equal}
\icmlauthor{Xiqiao Xiong}{ustc}
\icmlauthor{Xiang Fan}{hitsz}
\icmlauthor{Hongwei Du}{hitsz}
\end{icmlauthorlist}

\icmlaffiliation{hitsz}{Harbin Institute of Technology, Shenzhen, China}
\icmlaffiliation{ustc}{University of Science and Technology of China, Hefei, China}
\icmlcorrespondingauthor{Hongwei Du}{hwdu@hit.edu.cn}

\icmlkeywords{Embodied Agents, Vision-Language Models, Dialogue Memory, Causal Intervention, Visual Verification}

\vskip 0.12in
{\centering
  \includegraphics[width=\textwidth]{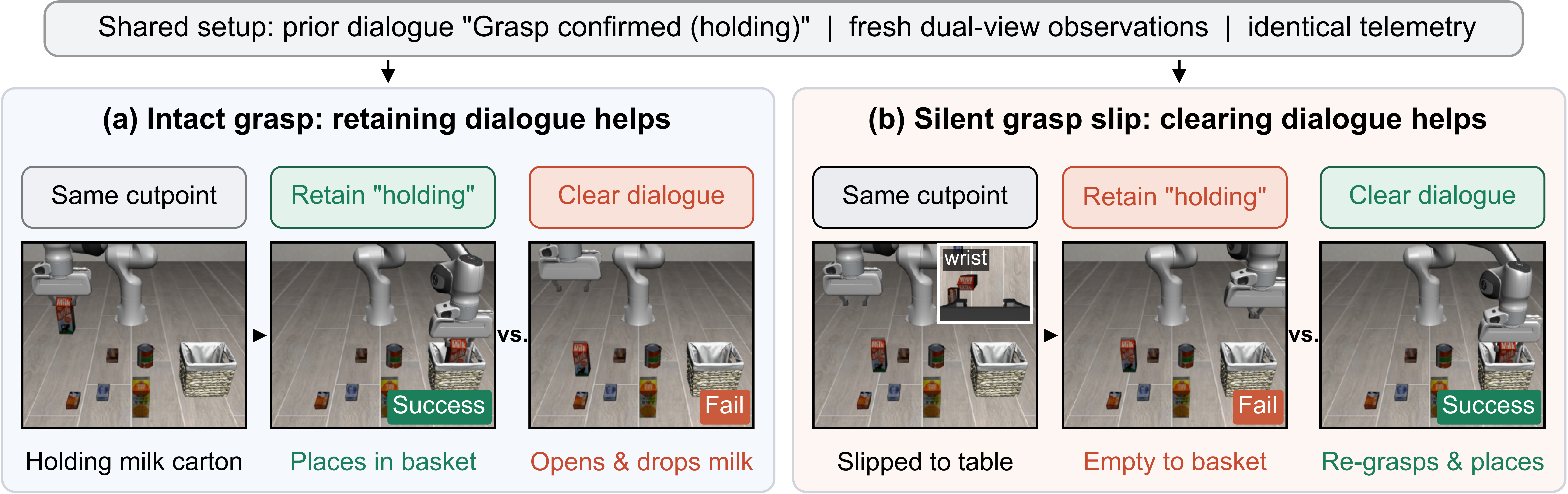}
  \vskip -0.06in
  \captionof{figure}{\textbf{The dialogue-memory dilemma in robot-use agents.} Under identical prior dialogue (\emph{``Grasp confirmed (holding)''}), refreshed cameras, and public telemetry, dialogue history flips from helpful to harmful after a slip. \textbf{(a)~Intact grasp:} retaining dialogue completes placement, whereas clearing drops the milk carton. \textbf{(b)~Silent slip:} retaining dialogue drives an empty gripper to the basket, whereas clearing enables re-grasping.}
  \label{fig:reversal}
\par}
\vskip 0.09in
]

\printAffiliationsAndNotice{\icmlEqualContribution}


\begin{abstract}
Robot-use agents rely on dialogue history to track task progress, yet when the physical state changes mid-task, outdated dialogue contradicts reality and can hurt execution. Using grasp validity as a clean testbed to isolate when dialogue helps or hurts, we introduce \textbf{counterfactual post-grasp branching}, comparing retained versus cleared dialogue from identical states and fresh cameras when a grasp holds or slips. On a balanced mix of physics-driven slips and intact holds for our primary robot-use policy, clearing dialogue changes overall success by just $1.15$ percentage points, masking a \textbf{44.3-point gain} after slips and a \textbf{42.0-point loss} on intact grasps. Across model scales and agent families, clearing stale dialogue improves pooled slip recovery for each evaluated policy, while its cost on intact grasps varies widely. Diagnostics reveal three mechanisms: retained dialogue keeps agents following \textbf{stale plans} instead of restarting from fresh views, \textbf{biases visual checks} toward holding despite informative frozen vision, and \textbf{drains step budgets} when clearing is delayed. Guided by these findings, \textbf{\mbox{Anchor} Preemption} uses frozen vision to halt motion and clear stale dialogue mid-move, raising closed-loop task success on scheduled slip episodes from \textbf{12.1\% to 64.3\%}. Its Pure-Visual variant transfers zero-shot across larger model scales and distinct agent families without policy retraining. Auditing toolkit: \url{https://github.com/yikise/RUA-Forget}.
\end{abstract}

\section{Introduction}
\label{sec:intro}

Multi-turn robot-use agents (RUAs) combine vision-language models (VLMs) with code or tool execution to observe scenes through cameras, track subgoals, and manipulate objects \citep{liang2023code,singh2023progprompt,yao2023react,chu2026openrua,tang2026pear,fastrua2026,wang2026justrua,li2026neso}. Unlike visuomotor policies \citep{brohan2022rt1,brohan2023rt2,kim2024openvla,team2024octo,black2024pi0} and hierarchical controllers \citep{shi2025hirobot}, RUAs maintain a persistent conversation into which the agent appends observations, plans, and execution receipts across turns. This conversational record helps the agent remember object locations and build on completed subgoals. Physical environments, however, can change mid-task when a receptacle moves or a grasped object slips from a closed gripper. Earlier dialogue then remains in context even after it no longer reflects the current physical state.

To keep prompts compact over long horizons, many RUA harnesses compress earlier camera images while preserving structured execution records and milestone records such as confirmed grasps \citep{liu2026phycoder,fastrua2026,si2026pyrua,zhang2026turborua}. When the physical state stays intact, this textual history supports multi-step continuity. Once it changes, acting on outdated records can send an empty gripper toward the goal or open it over a former receptacle location. Existing dynamic benchmarks perturb physical scenes without jointly intervening on dialogue history \citep{liberomax2026} or focus on observation latency \citep{ruabench2026}, while recent architectures emphasize external spatial maps \citep{sun2026unimapx}. Overall task success alone cannot tell whether dialogue history helped or hurt. Even directly comparing average success with and without history can conceal large effects when clearing helps in some physical states while hurting in others.

To isolate these opposing effects on a clear physical milestone, we introduce \textbf{counterfactual post-grasp branching} (Figure~\ref{fig:reversal}). From each eligible post-grasp prefix, we create four parallel continuations by independently varying whether the object silently slips or stays intact and whether the agent retains or clears its dialogue history. Within each physical state, both branches share the exact same simulator state, workspace, fresh camera views, and remaining step budget. On our primary simulated manipulation policy under physics-driven drops, clearing dialogue substantially improves recovery after slips while sharply lowering completion on intact grasps. Across a balanced mix of both states, these large opposing effects nearly cancel in overall success.

Clearing dialogue after a slip improves pooled recovery across every evaluated model scale, physical drop regime, and RUA family \citep{fastrua2026,fan2026captain}. Its cost on intact grasps, however, varies widely across agents. Even when evaluated with equal weights over shared tasks, intact clearing losses differ sharply across agent families, suggesting differences in how agents resume ongoing manipulation without dialogue history. This recovery benefit extends beyond grasp slips: under mid-task object and receptacle relocations \citep{liberomax2026}, clearing outdated dialogue similarly improves completion across model scales.

Why do agents continue executing a stale action plan even after receiving fresh camera observations that clearly show empty fingers? Our audit reveals three complementary findings. First, dialogue history steers whether an agent continues an existing plan or restarts from current observations. Agents retaining history often carry an empty closed gripper toward the goal, and in controlled prompt edits even explicit slip warnings leave this persistence largely intact. Clearing history prompts re-observation across agents, yet some policies still release a held object early while others adjust their actions to the true grasp state. Second, prior dialogue biases prompted visual checks toward reporting a held object even when frozen visual features still distinguish held from dropped grasps. Third, delayed clearing leaves less budget for recovery. Restoring the control steps spent on empty-gripper motion recovers most of the lost performance.

These findings directly motivate a lightweight online intervention, \textbf{\anchorpreempt{}}, that requires no policy retraining. During motion, the controller compares current frozen visual features against those captured when the grasp was confirmed. Upon detecting a likely slip, it halts execution and clears outdated dialogue before further motion drains the step budget. This targeted intervention substantially improves closed-loop slip recovery while keeping disruption on intact tasks low, and transfers zero-shot across model scales and agent families without threshold recalibration. Our main contributions are threefold:
\begin{itemize}\setlength{\itemsep}{1pt}\setlength{\parskip}{0pt}\setlength{\topsep}{2pt}
  \item \textbf{Counterfactual memory auditing.} We introduce a four-way post-grasp branching protocol to isolate the state-dependent value of dialogue history, paired with an open-source toolkit providing CPU reproduction of core audit statistics and modular interfaces for auditing new policies.
  \item \textbf{Empirical discoveries and diagnostics.} We uncover large opposing memory effects hidden by aggregate success, document how intact forgetting costs vary across agent families, and provide behavioral, visual, and temporal diagnostics linked to recovery failures.
  \item \textbf{Selective forgetting during execution.} We translate these diagnostics into \anchorpreempt{}, demonstrating that timely visually triggered clearing improves closed-loop recovery and transfers across scales and agent families without policy retraining.
\end{itemize}

\section{When Does Dialogue Help or Hurt?}
\label{sec:reversal}
\label{sec:setup}

Measuring whether dialogue history helps or hurts requires separating conversational memory from task difficulty, physical state, and observation freshness. We first introduce a general four-way counterfactual audit from shared post-grasp prefixes, then instantiate it across RUA families and physical drop regimes to isolate opposing memory effects hidden by aggregate success.

\subsection{Counterfactual Post-Grasp Branching}
\label{sec:branching_setup}

In a multi-turn RUA rollout, the agent maintains a conversational history alongside a live execution state and finite step budget. Confirmed grasps provide a clean counterfactual testbed because grasp validity is physically unambiguous while prior dialogue explicitly records the grasp milestone, which can either remain valid or silently turn false when the object slips. To isolate the effect of dialogue history without changing task difficulty or observation freshness, we deterministically qualify a post-grasp cutpoint $t^\star$ on a native rollout (Algorithm~\ref{alg:audit} and Appendix~\ref{app:protocol}) and fork four paired continuations from the exact same prior execution prefix:
\begin{itemize}\setlength{\itemsep}{1pt}\setlength{\parskip}{0pt}\setlength{\topsep}{2pt}
  \item \textbf{Dropped vs.\ Intact grasp.} In the \emph{Dropped} branch, we apply the designated drop protocol (Appendix Table~\ref{tab:app_phys_replay}) while robot joints, gripper width, and public telemetry remain byte-identical at $t^\star$. In the \emph{Intact} branch, the grasp remains secure.
  \item \textbf{Retain vs.\ Clear dialogue.} Within each physical state, both branches start from the identical simulator state, execution workspace, remaining step budget, decoding schedule, and freshly captured observation card containing new dual-view images and telemetry. \emph{Retain} keeps prior dialogue turns; \emph{Clear} discards prior turns while keeping the system and task prompts.
\end{itemize}

Let $Y \in \{0,1\}$ denote terminal task success, with expectations taken over a policy's eligible post-grasp prefixes. Our audit measures three complementary quantities in percentage points (pp). First, the conditional clearing effects isolate the value of forgetting in each physical state,
\begin{align}
  \Delta_{\text{drop}} &= 100\,\mathbb{E}[Y_{\text{drop},\text{clear}} - Y_{\text{drop},\text{retain}}], \\
  \Delta_{\text{intact}} &= 100\,\mathbb{E}[Y_{\text{intact},\text{clear}} - Y_{\text{intact},\text{retain}}],
\end{align}
where a two-sided \emph{sign reversal} requires opposite conditional signs ($\Delta_{\text{drop}} > 0$ and $\Delta_{\text{intact}} < 0$). Second, for any slip proportion $p \in [0,1]$, the aggregate clearing effect measures the average change in task success under unconditional clearing relative to retaining dialogue,
\begin{align}
  \Delta_{\text{agg}}(p) &= p\,\Delta_{\text{drop}} + (1 - p)\,\Delta_{\text{intact}}, \\
  \bar{\Delta}_{\text{agg}} &= \tfrac{1}{2}(\Delta_{\text{drop}} + \Delta_{\text{intact}}).
\end{align}

Third, the interaction effect $\tau = \Delta_{\text{drop}} - \Delta_{\text{intact}}$ captures how strongly physical state shifts the value of clearing; since $\Delta_{\text{agg}}(p) = \Delta_{\text{intact}} + p\tau$, $\tau$ directly governs how sensitive any aggregate evaluation is to the underlying slip rate $p$. Because $\bar{\Delta}_{\text{agg}}$ averages the two conditional effects whereas $\tau$ subtracts them, large opposing effects can nearly cancel in aggregate success, while a positive $\tau$ alone does not establish a two-sided sign reversal. At the individual-prefix level, a \emph{strict four-cell reversal} occurs when the same prefix fails under Dropped+Retain and Intact+Clear yet succeeds under Dropped+Clear and Intact+Retain.

\subsection{Evaluation Setting}
\label{sec:eval_setting}

\paragraph{Agents and environments.}
We instantiate the audit on two multi-turn code-executing RUA families, \fastrua{} \citep{fastrua2026} and \captain{} \citep{fan2026captain}, across all four LIBERO suites on robosuite and MuJoCo \citep{todorov2012mujoco,zhu2020robosuite,liu2023libero}. At each turn, the agent receives synchronized external and wrist RGB images with public telemetry (end-effector pose, gripper width, and a holding flag) and executes code in a persistent workspace. Within \fastrua{}, we evaluate off-the-shelf supervised fine-tuning (SFT) and reinforcement-learning (RL) checkpoints across model scales together with dedicated \textsc{4B-RL} policies trained under dynamic object relocations (full RL training details in Appendix~\ref{app:splits}).

\paragraph{Cohorts and physical drop regimes.}
Strict initial-state splits separate development and training cohorts from held-out evaluation blocks for our trained \textsc{4B-RL} policies, while off-the-shelf checkpoints are audited on fixed state blocks without tuning (Appendix~\ref{app:splits}). Alongside standard tabletop settling, we test far-displaced drops and gravity-driven moving MuJoCo drops that release the object during active transport. Under strict collision and visibility qualification, standard cutpoints concentrate at grasp confirmation, whereas moving-physics drops inject slips after motion begins so that post-slip frames differ substantially from the grasp-confirmation anchor (Appendix~\ref{app:protocol}).

\paragraph{Statistical inference.}
All primary confidence intervals and hypothesis tests preserve the paired per-prefix design and cluster by base LIBERO task via whole-task cluster bootstrapping \citep{efron1993introduction} and exact two-sided task sign-flip permutations. Complete raw counts, condition-specific intervals, and development cohorts appear in Appendix~\ref{app:robustness}.

\subsection{Opposing Effects Hidden by Aggregate Success}
\label{sec:reversal_results}

\begin{table*}[!t]
\centering
\caption{\textbf{Effect of clearing dialogue after a confirmed grasp.} Retain and Clear report success ($\%$) on each policy's own $N$ eligible prefixes (shared-task comparison in Table~\ref{tab:common_tasks_main}). Colored entries show conditional clearing effects ($\text{Clear}{-}\text{Retain}$, pp), and $\tau{=}\Delta_{\text{drop}}{-}\Delta_{\text{intact}}$ uses unrounded rates. Seeds, robustness controls, raw counts, CIs, and exact tests appear in Appendix Tables~\ref{tab:app_full_reversal} and~\ref{tab:app_indep_ci}.}
\label{tab:reversal}
\small
\setlength{\tabcolsep}{3.2pt}
\renewcommand{\arraystretch}{1.05}
\begin{tabular*}{\linewidth}{@{\extracolsep{\fill}}lcccccccc@{}}
\toprule
& & \multicolumn{3}{c}{Dropped grasp} & \multicolumn{3}{c}{Intact grasp} & \\
\cmidrule(lr){3-5}\cmidrule(lr){6-8}
Policy & $N$ & Retain & Clear & $\Delta_{\text{drop}}$ & Retain & Clear & $\Delta_{\text{intact}}$ & $\tau$ (pp) \\
\midrule
\textbf{A. Standard drop} & & & & & & & & \\[1pt]
\fastrua{} \textsc{4B-RL} (pooled) & $140$ & $5.7$ & $62.1$ & \auditdelta{+56.4} & $85.7$ & $44.3$ & \auditdelta{-41.4} & $+97.9$ \\
\fastrua{} \textsc{9B-SFT} & $59$ & $10.2$ & $30.5$ & \auditdelta{+20.3} & $81.4$ & $54.2$ & \auditdelta{-27.1} & $+47.5$ \\
\fastrua{} \textsc{27B-SFT} & $61$ & $9.8$ & $60.7$ & \auditdelta{+50.8} & $82.0$ & $50.8$ & \auditdelta{-31.1} & $+82.0$ \\
\fastrua{} \textsc{27B-RL} & $64$ & $14.1$ & $79.7$ & \auditdelta{+65.6} & $95.3$ & $56.3$ & \auditdelta{-39.1} & $+104.7$ \\
\captain{} (states $0$--$3$) & $89$ & $58.4$ & $83.1$ & \auditdelta{+24.7} & $85.4$ & $83.1$ & \auditdelta{-2.2} & $+27.0$ \\
\captain{} (held-out, $11$--$16$) & $142$ & $62.7$ & $71.8$ & \auditdelta{+9.2} & $81.7$ & $77.5$ & \auditdelta{-4.2} & $+13.4$ \\
\midrule
\textbf{B. Physics-driven drop during motion} & & & & & & & & \\[1pt]
\fastrua{} \textsc{4B-RL} (Fig.~\ref{fig:agg_masking}) & $131$ & $18.3$ & $62.6$ & \auditdelta{+44.3} & $86.3$ & $44.3$ & \auditdelta{-42.0} & $+86.3$ \\
\fastrua{} \textsc{27B-RL} & $62$ & $21.0$ & $67.7$ & \auditdelta{+46.8} & $90.3$ & $48.4$ & \auditdelta{-41.9} & $+88.7$ \\
\captain{} (states $0$--$3$) & $83$ & $67.5$ & $80.7$ & \auditdelta{+13.3} & $81.9$ & $84.3$ & \auditdelta{+2.4} & $+10.8$ \\
\bottomrule
\end{tabular*}
\vskip -0.02in
\end{table*}

\begin{figure}[!t]
  \centering
  \includegraphics[width=\columnwidth]{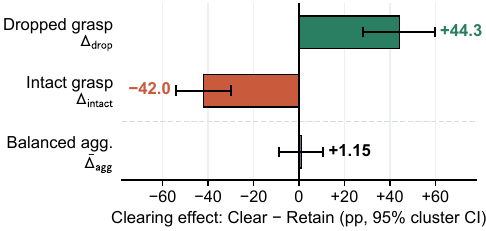}
  \vskip -0.06in
  \caption{\textbf{Balanced aggregate success masks opposing memory effects (\textsc{4B-RL} moving physics, $N{=}131$).} Conditional clearing effects ($\Delta_{\text{drop}}$, $\Delta_{\text{intact}}$) pull strongly in opposite directions, while the equal-weight ($50{:}50$) state mixture $\bar{\Delta}_{\text{agg}}$ sits near zero ($+1.15$ percentage points, pp) with a joint $95\%$ task-cluster CI spanning zero.}
  \label{fig:agg_masking}
\end{figure}

\paragraph{Clearing reverses sign between slipped and intact grasps.}
On held-out \textsc{4B-RL} prefixes pooled across two independent RL seeds (Table~\ref{tab:reversal}A), retaining prior dialogue rarely recovers dropped grasps despite fresh dual-view images clearly showing empty fingers, whereas clearing dialogue delivers a large recovery gain ($\Delta_{\text{drop}} > 0$). On the exact same prefixes when the grasp remains intact, clearing dialogue flips sign and strongly reduces task completion ($\Delta_{\text{intact}} < 0$), with separate task-cluster confidence intervals lying strictly on opposite sides of zero. Consistent with this population-level reversal, strict four-cell reversals occur exclusively in the positive direction with zero reverse crossovers (Appendix Table~\ref{tab:app_full_reversal}), and all four LIBERO suites individually exhibit the same two-sided reversal (Appendix~\ref{app:robustness}).

\paragraph{Aggregate success masks opposing effects.}
Figure~\ref{fig:agg_masking} and Table~\ref{tab:reversal}B show how aggregate evaluation hides these opposing effects under moving-physics drops on \textsc{4B-RL}. Because clearing strongly boosts recovery after a physics-driven slip while imposing a nearly equal penalty on intact holds, weighting both states equally yields a balanced aggregate effect $\bar{\Delta}_{\text{agg}}$ near zero whose joint cluster confidence interval spans zero (Appendix Table~\ref{tab:app_indep_ci}). Reporting only aggregate success would therefore miss the large opposite-sign effects exposed within the same policy and prefixes.

\paragraph{Testing alternative explanations.}
Controlled ablations in Appendix Tables~\ref{tab:app_full_reversal} and~\ref{tab:app_indep_ci} test whether this reversal is an artifact of prompt length, the refreshed card's holding field, task suite composition, or teleported drops. Replacing intermediate dialogue turns with token-matched neutral format-check turns rules out prompt length as the driver and isolates task-specific dialogue content \citep{shi2023large,hsieh2024ruler}, reproducing the full sign reversal. Omitting the refreshed card's holding field identically across all four branches makes the reversal even larger, showing that prior conversation drives persistence beyond the single card flag. Excluding the Object suite leaves a substantial two-sided reversal across the remaining suites. Finally, displacing the dropped object far from its initial spawn or letting MuJoCo contact dynamics \citep{todorov2012mujoco} release and tumble the object mid-motion (Table~\ref{tab:reversal}B) preserves the full reversal beyond teleported placement.

\subsection{How Forgetting Costs Vary Across Agents}
\label{sec:cross_agent}


\begin{table}[!t]
\centering
\caption{\textbf{Matched-task comparison across $21$ shared LIBERO tasks.} Unlike Table~\ref{tab:reversal}, each of the $21$ shared tasks receives equal weight (averaging within-task prefixes first), with \captain{} evaluated on its official held-out split ($11$--$16$). Bottom rows report paired task-level differences (from unrounded task means) with exact $p$-values in parentheses (full pairs and non-Object subset in Appendix Table~\ref{tab:app_common_tasks}).}
\label{tab:common_tasks_main}
\footnotesize
\setlength{\tabcolsep}{3.5pt}
\renewcommand{\arraystretch}{1.1}
\resizebox{\columnwidth}{!}{%
\begin{tabular}{@{}lcccc@{}}
\toprule
Policy & $N$ & $\Delta_{\text{drop}}$ & $\Delta_{\text{intact}}$ & $\tau$ (pp) \\
\midrule
\textsc{4B-RL} & $94$ & \auditdelta{+64.1} & \auditdelta{-36.5} & $+100.6$ \\
\textsc{27B-RL} & $48$ & \auditdelta{+69.8} & \auditdelta{-31.0} & $+100.8$ \\
\captain{} & $110$ & \auditdelta{+8.7} & \auditdelta{-3.7} & $+12.4$ \\
\midrule
\multicolumn{5}{@{}l}{\textit{Paired difference vs.\ \captain{} (exact $p$)}} \\[1pt]
\textsc{4B-RL} & -- & -- & $-32.9$ {\scriptsize($0.0024$)} & $+88.3$ {\scriptsize($7.6{\times}10^{-6}$)} \\
\textsc{27B-RL} & -- & -- & $-27.3$ {\scriptsize($0.0166$)} & $+88.4$ {\scriptsize($5.5{\times}10^{-5}$)} \\
\bottomrule
\end{tabular}%
}
\vskip -0.04in
\end{table}

\paragraph{Persistence across model scales.}
\mbox{Table~\ref{tab:reversal}A--B} examines whether larger models avoid memory-induced failure. Across larger \fastrua{} checkpoints (\textsc{9B-SFT}, \textsc{27B-SFT}, and \textsc{27B-RL}), the full two-sided reversal persists. In fact, \textsc{27B-RL} displays the largest interaction among all standard-drop scales and maintains both opposite-sign conditional effects under moving MuJoCo physics drops as well as length-matched neutral history, non-Object tasks, and displaced drops (Appendix Tables~\ref{tab:app_full_reversal} and~\ref{tab:app_indep_ci}).

\paragraph{Divergent intact costs across agent families.}
\mbox{Table~\ref{tab:reversal}A--B} also evaluates the distinct \captain{} harness. On states $0$--$3$ (within \captain{}'s training state pool), clearing outdated dialogue yields statistically significant post-slip recovery gains across standard slips and moving physics drops, as well as length-matched neutral history and displaced drops (Appendix Tables~\ref{tab:app_full_reversal} and~\ref{tab:app_indep_ci}), while intact clearing intervals span zero, illustrating that positive state-dependent interactions need not entail a large intact penalty. On \captain{}'s official held-out split (states $11$--$16$), interactions remain positive in every LIBERO suite and reach statistical significance when pooled, while intact clearing losses stay small and statistically indistinguishable from zero.

\begin{figure*}[!t]
  \centering
  \includegraphics[width=\textwidth]{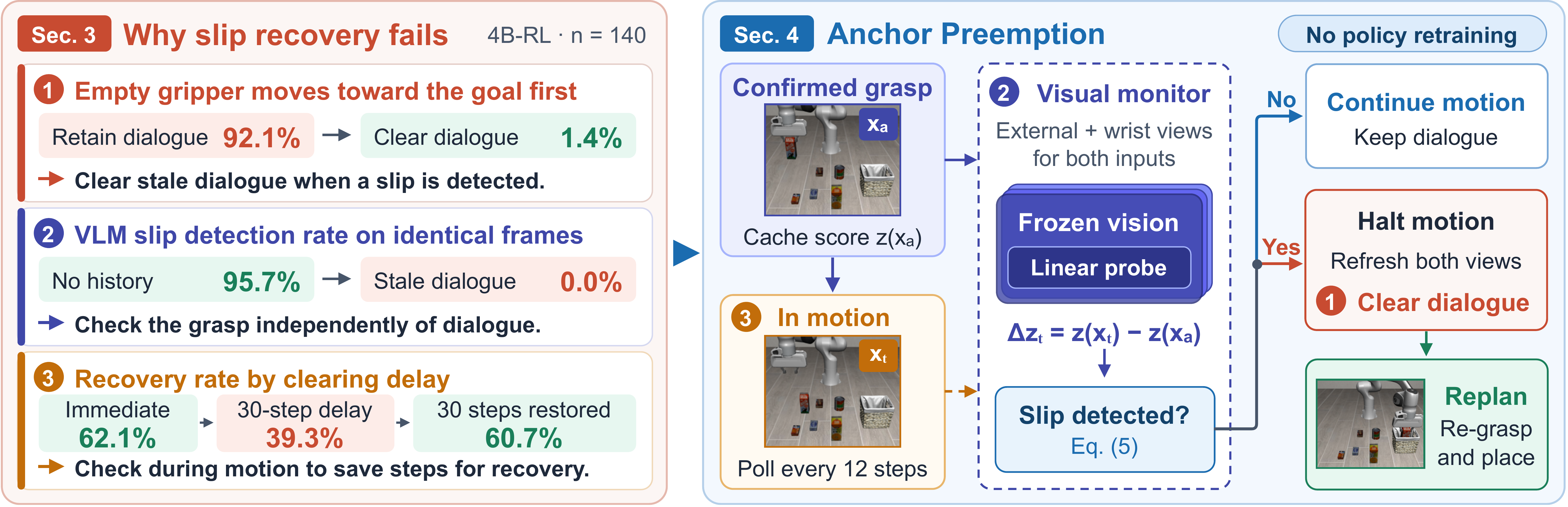}
  \vskip -0.06in
  \caption{\textbf{From slip-recovery diagnostics to \anchorpreempt{}.} Matching numbers link the three diagnostic findings on \textsc{4B-RL} (left) to the corresponding controller design choices (right). During motion, \anchorpreempt{} uses a frozen visual probe to compare the current empty-gripper score against the reference cached at grasp confirmation, independently of dialogue. When Equation~\eqref{eq:trigger} is satisfied, the controller halts motion, refreshes both views, and clears prior dialogue before replanning, without policy retraining. The diagram shows the visual trigger in Eq.~\eqref{eq:trigger}, where $z$ is the empty-gripper logit; default \anchorpreempt{} also uses telemetry-based fallbacks (\S\ref{sec:method}).}
  \label{fig:overview}
\end{figure*}

\paragraph{Matched-task comparisons.}
Because different agent families yield different eligible task distributions, Table~\ref{tab:common_tasks_main} balances all shared LIBERO tasks with equal task weights. Controlling for task composition confirms that \textsc{4B-RL} and \textsc{27B-RL} exhibit similar task-averaged interactions whereas \captain{} diverges sharply under paired task-level tests, a cross-family interaction gap that persists even after excluding the Object suite (Appendix Table~\ref{tab:app_common_tasks}). This contrast raises the central question of Section~\ref{sec:mechanism}, asking why clearing dialogue aids slip recovery across agents yet imposes sharply different intact forgetting costs.

\section{Why Recovery Fails}
\label{sec:mechanism}
\label{sec:vision}

We diagnose three complementary findings behind post-slip recovery failure and divergent forgetting costs (Figure~\ref{fig:overview}): how dialogue steers plan continuation versus state-selective restart (Section~\ref{sec:mech_action}), how dialogue shifts prompted visual judgments while frozen vision retains grasp state (Section~\ref{sec:mech_rep}), and how delayed clearing exhausts the finite step budget (Section~\ref{sec:mech_time}).

\subsection{Dialogue Steers Continuation Versus Restart}
\label{sec:mech_action}

\begin{figure*}[!t]
  \centering
  \includegraphics[width=\textwidth]{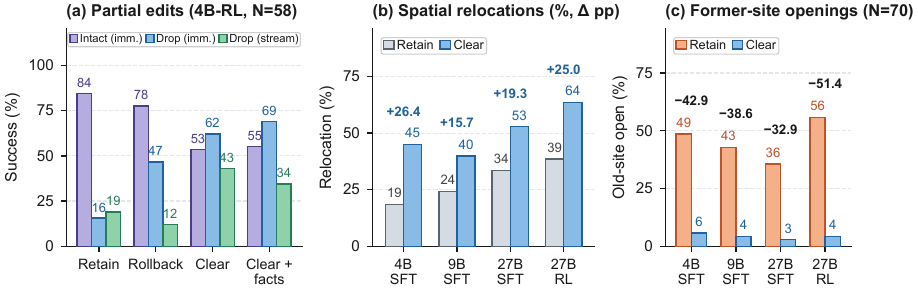}
  \vskip -0.06in
  \caption{\textbf{Partial memory edits and spatial relocations.} (a)~Memory edits without privileged slip labels on matched development \textsc{4B-RL} prefixes ($N{=}58$) comparing cutpoint clearing on intact and dropped grasps (\emph{imm.}) against turn-boundary online clearing (\emph{stream}; full counts and non-geometric controls in Appendix Table~\ref{tab:app_dev_edits}). (b)~Spatial-relocation completion across four \fastrua{} checkpoints ($N{=}140$). (c)~Gripper-opening rates near the former receptacle site across the $70$ receptacle relocations (Appendix Table~\ref{tab:app_rec70}).}
  \label{fig:tradeoff}
\end{figure*}

\begin{table}[!t]
\centering
\caption{\textbf{Post-cutpoint continue-versus-restart behavior ($\%$).} Turn-one (\textsc{4B-RL}) or pre-move (\captain{}) observation, closed-gripper goal moves, and early or first / $\le 3$-action gripper openings; indicators can overlap across turns, paired switches on \textsc{4B-RL} include all $41$ outcome reversals, and $\Delta_{\le 3}$ denotes the Clear$-$Retain gain in Dropped$-$Intact $\le 3$-action opening selectivity (counts and held-out replication in Appendix Table~\ref{tab:app_behavior}).}
\label{tab:behavior}
\footnotesize
\setlength{\tabcolsep}{0pt}
\renewcommand{\arraystretch}{1.08}
\begin{tabular*}{\columnwidth}{@{\extracolsep{\fill}}llccc@{}}
\toprule
\multicolumn{5}{@{}l}{\makebox[0pt][l]{\textbf{A. \fastrua{} \textsc{4B-RL}} ($N{=}140$; $119/140$ switches)}} \\[2pt]
State & History & 1st-obs. & Goal & Early open \\
\midrule
Dropped & Retain & $22.9$ & $92.1$ & $0.7$ \\
Intact & Retain & $20.7$ & $91.4$ & $0.7$ \\
Dropped & Clear & \auditdelta{100.0} & $1.4$ & \auditdelta{79.3} \\
Intact & Clear & \auditdelta{100.0} & $5.0$ & \auditdelta{69.3} \\
\midrule
\addlinespace[2pt]
\multicolumn{5}{@{}l}{\makebox[0pt][l]{\textbf{B. \captain{}} ($N{=}89$; $\Delta_{\le 3}{=}+57.3$ pp, $p{=}1.3{\times}10^{-4}$)}} \\[2pt]
State & History & Pre-obs. & Goal & Open (1st / $\le 3$) \\
\midrule
Dropped & Retain & $11.2$ & $91.0$ & $1.1$ / $73.0$ \\
Intact & Retain & $7.9$ & $92.1$ & $0.0$ / $76.4$ \\
Dropped & Clear & \auditdelta{100.0} & $43.8$ & $2.2$ / \auditdelta{59.6} \\
Intact & Clear & \auditdelta{100.0} & $5.6$ & $1.1$ / \auditdelta{5.6} \\
\bottomrule
\end{tabular*}
\vskip -0.04in
\end{table}

\paragraph{Retained dialogue sustains plan continuation while clearing triggers restart.}
Dialogue history acts as an implicit switch between continuing the active plan and restarting from fresh observations (Table~\ref{tab:behavior}). Under retained dialogue, both \textsc{4B-RL} and \captain{} execute nearly identical initial actions whether the object is held or has slipped, driving the closed gripper straight toward the goal while rarely pausing to re-observe. In one crossover episode, the retained policy even rationalizes empty fingers in code comments (\emph{``The book has turned edge-on; its thin spine is still visibly in the fingers''}). Clearing dialogue flips both physical states out of continuation: every \textsc{4B-RL} rollout re-observes during its first turn without goal-directed motion, and every \captain{} rollout observes before its first physical move. On \textsc{4B-RL}, paired per-prefix analysis confirms strict four-cell behavioral switching on the vast majority of prefixes with zero reverse switches, encompassing every strict outcome-reversal prefix (Table~\ref{tab:behavior}A and Appendix Table~\ref{tab:app_behavior}C).

\paragraph{Post-clear actions show divergent physical-state selectivity.}
Once clearing triggers re-observation, the two agent families diverge sharply in how their subsequent actions respond to the true physical state (Table~\ref{tab:behavior}). On \textsc{4B-RL}, cleared rollouts open the gripper early away from the receptacle at similarly high rates across both dropped and intact states, rescuing dropped grasps while releasing intact holds; trace auditing shows that nearly three-quarters of paired intact clearing losses accompany an early gripper opening (Figure~\ref{fig:reversal}a and Appendix Table~\ref{tab:app_behavior}C). On \captain{}, by contrast, retained dialogue opens the gripper within three actions at nearly identical rates across both states, whereas clearing reduces openings within three actions on dropped grasps and collapses them sharply on intact holds. This sharp post-clear state contrast replicates on \captain{}'s official held-out initial states (Appendix Table~\ref{tab:app_behavior}). Clearing thus triggers restart across both families, while the two agents differ sharply in whether their post-clear actions adapt to the observed grasp state.

\begin{table}[!t]
\centering
\caption{\textbf{Structured context edits on dropped grasps ($\%$).} Task success (Succ.) and closed-gripper goal moves (Empty 1st) on \textsc{4B-RL} ($N{=}140$) and \textsc{27B-RL} ($N{=}64$; \textsc{27B} Empty 1st uses valid action traces; additional controls and counts in Appendix Tables~\ref{tab:app_full_mech_edits}--\ref{tab:app_external_check}).}
\label{tab:mech_ctrl}
\footnotesize
\setlength{\tabcolsep}{0pt}
\renewcommand{\arraystretch}{1.08}
\begin{tabular*}{\columnwidth}{@{\extracolsep{\fill}}lcccc@{}}
\toprule
& \multicolumn{2}{c}{\textsc{4B-RL}} & \multicolumn{2}{c}{\textsc{27B-RL}} \\
\cmidrule(lr){2-3}\cmidrule(lr){4-5}
Dialogue edit (dropped) & Succ. & Empty 1st & Succ. & Empty 1st \\
\midrule
Retain dialogue & $5.7$ & $92.1$ & $14.1$ & $95.3$ \\
\midrule
Drop past assistant plans & $12.1$ & $82.9$ & $17.2$ & $93.3$ \\
Drop past camera images & $12.9$ & $91.4$ & $17.2$ & $93.4$ \\
Prompt to replan & $14.3$ & $91.4$ & $26.6$ & $95.1$ \\
``EMPTY'' notice (true) & \auditdelta{15.7} & \auditdelta{70.7} & \auditdelta{32.8} & \auditdelta{79.7} \\
\midrule
Edit history receipts & $17.9$ & $68.6$ & -- & -- \\
Edit current card & $18.6$ & $52.9$ & -- & -- \\
Edit receipts and card & \auditdelta{45.7} & \auditdelta{8.6} & \auditdelta{25.0} & \auditdelta{67.2} \\
\midrule
Neutral history ($1.00{\times}$) & \auditdelta{60.0} & \auditdelta{1.4} & \auditdelta{73.4} & \auditdelta{1.6} \\
Clear dialogue & \auditdelta{62.1} & \auditdelta{1.4} & \auditdelta{79.7} & \auditdelta{3.1} \\
\bottomrule
\end{tabular*}
\vskip -0.04in
\end{table}


\begin{table}[!t]
\centering
\caption{\textbf{LIBERO-MAX spatial relocations and \textsc{4B-SFT} non-geometric controls ($\%$).} Clearing stale dialogue improves completion across all four off-the-shelf \fastrua{} checkpoints after relocations while lowering completion on \textsc{4B-SFT} non-geometric controls (full counts, Continue baseline, and tests in Appendix Table~\ref{tab:app_dev_edits}).}
\label{tab:edits}
\footnotesize
\setlength{\tabcolsep}{0pt}
\renewcommand{\arraystretch}{1.08}
\begin{tabular*}{\columnwidth}{@{\extracolsep{\fill}}lcccc@{}}
\toprule
Policy and event suite & $N$ & Retain & Clear & $\Delta$ (pp) \\
\midrule
\textsc{4B-SFT}, Relocations & $140$ & $18.6$ & $45.0$ & \auditdelta{+26.4} \\
\textsc{9B-SFT}, Relocations & $140$ & $24.3$ & $40.0$ & \auditdelta{+15.7} \\
\textsc{27B-SFT}, Relocations & $140$ & $33.6$ & $52.9$ & \auditdelta{+19.3} \\
\textsc{27B-RL}, Relocations & $140$ & $38.6$ & $63.6$ & \auditdelta{+25.0} \\
\midrule
\textsc{4B-SFT}, Non-geom.\ ctrl. & $120$ & $63.3$ & $39.2$ & \auditdelta{-24.2} \\
\bottomrule
\end{tabular*}
\vskip -0.04in
\end{table}

\begin{figure*}[!t]
  \centering
  \includegraphics[width=\textwidth]{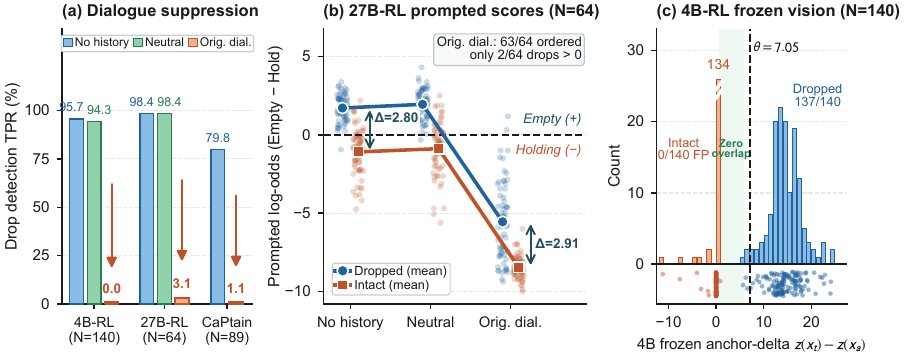}
  \vskip -0.06in
  \caption{\textbf{Dialogue-biased visual judgments versus frozen vision.} (a)~Drop detection true positive rate (TPR) on identical dual-view frames across models (\captain{} evaluates no history and original dialogue; Table~\ref{tab:suppression}). (b)~\textsc{27B-RL} prompted log-odds ($N{=}64$ pairs): original dialogue shifts dropped frames below zero ($2/64$ flagged) while preserving pairwise ordering ($63/64$ pairs) and unrounded mean gaps ($\Delta{=}2.80$ vs.\ $2.91$). (c)~\textsc{4B-RL} frozen visual anchor-delta separation ($N{=}140$; truncated intact spike $=134$).}
  \label{fig:gap}
\end{figure*}

\paragraph{Re-observation alone does not overturn stale continuation.}
Injecting an explicit, accurate \emph{``Gripper is EMPTY''} notice into the refreshed card while retaining prior dialogue separates visual inspection from behavioral correction (Table~\ref{tab:mech_ctrl} and Appendix Table~\ref{tab:app_external_check}). On \textsc{4B-RL}, this accurate warning sharply raises turn-one re-observation relative to retained dialogue, yet closed-gripper goal moves remain dominant and terminal recovery stays low. Even among episodes that actually re-observe after receiving the empty warning, nearly two-thirds still drive the empty closed gripper straight toward the goal (Appendix Table~\ref{tab:app_external_check}). Getting a retained agent to inspect the scene again is therefore insufficient to interrupt a dialogue-locked plan.

\paragraph{Context edits expose cross-policy differences in how history drives action.}
Table~\ref{tab:mech_ctrl} compares progressive context edits on dropped grasps across \textsc{4B-RL} and \textsc{27B-RL}. Surface pruning and guidance (dropping past assistant plans or camera images, prompting replanning, or adding an empty notice) leave empty-gripper goal transport dominant across both scales. Rewriting grasp status in either past receipts or the current card alone already lowers empty first moves on \textsc{4B-RL} yet leaves recovery well below clearing, whereas jointly rewriting both sharply suppresses empty first moves and recovers most of full clearing's gain. On \textsc{27B-RL}, however, the exact same joint factual rewrite leaves empty first moves dominant and recovers far less than full clearing. Isolated state fields therefore do not account for historical inertia, policies differ markedly in how strongly they respond to localized factual corrections, and removing outdated task content (via neutral history or full clearing) reliably restores recovery across both scales.

\paragraph{Partial memory retention preserves the continuity trade-off.}
Partial-memory editors without privileged slip labels on \textsc{4B-RL} (Figure~\ref{fig:tradeoff}a) confirm that retaining fragments of history without detecting state changes does not resolve the dilemma. Pre-grasp rollback preserves intact completion at the cost of slip recovery, whereas clearing with a parsed fact summary boosts immediate slip recovery while incurring clearing's full intact penalty.

\paragraph{Stale continuation extends to spatial relocations.}
The same historical inertia generalizes beyond grasp slips to object and receptacle relocations from LIBERO-MAX \citep{liberomax2026} (Figure~\ref{fig:tradeoff}b,c and Table~\ref{tab:edits}). Clearing stale dialogue consistently raises completion across all four off-the-shelf \fastrua{} checkpoints after relocations, while lowering completion on \textsc{4B-SFT} non-geometric controls where recorded geometry stays valid. On receptacle relocations, retained policies frequently open their grippers near the receptacle's former coordinates, whereas clearing sharply reduces these former-site openings across all four checkpoints (Figure~\ref{fig:tradeoff}c).

\subsection{Dialogue-Biased Visual Judgments}
\label{sec:mech_rep}

\begin{table*}[!t]
\centering
\caption{\textbf{Controlled dialogue suppression on identical dual-view frames (\textsc{4B-RL} $N{=}140$; \textsc{27B-RL} $N{=}64$; \captain{} $N{=}89$).} Binary holding prompt evaluated with no history, length-matched neutral history, or original task dialogue (prior images retained on \fastrua{}, text only on \captain{}); scores report mean Empty$-$Hold log-odds (empty predicted for scores $>0$ on \fastrua{} and $\ge 0$ on \captain{}), Pair dir.\ ($\%$) is the percentage of pairs ordered Drop$>$Intact, FPR denotes false positive rate, and highlighted entries contrast pairwise ordering against default-threshold drop TPR (CIs and tests in Appendix Table~\ref{tab:app_suppression}).}
\label{tab:suppression}
\small
\setlength{\tabcolsep}{0pt}
\renewcommand{\arraystretch}{1.08}
\begin{tabular*}{\linewidth}{@{\extracolsep{\fill}}lcccccc@{}}
\toprule
Condition (binary prompt) & AUROC & Pair dir.\ ($\%$) & Drop TPR & Intact FPR & Drop score & Intact score \\
\midrule
\fastrua{} \textsc{4B-RL} (no history) & $0.917$ & $94.3$ & $95.7$ & $62.9$ & $+2.43$ & $+0.34$ \\
\fastrua{} \textsc{4B-RL} $+$ neutral ($1.00{\times}$) & $0.920$ & $95.0$ & $94.3$ & $41.4$ & $+2.43$ & $-0.42$ \\
\fastrua{} \textsc{4B-RL} $+$ orig.\ dialogue & $0.696$ & \auditdelta{90.0} & \auditdelta{0.0} & $0.0$ & $-6.11$ & $-6.46$ \\
\midrule
\fastrua{} \textsc{27B-RL} (no history) & $0.954$ & $96.9$ & $98.4$ & $18.8$ & $+1.72$ & $-1.09$ \\
\fastrua{} \textsc{27B-RL} $+$ neutral ($1.00{\times}$) & $0.939$ & $95.3$ & $98.4$ & $31.2$ & $+1.95$ & $-0.88$ \\
\fastrua{} \textsc{27B-RL} $+$ orig.\ dialogue & $0.867$ & \auditdelta{98.4} & \auditdelta{3.1} & $0.0$ & $-5.55$ & $-8.46$ \\
\midrule
\captain{} (no history) & $0.974$ & $97.8$ & $79.8$ & $4.5$ & $+4.08$ & $-4.84$ \\
\captain{} $+$ orig.\ dialogue & $0.818$ & \auditdelta{97.8} & \auditdelta{1.1} & $0.0$ & $-5.44$ & $-6.95$ \\
\bottomrule
\end{tabular*}
\vskip -0.02in
\end{table*}

Why do retained agents keep acting as if the object is held even after observing empty fingers? Figure~\ref{fig:gap} and Tables~\ref{tab:suppression}--\ref{tab:readout} examine three diagnostic properties: how prior dialogue shifts prompted visual judgments on identical frames, how relative pairwise ordering can persist even when absolute drop detection collapses, and whether frozen visual features still retain decodable grasp state.


\begin{table}[!t]
\centering
\caption{\textbf{Frozen visual probes versus prompted judges on diagnostic pairs.} \fastrua{} evaluates $N{=}48$ pairs; \captain{} uses $5$-fold CV ($N{=}89$). Single-pass latency covers multi-step VLM judges ($\approx 3$k tokens), $1$-token binary prompts (raw intact FP $66.7\%$ on \textsc{4B}, $41.7\%$ on \textsc{27B}), and $0$-token frozen probes (details in Appendix Tables~\ref{tab:app_probes} and~\ref{tab:app_full_readout}).}
\label{tab:readout}
\footnotesize
\setlength{\tabcolsep}{4pt}
\renewcommand{\arraystretch}{1.08}
\resizebox{\columnwidth}{!}{%
\begin{tabular}{@{}lccc@{}}
\toprule
Verifier / readout & AUROC & Pair dir.\ ($\%$) & Lat./pass \\
\midrule
VLM judge (\textsc{4B-RL},\textsc{9}/\textsc{27B-SFT}) & $0.631$--$0.747$ & -- & $0.8$--$3.4$ s \\
VLM judge (\textsc{27B-RL}) & $0.803$ & $77.1$ & $3.39$ s \\
Binary prompt (\textsc{4B-RL}) & $0.915$ & $95.8$ & $140.7$ ms \\
Binary prompt (\textsc{27B-RL}) & $0.870$ & $97.9$ & -- \\
\midrule
Frozen probe (\textsc{4B-RL} vision) & \auditdelta{0.923} & \auditdelta{100.0} & \auditdelta{21.5\,\text{ms}} \\
Frozen probe (\textsc{27B-RL} vision) & \auditdelta{0.931} & \auditdelta{100.0} & -- \\
Frozen probe (\captain{}) & \auditdelta{0.991} & \auditdelta{100.0} & \auditdelta{27.5\,\text{ms}} \\
\bottomrule
\end{tabular}%
}
\vskip -0.04in
\end{table}

\paragraph{Dialogue shifts visual judgments across the decision boundary.}
Presenting the same dual-view frames across history conditions to a direct binary holding prompt \citep{goyal2017making,li2023evaluating} reveals a stark dissociation between relative pairwise discrimination and absolute decisions (Figure~\ref{fig:gap}a,b and Table~\ref{tab:suppression}). Without history or with token-matched neutral history, \textsc{27B-RL} achieves high drop detection and strong separation between dropped and intact frames. Prepending original task dialogue shifts both distributions sharply toward holding, pushing dropped frames across the zero decision boundary so default-threshold drop detection collapses to near zero; overall AUROC declines modestly, yet the mean log-odds gap between dropped and intact frames stays virtually unchanged and pairwise ordering remains nearly perfect (Figure~\ref{fig:gap}b). The same holding shift replicates across model scales and agent families: on both \textsc{4B-RL} and \captain{}, original task dialogue collapses empty-frame detection (completely to zero on \textsc{4B-RL}) while also narrowing the mean score gap and lowering overall AUROC, whereas neutral history leaves \textsc{4B-RL} detection intact.

\paragraph{Frozen vision retains the grasp signal outside dialogue.}
Prompted verification struggles even outside closed-loop execution (Table~\ref{tab:readout}): multi-step VLM judges separate poorly at multi-second latency (with one judge repeatedly claiming empty fingers on intact holds; Appendix~\ref{app:diagnostics_vis}), and history-free binary prompts improve ranking yet still suffer high intact false positives at default thresholds. In contrast, lightweight $L_2$-regularized linear probes on the frozen vision merger \citep{alain2017understanding,radford2021learning} trained on public labels outperform prompted judges across both \fastrua{} scales (\textsc{4B-RL} and \textsc{27B-RL}) and achieve perfect diagnostic pairwise ordering at millisecond latency, with five-fold cross-validated probing on \captain{} reproducing near-ceiling separation and perfect pairwise ordering (Table~\ref{tab:readout}; language-layer probes in Appendix~\ref{app:diagnostics_vis}). On held-out \textsc{4B-RL} pairs, scoring each frame relative to the grasp-confirmation anchor ($z(x_t){-}z(x_a)$, formalized in Section~\ref{sec:method}) cleanly separates dropped and intact grasps with zero overlap (Figure~\ref{fig:gap}c), confirming that visual grasp state remains linearly accessible outside dialogue.

\subsection{Step-Budget Cost of Delayed Clearing}
\label{sec:mech_time}


\begin{table}[!t]
\centering
\caption{\textbf{Clearing delay and step-budget compensation on dropped \textsc{4B-RL} prefixes ($N{=}140$).} Success, budget-compensated success ($+$Comp., restoring elapsed steps), and empty-air release in $\%$; tool center point (TCP)-to-object distance at clearing in cm (CIs and tests in Appendix Table~\ref{tab:app_delay}).}
\label{tab:delay}
\footnotesize
\setlength{\tabcolsep}{0pt}
\renewcommand{\arraystretch}{1.08}
\begin{tabular*}{\columnwidth}{@{\extracolsep{\fill}}lcccc@{}}
\toprule
Clearing delay & Succ. & $+$Comp. & Empty & TCP \\
\midrule
Immediate ($d{=}0$) & $62.1$ & -- & $0.0$ & $23.2$ \\
$15$ steps & $60.0$ & -- & $1.4$ & $27.5$ \\
$30$ steps & $39.3$ & \auditdelta{60.7} & $12.9$ & $35.8$ \\
$45$ steps & $23.6$ & \auditdelta{52.1} & $31.4$ & $37.5$ \\
Retain ($d{=}\infty$) & $5.7$ & -- & -- & -- \\
\bottomrule
\end{tabular*}
\vskip -0.04in
\end{table}

Even a correct clearing decision fails when it arrives too late. Table~\ref{tab:delay} sweeps forced clearing delays on held-out dropped \textsc{4B-RL} prefixes under the fixed episode step budget. Clearing within a short early window preserves nearly all immediate-clearing recovery, whereas longer delays steeply erode task completion as the empty gripper moves farther from the dropped object toward the receptacle and begins executing empty-air releases. Crucially, restoring the exact number of elapsed control steps at the moment of delayed clearing recovers nearly all lost performance at moderate delay and most of the loss even at late delay. Finite step-budget exhaustion during empty transport is therefore the primary causal cost of delayed intervention, showing why recovery requires interrupting motion early before a turn boundary completes.

\section{Online Selective Forgetting}
\label{sec:streaming}

In our counterfactual audit, the evaluator controls whether the object slips and when dialogue is cleared. During closed-loop execution, an external controller must infer whether a confirmed grasp still holds, decide when to interrupt motion, and clear stale dialogue without disrupting intact tasks. We translate the three diagnostic findings from Section~\ref{sec:mechanism} into \anchorpreempt{} and test whether they yield reliable closed-loop recovery across drops and agents.

\subsection{Anchor Preemption}
\label{sec:method}

\paragraph{Anchor-relative visual monitoring.}
Because stale dialogue biases prompted verification (Section~\ref{sec:mech_rep}), we monitor grasp state outside the conversation using the frozen vision linear head $z(\cdot)$ trained once on public labels and hard negatives (Appendix~\ref{app:splits}). The moment a grasp is confirmed provides a visual anchor $x_a$ when the object is actually held. During subsequent motion, we compare the current frozen dual-view logit $z(x_t)$ against this anchor via the relative shift $\Delta z_t = z(x_t) - z(x_a)$, and trigger whenever the shift exceeds a calibrated margin while the current score is not too low:
\begin{equation}
\label{eq:trigger}
  \operatorname{Trigger}(x_t) = \mathbf{1}\!\left[\Delta z_t > \theta \;\land\; z(x_t) > \tau_f\right].
\end{equation}
Differencing against $z(x_a)$ cancels object- and grasp-specific visual offsets that cause single-frame false alarms during repeated polling, while the floor $\tau_f$ suppresses spurious triggers when an unusually low anchor score leaves $z(x_t)$ far from empty. Table~\ref{tab:readout_ablation} compares frozen single-frame and anchor-delta probes on both standard held-out pairs and moving MuJoCo physics drops where no frame matches the anchor. Across both standard and moving-physics drops, anchor differencing eliminates intact false positives ($0.0\%$ vs.\ $5.7\%$--$6.1\%$ FPR for single-frame probing) while retaining $>90\%$ drop recall, providing the false-alarm selectivity required for repeated intra-turn polling.


\begin{table}[!t]
\centering
\caption{\textbf{Frozen single-frame versus anchor-delta verification on held-out \textsc{4B-RL} pairs (TPR and FPR in $\%$, AUROC on a $0$--$1$ scale).} Identical $4\text{B}$ frozen weights and calibrated thresholds on standard cutpoints ($N{=}140$) and moving MuJoCo physics drops ($N{=}131$, $0\%$ identical frames to $x_a$; single-view and prompt baselines in Appendix Tables~\ref{tab:app_full_readout}B and~\ref{tab:app_moving_probe}).}
\label{tab:readout_ablation}
\footnotesize
\setlength{\tabcolsep}{0pt}
\renewcommand{\arraystretch}{1.08}
\begin{tabular*}{\columnwidth}{@{\extracolsep{\fill}}llccc@{}}
\toprule
Evaluation & Detector & AUROC & TPR & FPR \\
\midrule
Standard ($140$) & Single-frame & $0.987$ & $98.6$ & $5.7$ \\
Standard ($140$) & Anchor-delta & $1.000$ & $97.9$ & \auditdelta{0.0} \\
\midrule
Moving phys.\ ($131$) & Single-frame & $0.990$ & $92.4$ & $6.1$ \\
Moving phys.\ ($131$) & Anchor-delta & $0.966$ & $90.8$ & \auditdelta{0.0} \\
\bottomrule
\end{tabular*}
\vskip -0.04in
\end{table}

\paragraph{In-flight preemption and Pure-Visual isolation.}
We embed this frozen monitor in a three-stage controller (Figure~\ref{fig:overview} and Algorithm~\ref{alg:ledger}). Upon grasp confirmation, the controller caches $z(x_a)$. During physical motion primitives, it periodically polls Equation~\eqref{eq:trigger} while simulation stepping pauses for checks and inference. Upon triggering, it halts active motion, refreshes the dual-view observation card, and clears prior dialogue turns while keeping the system prompt, task prompt, and live Python state, capped at one clear per episode. The default \anchorpreempt{} ledger also includes public-telemetry auxiliary trigger paths, whereas \emph{Pure-Visual \anchorpreempt{}} disables those auxiliary paths so Equation~\eqref{eq:trigger} alone authorizes clearing (polling interval, overhead, and exact ledger rules in Appendix~\ref{app:online_ledger}). Both variants keep the policy and visual verifier completely frozen.

\subsection{Timely Clearing Restores Recovery}
\label{sec:online_eval}

\begin{table*}[!t]
\centering
\caption{\textbf{Held-out closed-loop slip recovery and control selectivity on \textsc{4B-RL} ($\%$).} Scheduled ($N{=}140$) scores all slip-assigned prefixes; Applied ($N{=}131$) restricts to the shared subset of physically injected slips across matched controllers; Pooled controls ($N{=}300$) combine Intact ($140$) and Static ($160$) rollouts. Turn-boundary and intra-turn controllers allow up to $4$ and $12$ checks per episode, respectively. Highlighted entries isolate dialogue clearing, timing, and Pure-Visual selectivity (full $13$-arm breakdown, Native baseline, and paired tests in Appendix Tables~\ref{tab:app_full_stream}, \ref{tab:app_intra}, and~\ref{tab:app_pure_visual}).}
\label{tab:stream}
\small
\setlength{\tabcolsep}{0pt}
\renewcommand{\arraystretch}{1.08}
\begin{tabular*}{\linewidth}{@{\extracolsep{\fill}}lcccc@{}}
\toprule
Online controller & Scheduled ($140$) & Applied ($131$) & Pooled controls ($300$) & Control clears ($300$) \\
\midrule
\textbf{A. Timing and dialogue clearing} & & & & \\[1pt]
Monitor only & $12.1$ & $9.2$ & $79.7$ & $0.0$ \\
Halt without clearing & \auditdelta{15.0} & $11.5$ & -- & -- \\
Turn-boundary anchor-delta & $28.6$ & $26.7$ & $79.3$ & $6.7$ \\
\anchorpreempt{} & \auditdelta{64.3} & \auditdelta{64.9} & $79.3$ & \auditdelta{8.0} \\
\midrule
\textbf{B. Alternative intra-turn triggers} & & & & \\[1pt]
Telemetry warning & $62.1$ & $61.8$ & $74.7$ & $22.3$ \\
Single-frame probe & $61.4$ & $61.8$ & $75.0$ & $19.3$ \\
Strict single-frame probe & $62.1$ & $62.6$ & $76.7$ & $14.7$ \\
\midrule
\textbf{C. Pure-Visual detector isolation} & & & & \\[1pt]
Pure-Visual strict single-frame & $63.6$ & $64.1$ & $76.7$ & \auditdelta{11.3} \\
Pure-Visual \anchorpreempt{} & \auditdelta{65.7} & \auditdelta{66.4} & $79.3$ & \auditdelta{3.7} \\
\bottomrule
\end{tabular*}
\vskip -0.02in
\end{table*}

\begin{figure*}[!t]
  \centering
  \includegraphics[width=\textwidth]{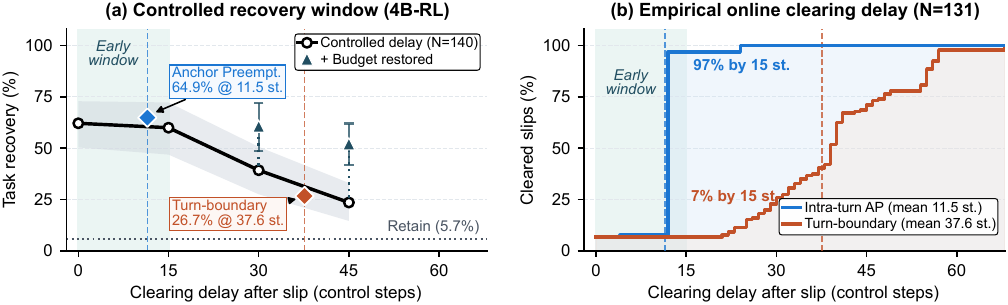}
  \vskip -0.06in
  \caption{\textbf{Controlled recovery window and empirical online clearing delays on \textsc{4B-RL}.} \textbf{(a)}~Controlled clearing-delay sweep ($N{=}140$, $95\%$ CI) and step-budget compensation (Table~\ref{tab:delay}) with online Applied recovery ($N{=}131$) plotted at each controller's mean clearing delay. \textbf{(b)}~Empirical CDF over all $131$ shared applied slips (untriggered episodes treated as infinite delay; detection before termination reaches $131/131$ for Intra-turn AP and $129/131$ for Turn-boundary, with mean delays $11.5$ and $37.6$ steps averaged over detected slips).}
  \label{fig:stream}
\end{figure*}

\paragraph{Online preemption recovers dropped grasps in closed loop.}
Translating the Section~\ref{sec:mechanism} diagnostics into \anchorpreempt{} produces a fivefold jump in closed-loop slip recovery on held-out \textsc{4B-RL} rollouts (Table~\ref{tab:stream}A). Throughout online evaluations, \emph{Scheduled} scores all prefixes assigned a slip by their realized outcomes, \emph{Applied} restricts to episodes where the slip is physically injected (a shared intersection across matched streaming controllers in Tables~\ref{tab:stream} and~\ref{tab:transfer}, and each controller's realized injections in independent blind serving), and intention-to-treat (\emph{ITT}) evaluates all candidate episodes including ineligible tasks (Appendix~\ref{app:online_ledger}). Relative to monitor-only execution, turn-boundary checking raises recovery modestly, whereas \anchorpreempt{} recovers nearly two-thirds of dropped grasps while keeping pooled control completion aligned with monitor-only execution.

\paragraph{Clearing dialogue itself drives closed-loop recovery.}
Halting motion at the exact same trigger without clearing prior dialogue isolates the causal contribution of forgetting inside the closed-loop controller (Table~\ref{tab:stream}A). Controlling for the visual detector, motion interruption, refreshed cameras, Python workspace, and remaining step budget, halting without clearing leaves recovery near monitor-only levels, whereas halting and clearing delivers a large paired recovery gain (Appendix Table~\ref{tab:app_intra}A). The exact same halt-only contrast reproduces under uniform random-phase MuJoCo physics drops (Appendix Table~\ref{tab:app_moving_online}), confirming that invalidating stale dialogue is essential for closed-loop recovery.

\paragraph{Intra-turn checking captures the early recovery window.}
Figure~\ref{fig:stream} connects the controlled delay curve from Section~\ref{sec:mech_time} to empirical online clearing delays. Because waiting for a turn boundary pushes most clears deep into the budget-exhausted tail, very few applied slips are cleared within the early recovery window and turn-boundary recovery stays low (while still outperforming frequency-matched random clearing and a pixel-difference baseline; Appendix~\ref{app:online_eval}). Polling inside motion primitives pulls almost every applied slip into the early recovery window, aligning online recovery with immediate-clearing levels and closely matching the recovery window established by the step-budget compensation sweep in Section~\ref{sec:mech_time}.

\begin{figure*}[!t]
  \centering
  \includegraphics[width=\textwidth]{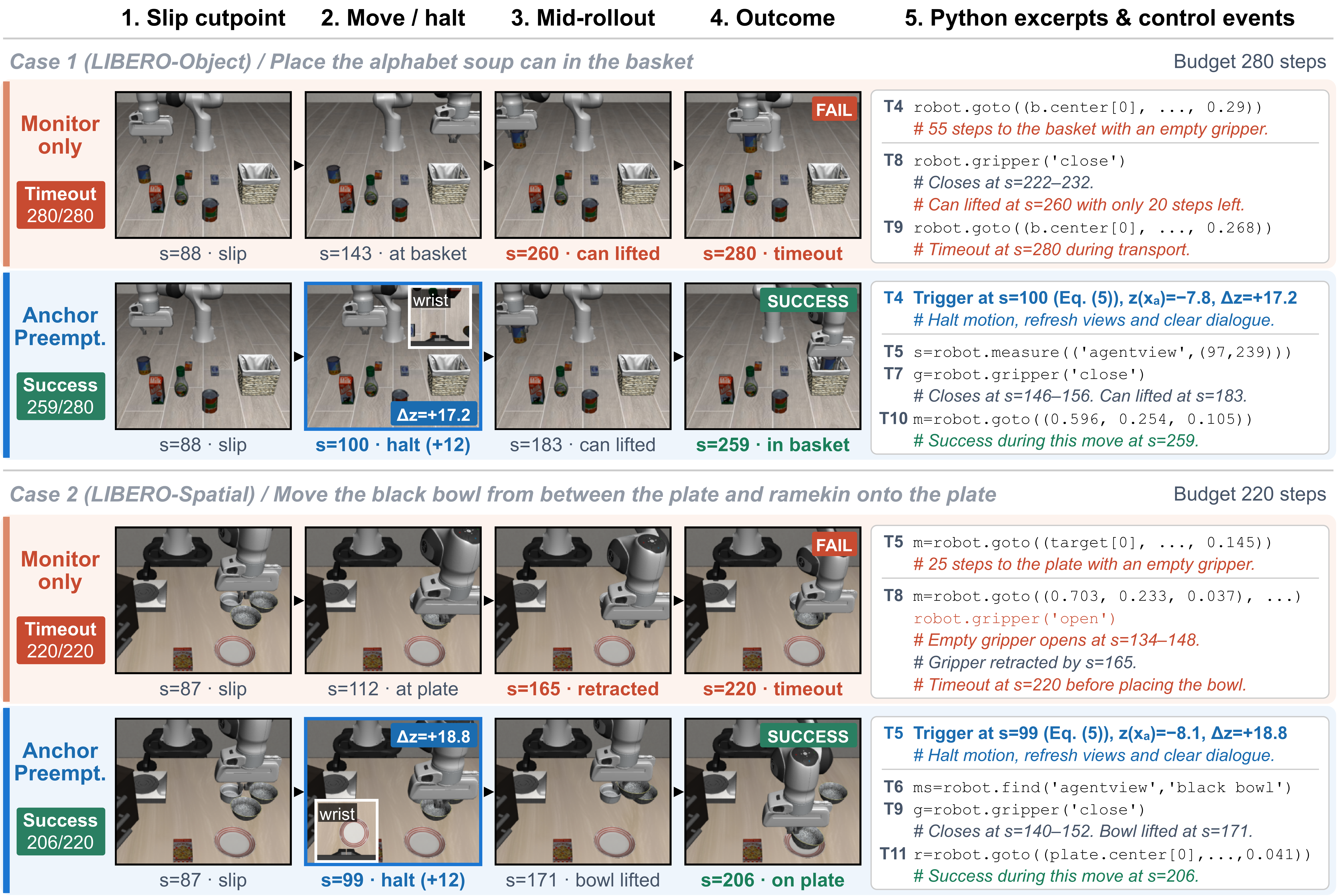}
  \vskip -0.06in
  \caption{\textbf{Qualitative closed-loop rollouts after silent grasp slips (\textsc{4B-RL}).} Each pair starts from the same slip cutpoint; $s$ denotes the control step and $T$ the policy turn. In \textbf{Case~1}, monitor-only execution follows stale history, lifts the can only at step $260$, and times out at step $280$, whereas \anchorpreempt{} halts at step $100$, clears stale dialogue, and completes placement by step $259$. In \textbf{Case~2}, monitor-only execution opens an empty gripper over the plate and times out at step $220$, whereas \anchorpreempt{} re-acquires and places the bowl by step $206$. Ellipses indicate omitted arguments in the Python excerpts.}
  \label{fig:rollout}
\end{figure*}

\paragraph{Qualitative execution traces.}
Figure~\ref{fig:rollout} illustrates both failure modes from Section~\ref{sec:mechanism} on paired post-slip rollouts. In Case~1, monitor-only execution persists in empty transport until re-grasping too late and exhausting its step budget, whereas \anchorpreempt{} halts in flight, clears stale dialogue, and completes placement with budget to spare. In Case~2, monitor-only execution transports an empty gripper to the plate and opens over empty air, whereas \anchorpreempt{} interrupts motion, inspects the refreshed cameras, re-acquires the bowl, and succeeds.

\subsection{Selectivity During Normal Execution}
\label{sec:online_selectivity}

\paragraph{Early triggers diverge sharply in normal-execution disruption.}
Table~\ref{tab:stream}B shows that early clearing alone is not enough when repeated checks run on intact trajectories. Telemetry warnings, single-frame probes, and strict single-frame probes all achieve strong slip recovery through early clearing, yet their repeated checks trigger frequent unnecessary clears on pooled control episodes and lower normal task completion. \anchorpreempt{} sustains strong slip recovery while cutting control clears substantially versus warning and single-frame triggers and preserving pooled control completion at monitor-only levels.

\paragraph{Anchor differencing isolates selectivity under Pure-Visual control.}
Disabling auxiliary telemetry paths in \mbox{Table~\ref{tab:stream}C} isolates the visual detector under an identical control loop. Pure-Visual \anchorpreempt{} achieves comparable slip recovery to Pure-Visual strict single-frame probing while cutting control clears threefold, confirming a statistically significant selectivity gain from anchor differencing (Appendix Table~\ref{tab:app_pure_visual}). Auditing all control clears by default \anchorpreempt{} further shows that clearing frequency overstates task harm: most leave outcomes unchanged, two rescue unperturbed failures, and three convert a monitor-only success into failure (Appendix~\ref{app:failures}).

\subsection{Transfer Across Drops and Agents}
\label{sec:online_transfer}

\begin{table*}[!t]
\centering
\caption{\textbf{Zero-retrain transfer to random-phase physics drops and an independent blind split (\textsc{4B-RL}, $\%$).} Left evaluates uniform random-phase MuJoCo drops across polling phases (Mix$_{10}$ combines Scheduled drop recovery and pooled controls at a $10\%$ perturbation-assignment weight). Right evaluates newly unsealed initial states ($43$--$45$) across scheduled subsets and all-candidate ITT (counts, Mix$_{10}$ CIs, and breakeven weights in Appendix Tables~\ref{tab:app_moving_online}, \ref{tab:app_mix_breakeven}, and~\ref{tab:app_blind_split}).}
\label{tab:transfer}
\footnotesize
\setlength{\tabcolsep}{0pt}
\renewcommand{\arraystretch}{1.08}
\begin{tabular*}{\linewidth}{@{\extracolsep{\fill}}lccccccc@{}}
\toprule
& \multicolumn{3}{c}{Random-phase physics drops} & \multicolumn{4}{c}{Blind split (initial states $43$--$45$)} \\
\cmidrule(lr){2-4}\cmidrule(lr){5-8}
Online controller & App.\ ($117$) & Sched.\ ($140$) & Mix$_{10}$ & Drop ($142$) & ITT Drop ($240$) & Intact ($142$) & Intact clr.\ ($142$) \\
\midrule
Monitor only & $26.5$ & $32.9$ & $75.0$ & $10.6$ & $37.1$ & $82.4$ & $0.0$ \\
Turn-boundary anchor-delta & $41.9$ & $46.4$ & $76.0$ & $28.2$ & $46.7$ & $83.8$ & $6.3$ \\
Intra-turn warning & $55.6$ & $55.7$ & $72.8$ & $57.7$ & $62.1$ & $81.0$ & $19.7$ \\
Intra-turn strict single-frame & $57.3$ & $59.3$ & $74.9$ & $52.1$ & $60.0$ & $81.0$ & $9.2$ \\
\anchorpreempt{} & \auditdelta{60.7} & \auditdelta{62.9} & \auditdelta{77.7} & \auditdelta{58.5} & \auditdelta{63.8} & $83.8$ & \auditdelta{7.7} \\
\bottomrule
\end{tabular*}
\vskip -0.02in
\end{table*}

\paragraph{Random-phase physics drops and independent blind split.}
Frozen \anchorpreempt{} preserves its recovery and selectivity gains across both harder transfer regimes on \textsc{4B-RL} (Table~\ref{tab:transfer}).
\begin{table*}[!t]
\centering
\caption{\textbf{Zero-shot cross-scale and cross-family online transfer ($\%$).} Pure-Visual \anchorpreempt{} reuses the frozen \textsc{4B-RL} visual verifier and original thresholds ($\theta, \tau_f$) on matched confirmed-grasp prefixes (states $7$--$9$ for \textsc{27B-RL}; states $0$--$3$ for \captain{}) with zero policy or probe retraining. Mon.\ denotes monitor only, AP denotes Pure-Visual \anchorpreempt{}, and Harm.\ clr.\ is the percentage of intact episodes where a clear turns a monitor-only success into failure. Detection before termination reaches $98.4\%$ on \textsc{27B-RL} and $100.0\%$ on \captain{} (full counts and exact $p$-values in Appendix Table~\ref{tab:app_cross_online}).}
\label{tab:cross_online}
\small
\setlength{\tabcolsep}{0pt}
\renewcommand{\arraystretch}{1.08}
\begin{tabular*}{\linewidth}{@{\extracolsep{\fill}}lcccccc@{}}
\toprule
Policy ($N$) & Mon.\ Drop & AP Drop & Paired gain [$95\%$ CI] (pp) & Intact (Mon.\ $\to$ AP) & Intact clr. & Harm.\ clr. \\
\midrule
\fastrua{} \textsc{27B-RL} ($64$) & $21.9$ & \auditdelta{75.0} & \auditdelta{+53.1}\;$[+31.8, +72.7]$ & $93.8 \to 93.8$ & \auditdelta{0.0} & \auditdelta{0.0} \\
\captain{} ($89$) & $67.4$ & \auditdelta{80.9} & \auditdelta{+13.5}\;$[+3.7, +23.9]$ & $86.5 \to 87.6$ & $5.6$ & \auditdelta{0.0} \\
\bottomrule
\end{tabular*}
\vskip -0.02in
\end{table*}
Under uniform random-phase MuJoCo gravity drops spanning every polling phase, \anchorpreempt{} achieves the highest applied and scheduled recovery, whereas frequent false clears pull intra-turn warnings below monitor-only execution at a $10\%$ perturbation-assignment weight (Mix$_{10}$). On newly unsealed blind initial states, \anchorpreempt{} likewise leads on scheduled drop recovery and all-candidate ITT drop recovery while tying for the highest intact completion and incurring the fewest intact clears among intra-turn triggers on scheduled intact episodes. Expected overall success across perturbation-assignment weights, paired Mix$_{10}$ intervals, and breakeven weights appear in Appendix Tables~\ref{tab:app_mix_breakeven} and~\ref{tab:app_blind_split}.

\paragraph{Zero-shot transfer across scales and agent families.}
A single frozen \textsc{4B-RL} visual verifier and its original thresholds transfer directly to larger policies and distinct agent harnesses under Pure-Visual Equation~\eqref{eq:trigger} (Table~\ref{tab:cross_online}). On matched confirmed-grasp prefixes, zero-shot \anchorpreempt{} delivers a large, statistically significant post-slip recovery gain on \textsc{27B-RL} with zero intact clears. Transferred across agent families onto the \captain{} harness, the exact same frozen verifier achieves complete detection before termination, significantly lifts closed-loop slip recovery near the immediate-clearing reference, and incurs zero observed harmful clears across all intact rollouts (Appendix Table~\ref{tab:app_cross_online}). Visual verification outside dialogue can therefore transfer selective forgetting across heterogeneous robot-use agents.

\section{Related Work}
\label{sec:related}

\paragraph{Counterfactual memory auditing and agent memory.}
Closest to our audit are interventional memory evaluations and revisable-memory frameworks: \textsc{CMA} \citep{zhang2026cma} swaps history under fixed current inputs, \textsc{IMEP} \citep{luo2026memory} intervenes on retrieved memory facts to show that aggregate success can conceal opposing memory effects, \textsc{AGM} \citep{gao2026agm} gates progress writes against unachieved actions, and \textsc{REMM} \citep{senthilkumaran2026remm} revises task states at skill boundaries. Our counterfactual post-grasp branching differs by actively flipping physical state validity from identical shared prefixes and crossing it with raw dialogue clearing, directly identifying how the value of the exact same conversation reverses sign across physical states in closed-loop execution. This builds on multi-turn RUAs \citep{chu2026openrua,fan2026captain,fastrua2026}, conversational context managers \citep{packer2023memgpt,liu2026phycoder,shi2025memoryvla,zhang2026turborua}, and analyses of copycat inertia, multi-turn lock-in, and stale spatial or multimodal memory \citep{wen2020copycat,hsieh2024ruler,liu2024lost,an2026stale,laban2026lost,liu2026concord,segalini2026inertia,sun2026memorylies,sun2026return}.

\paragraph{Dynamic environments, monitoring, and motion preemption.}
Execution monitoring in robotics spans verbal reflection, failure explanation, and runtime verification \citep{huang2022inner,liu2023reflect,rana2023sayplan,shinn2023reflexion,agia2024sentinel,duan2024aha}, with DoReMi \citep{guo2023doremi} interrupting skills via visual constraints upon drops. Concurrent work targets scene shifts, spatial belief updates, observation lag, hidden-state probing (\textsc{ProbeAct}), and in-motion queue preemption \citep{liberomax2026,liao2026spamem,ruabench2026,sun2026unimapx,zhang2026probeact,yao2026flashrua,yao2026streamrua}. Distinct from skill replanning or motion revocation without memory invalidation, our halt-only ablation isolates dialogue clearing inside the closed-loop controller (Table~\ref{tab:stream}A), showing that interrupting motion without forgetting stale context fails to restore recovery.

\paragraph{Visual probing and multimodal faithfulness.}
Linear probes assess frozen vision encoders and multimodal connectors \citep{alain2017understanding,radford2021learning,liu2023visual,zhai2023sigmoid}, while multimodal studies document language priors, hallucination snowballing, update failures, and text-action divergence despite informative internal representations \citep{goyal2017making,li2023evaluating,guan2024hallusionbench,tong2024eyes,fan2026recompute,guo2026update,jiang2026mmsnowball,feng2026say}. Extending these findings across model scales and two RUA families, we show on identical frames that prepending task dialogue shifts prompted holding judgments across the decision boundary even when pairwise visual ordering persists and frozen vision remains linearly decodable.

\section{Discussion and Conclusion}
\label{sec:conclusion}

\paragraph{When to forget and why forgetting costs diverge.}
Comparing \fastrua{} and \captain{} separates two layers of generality. Across model scales, physical drop regimes, and agent harnesses, clearing stale dialogue improves pooled recovery after a slip. Clearing triggers re-observation across both families, yet the two agents differ sharply in their post-observation physical-state selectivity: the \textsc{4B-RL} \fastrua{} policy opens the gripper early at high rates across both dropped and intact states, whereas \captain{} suppresses openings on intact holds. Selective preemption is therefore most consequential for restart-sensitive grasp policies, while still improving closed-loop slip recovery with zero observed harmful intact clears on \captain{}.

\paragraph{What to preserve: separating task progress from physical beliefs.}
Auditing residual online failures highlights a complementary memory design challenge beyond when to clear. On applied held-out slips, more than three-quarters of \anchorpreempt{}'s recovery failures occur after the policy opens the gripper and executes a fresh grasp closure returning \texttt{holding=True}, yet still exhausts its step budget during multi-subgoal completion, constrained placements, or landmark disambiguation (Appendix~\ref{app:failures}). Re-establishing a grasp hold is therefore not always sufficient to recover full task progress once prior history has been erased. Alongside the continuity trade-off of naive fact summaries (Figure~\ref{fig:tradeoff}a), these observations motivate future memory architectures and real-robot evaluations beyond simulated LIBERO manipulation that manage persistent task progress and subgoal milestones separately from revisable physical-state records.

\paragraph{Conclusion.}
Dialogue history in robot-use agents is neither uniformly helpful nor uniformly harmful: its value flips with physical state validity, and aggregate success rates can conceal large opposing effects. Across scales and agent families, our counterfactual audit shows that clearing stale dialogue improves pooled slip recovery for each evaluated policy while its intact cost is strongly policy-dependent, with behavioral, visual, and temporal diagnostics directly guiding selective closed-loop forgetting in \anchorpreempt{}. More broadly, future evaluations of conversational memory in embodied agents should report conditional memory effects separately when physical records stay valid and when they become stale, alongside the state mixture underlying any aggregate score.

\section*{Impact Statement}
This paper investigates how conversational history affects embodied vision-language manipulation policies under physical state changes and introduces a lightweight frozen-vision verifier for selective dialogue clearing. All experiments are conducted in simulated robot benchmarks (LIBERO). Reliable detection of physical failures initially silent in public telemetry such as dropped objects can improve the dependability and predictability of assistive and industrial robotic systems by preventing agents from executing motions based on stale context. At the same time, deploying selective context-clearing mechanisms on physical robots requires careful calibration and fail-safe bounds so that unintended clears do not interrupt sensitive procedures or discard safety constraints and records of irreversible actions.

{\setlength{\bibsep}{3.5pt}
\bibliography{references}
\bibliographystyle{icml2027}}

\newpage
\onecolumn
\appendix

\section*{\Large Appendix}

\noindent\textbf{Finding the evidence.} To verify a result, start from the research question below; all section, algorithm, and table links jump directly to the corresponding protocol, raw counts, confidence intervals, and exact tests.

\vspace{4pt}
\begin{center}
\footnotesize
\setlength{\tabcolsep}{4pt}
\renewcommand{\arraystretch}{1.08}
\begin{tabular*}{\textwidth}{@{\extracolsep{\fill}}lll@{}}
\toprule
Research question & Main text & Appendix evidence \\
\midrule
Which episodes qualify, and what stays fixed? & \S\ref{sec:branching_setup}--\ref{sec:eval_setting} & Alg.~\ref{alg:audit}, App.~\ref{app:splits}--\ref{app:protocol}, Tables~\ref{tab:app_splits}, \ref{tab:app_eligibility}, \ref{tab:app_phys_replay}, \ref{tab:app_examples} \\
How robust is the reversal across suites, scales, and drops? & \S\ref{sec:reversal_results}--\ref{sec:cross_agent} & App.~\ref{app:robustness}, Tables~\ref{tab:app_suites}--\ref{tab:app_displaced} \\
Which actions change after clearing or structured edits? & \S\ref{sec:mech_action} & App.~\ref{app:diagnostics_beh}, Tables~\ref{tab:app_beh_def}, \ref{tab:app_behavior}--\ref{tab:app_rec70} \\
What do prompted checks and frozen visual probes measure? & \S\ref{sec:mech_rep} & App.~\ref{app:diagnostics_vis}, Tables~\ref{tab:app_train_cal}, \ref{tab:app_suppression}--\ref{tab:app_moving_probe} \\
How much does delayed clearing cost under a step budget? & \S\ref{sec:mech_time} & App.~\ref{app:diagnostics_time}, Table~\ref{tab:app_delay} \\
When does the online controller interrupt motion and clear? & \S\ref{sec:method} & Alg.~\ref{alg:ledger}, App.~\ref{app:online_ledger}, Table~\ref{tab:app_ctrl_variants} \\
What do timing and visual targeting contribute online? & \S\ref{sec:online_eval}--\ref{sec:online_selectivity} & App.~\ref{app:online_eval}, Tables~\ref{tab:app_holm}, \ref{tab:app_full_stream}--\ref{tab:app_controls} \\
What transfers to new drops, blind states, and policies? & \S\ref{sec:online_transfer} & App.~\ref{app:online_transfer}, Tables~\ref{tab:app_moving_online}--\ref{tab:app_cross_online} \\
Why do residual recovery failures or control clears occur? & \S\ref{sec:online_selectivity}, \S\ref{sec:conclusion} & App.~\ref{app:failures}, Table~\ref{tab:app_failures} \\
\bottomrule
\end{tabular*}
\end{center}
\vspace{4pt}

\section{Experimental Setup and Reproducibility}
\label{app:splits}

Table~\ref{tab:app_splits} partitions all $50$ LIBERO initial states across development, prospective evaluation, blind confirmation, and a permanently untouched holdout block. Within the training state block, visual probe fitting, threshold calibration, and validation use disjoint sets of base tasks. Table~\ref{tab:app_baseline_profile} summarizes the native performance of \textsc{4B-RL} across three independent reinforcement-learning seeds before any memory intervention: dynamic RL yields strong static and LIBERO-MAX completion yet collapses on unseen post-grasp slips without dialogue clearing.

Each \textsc{4B-RL} seed initializes from \textsc{Fast-RUA-4B-SFT} and trains via online Group Relative Policy Optimization (GRPO) \citep{shao2024deepseekmath} with an explicitly frozen vision tower so visual features remain bit-identical across seeds (Table~\ref{tab:app_train_cal}). Visual probes are trained once on clean public supervision separating supported lifted holds from failed grasps augmented with scripted lifted empty-gripper hard negatives, with all operating thresholds frozen before prospective evaluation. Table~\ref{tab:app_holm} reports the prespecified $11$-hypothesis Holm step-down family \citep{holm1979simple} for the initial turn-boundary anchor-delta controller on prospective states $40$--$42$; mechanism, delay, and intra-turn analyses on states $40$--$42$ motivate \anchorpreempt{}, whose frozen controller and thresholds are then independently confirmed without recalibration on newly unsealed blind states $43$--$45$ (Table~\ref{tab:app_blind_split}). Our open-source auditing toolkit (\url{https://github.com/yikise/RUA-Forget}) reproduces all factorial, matched-task, behavioral, \textsc{27B-RL} edit, blind-split, and mixture statistics on CPU and documents the mapping from paper terminology to archived log identifiers.

\begin{table}[ht]
\centering
\caption{\textbf{Initial-state allocation across all $50$ LIBERO states ($0$--$49$).} Initial-state blocks separate training and calibration from held-out transfer; within states $10$--$37$, probe train/cal/val splits separate base tasks ($28/6/6$ planned, $27/6/6$ active).}
\label{tab:app_splits}
\footnotesize
\setlength{\tabcolsep}{4.5pt}
\renewcommand{\arraystretch}{1.05}
\begin{tabularx}{\textwidth}{@{}lXl@{}}
\toprule
Initial states & Experimental role & Policies evaluated \\
\midrule
$0$ & LIBERO-MAX event suites (\textsc{Geom-140}, \textsc{Non-Geom-120}) & \textsc{4B}/\textsc{9B}/\textsc{27B-SFT}, \textsc{27B-RL}, \textsc{4B-RL} \\
$1$--$3$ & Early diagnostics; cross-family \captain{} $2{\times}2$ (with state $0$, inside \captain{}'s training pool) & \textsc{4B-SFT}, \textsc{4B-RL} (\textsc{s42}), \captain{} \\
$4$--$6$ & Diagnostic $2{\times}2$, public telemetry rule and prompted VLM judges (e.g., \textsc{G3}, \textsc{G5} in App.~\ref{app:diagnostics_vis}) & \textsc{4B-RL}, \textsc{9B}/\textsc{27B-SFT}, \textsc{27B-RL} \\
$7$--$9$ & Development own-prefix $2{\times}2$, partial edits, $9\text{B}$/$27\text{B}$ cross-scale $2{\times}2$ & \textsc{4B-RL}, \textsc{9B}/\textsc{27B-SFT}, \textsc{27B-RL} \\
$10$--$37$ & RL training and visual probe train/cal/val; states $11$--$16$ also serve as \captain{}'s official held-out confirmation split (no verifier used) & \textsc{4B-RL} (\textsc{s42}/\textsc{s43}/\textsc{s44}), \captain{} ($11$--$16$) \\
$38$--$39$ & Static task protection (shared across development and prospective evaluation) & \textsc{4B-RL} (\textsc{s42}/\textsc{s43}/\textsc{s44}) \\
\apphi{40--42} & \textbf{Prospective zero-retrain transfer (one-shot unsealing)} & \textsc{4B-RL} (\textsc{s43}, \textsc{s44}) \\
\apphi{43--45} & \textbf{Independent blind confirmation of frozen controllers (zero retrain/recal.)} & \textsc{4B-RL} (\textsc{s43}, \textsc{s44}) \\
$46$--$49$ & Permanently held out ($0$ frames evaluated) & None \\
\bottomrule
\end{tabularx}
\end{table}

\begin{table}[ht]
\centering
\caption{\textbf{Three-seed native \textsc{4B-RL} baseline profile (\textsc{s42}, \textsc{s43}, \textsc{s44}).} Mean $\pm$ sample SD under the RL decode schedule ($T{=}1.0$, $\text{top-}p{=}0.95$); Table~\ref{tab:app_full_stream} (Native Static) uses paired prospective decode seeds on \textsc{s43}/\textsc{s44} ($121/160{=}75.6\%$).}
\label{tab:app_baseline_profile}
\footnotesize
\setlength{\tabcolsep}{4.5pt}
\renewcommand{\arraystretch}{1.05}
\begin{tabularx}{\textwidth}{@{}lrrX@{}}
\toprule
Evaluation benchmark & $N$ & Mean $\pm$ SD ($\%$) & Per-seed breakdown / accounting note \\
\midrule
Static unseen (states $38$--$39$) & $80$ & $81.3 \pm 1.3$ & $66/80$ (\textsc{s42}), $65/80$ (\textsc{s43}), $64/80$ (\textsc{s44}) \\
LIBERO-MAX mixed continuation & $160$ & $66.3 \pm 2.7$ & Conservative retry accounting ($66.7 \pm 3.1\%$ primary) \\
\textsc{Non-Geom-120} controls & $120$ & $71.1 \pm 2.7$ & Primary accounting ($70.6 \pm 1.7\%$ conservative) \\
\textsc{Geom-140} relocations & $140$ & $46.7 \pm 4.6$ & $72/140$ (\textsc{s42}), $65/140$ (\textsc{s43}), $59/140$ (\textsc{s44}) \\
Fixed-prefix slip-drop (unseen) & $100$ & \auditdelta{5.0 \pm 2.0} & Native recovery collapses without dialogue clearing \\
\bottomrule
\end{tabularx}
\end{table}

\begin{table}[ht]
\centering
\caption{\textbf{Dynamic GRPO training, visual probe supervision, and frozen calibration thresholds.} All probe weights and thresholds listed here are fitted on states $10$--$37$ and frozen prior to prospective and blind evaluation.}
\label{tab:app_train_cal}
\footnotesize
\setlength{\tabcolsep}{4.5pt}
\renewcommand{\arraystretch}{1.05}
\begin{tabularx}{\textwidth}{@{}lX@{}}
\toprule
Component & Specification \\
\midrule
Dynamic GRPO (\textsc{4B-RL}) & Initialized from \textsc{4B-SFT} (\texttt{enable\_thinking=false}); $80$ \texttt{veRL} updates; binary terminal reward; DAPO filtering; learning rate $10^{-6}$; $4{\times}8$ rollouts ($2{,}560$ trajectories, $32.1$ H20 GPU-h on \textsc{s42}, $28.8$ H20 GPU-h driver on \textsc{s44} (\textsc{s43} full total not logged); planned $50\%$ static, $25\%$ target relocation, $25\%$ receptacle relocation with fallback, no synthetic post-grasp slips); $297/297$ vision tensors frozen; states $10$--$37$ ($1{,}120$ states). \\
Visual probe supervision & $27/6/6$ active train/cal/val tasks ($1{,}938$ train frames; $1{,}057$ scripted lifted hard negatives at $8.5$/$11.5$/$14.5$ cm split $754/154/149$); clean calibration \textsc{Supported} set has $0/195$ physical empties (vs.\ $26/482$ noisy); $23{,}040$-d frozen vision merger, $L_2$ logistic regression ($C{=}1.0$, $3$-fold CV). \\
Single-frame thresholds & Single-frame probe $z > -1.9591$ ($\le 5\%$ calibration FP); Strict single-frame probe $z > -0.0852$ ($0/195$ cal FP, $0/264$ \textsc{ID-val} FP, $205/206$ cal Empty). \\
Anchor-delta thresholds & Dual-view Anchor-delta $\theta{=}7.0489$, $\tau_f{=}-9.6244$; Wrist-only Anchor-delta $\theta{=}6.2612$, $\tau_f{=}-10.4422$; \textsc{Direct-Hold} $\Delta$ $\theta{=}2.3125$, $\tau_f{=}0.5000$ (single-frame $2.8750$). \\
\bottomrule
\end{tabularx}
\end{table}

\begin{table}[ht]
\centering
\caption{\textbf{Prespecified $11$-hypothesis Holm family on prospective seeds (\textsc{s43}/\textsc{s44}).} ``Anchor-delta'' here denotes the turn-boundary controller ($\le 4$ checks/episode). All raw $p$-values use exact whole-task cluster sign-flip permutations; Holm step-down correction spans all $11$ endpoints.}
\label{tab:app_holm}
\footnotesize
\setlength{\tabcolsep}{4pt}
\renewcommand{\arraystretch}{1.05}
\begin{tabularx}{\textwidth}{@{}lXrrrr@{}}
\toprule
Endpoint & Paired contrast & $N$ & $\Delta$ (pp) & Raw $p$ & Holm $p$ \\
\midrule
Dropped success & Anchor-delta $-$ Monitor only & $140$ & \auditdelta{+16.4} & $0.000122$ & \auditdelta{0.00134} \\
Dropped success & Warning-blind Anchor-delta ($40$) $-$ Monitor only ($17$) & $140$ & $+16.4$ & $0.000122$ & $0.00134$ \\
All-candidate ITT & Anchor-delta $-$ Monitor only & $240$ & $+9.6$ & $0.000122$ & $0.00134$ \\
Protected clears & Anchor-delta $-$ Single-frame & $680$ & \auditdelta{-4.9} & $0.000275$ & \auditdelta{0.00220} \\
Joint Dropped+Intact & Anchor-delta $-$ Random clearing & $280$ & $+6.4$ & $0.000732$ & $0.00513$ \\
Dropped success & Anchor-delta $-$ Native & $140$ & $+15.7$ & $0.001312$ & $0.00787$ \\
Protected clears & Anchor-delta $-$ Warning only & $680$ & $-7.2$ & $0.001572$ & $0.00787$ \\
Dropped excl.\ Object & Anchor-delta ($31$) $-$ Monitor only ($17$) & $91$ & $+15.4$ & $0.003906$ & $0.01563$ \\
\midrule
Dropped success & Anchor-delta $-$ Warning only & $140$ & $+2.9$ & $0.125000$ & $0.37500$ \\
Dropped success & Anchor-delta $-$ Single-frame & $140$ & $0.0$ & $1.000000$ & $1.00000$ \\
Dropped success & Anchor-delta $-$ Warning-blind Anchor-delta & $140$ & $0.0$ & $1.000000$ & $1.00000$ \\
\bottomrule
\end{tabularx}
\end{table}

\FloatBarrier
\section{Counterfactual Auditing Protocol}
\label{app:protocol}

Algorithm~\ref{alg:audit} defines our four-way counterfactual post-grasp branching protocol. Within each physical condition $p \in \{\text{Dropped}, \text{Intact}\}$, the harness saves the post-intervention snapshot $S_p$ and captures a single shared dual-view observation card $c_p$, then explicitly restores and verifies $S_p$ before running each dialogue continuation so that simulator state, persistent Python namespace, remaining step budget, and fresh visual observations remain strictly identical across \emph{Retain} and \emph{Clear}.

Table~\ref{tab:app_eligibility} summarizes eligibility counts and cohort denominators across prospective, blind, and official \captain{} held-out evaluations, while Table~\ref{tab:app_phys_replay} specifies the qualification gates, physical drop regimes, neutral-history token matching, and replay checks. Target objects are parsed directly from the LIBERO symbolic goal predicate, and candidate cutpoints are selected deterministically before any memory intervention runs. Table~\ref{tab:app_beh_def} gives the deterministic behavioral indicator rules applied with zero manual annotation, and Table~\ref{tab:app_examples} shows the exact message-level structure of our cutpoint context interventions on a shared crossover prefix.

\begin{algorithm}[ht]
\caption{Counterfactual Dialogue Memory Audit (Paired $2\times 2$ Post-Grasp Branching)}
\label{alg:audit}
\footnotesize
\begin{algorithmic}[1]
\STATE \textbf{Input:} Policy $\pi$, candidate episodes $\{e_i\}_{i=1}^M$, paired decode seed schedule $s(i,t)$.
\FOR{each candidate episode $e_i$}
  \STATE Run native policy $\pi$ to obtain a prefix trajectory and log per-turn simulator, Python kernel, and dialogue states.
  \STATE Filter and rank eligible post-grasp turns; select the first cutpoint $t^\star$ passing drop-acceptance and replay checks (or mark $e_i$ ineligible before any intervention).
  \STATE Save base prefix snapshot $S_{t^\star} = (\sigma_{t^\star}, \mathcal{N}_{t^\star}, B_{t^\star})$ and prior dialogue $H_{t^\star}$.
  \FOR{each physical condition $p \in \{\text{Dropped}, \text{Intact}\}$}
    \STATE Restore $S_{t^\star}$; if $p=\text{Dropped}$, apply the designated drop protocol (Table~\ref{tab:app_phys_replay}) and verify invariants (byte-identical public telemetry, namespace, budget, and non-target poses).
    \STATE Save physical-branch snapshot $S_p = (\sigma_p, \mathcal{N}_{t^\star}, B_{t^\star})$ and capture one shared fresh dual-view observation card $c_p$.
    \FOR{each dialogue condition $h \in \{\text{Retain}, \text{Clear}\}$}
      \STATE Restore $S_p$ and verify state parity with $S_p$ before continuation.
      \STATE Construct prompt $[S, H_{t^\star}, c_p]$ if $h=\text{Retain}$ or $[S, c_p]$ if $h=\text{Clear}$ (same system/task prompt $S$).
      \STATE Continue $\pi$ under paired decode seeds $s(i,t)$ until termination; record terminal task success $Y_{i,p,h}$ and programmatic behavioral indicators (Table~\ref{tab:app_beh_def}).
    \ENDFOR
  \ENDFOR
\ENDFOR
\STATE Estimate $\Delta_{\text{drop}}, \Delta_{\text{intact}}, \bar{\Delta}_{\text{agg}}$, and $\tau = \Delta_{\text{drop}} - \Delta_{\text{intact}}$ via whole-task cluster bootstrap CIs and exact two-sided task sign-flip tests.
\end{algorithmic}
\end{algorithm}

\begin{table}[ht]
\centering
\caption{\textbf{Eligibility, cutpoint timing, and evaluation cohort denominators.} Each row states its own denominator; $t^\star$ denotes the selected policy-turn cutpoint and $t_a$ the grasp-confirmation turn ($x_a$ its cached visual anchor). Note that the two counts of $131/140$ in Panel~B reflect distinct selection rules: offline moving-physics eligibility versus the common online applied intersection.}
\label{tab:app_eligibility}
\footnotesize
\setlength{\tabcolsep}{4pt}
\renewcommand{\arraystretch}{1.05}
\begin{tabularx}{\textwidth}{@{}lr>{\raggedright\arraybackslash}X@{}}
\toprule
Cohort / quantity & Count & Definition and exclusion accounting \\
\midrule
\apppanel{3}{A. Prospective \textsc{4B-RL} audit (initial states $40$--$42$, \textsc{s43}/\textsc{s44})}
Eligible prefixes & \apphi{140/240} & One selected cutpoint per eligible candidate episode \\
Excluded candidates & $100/240$ & $17$ no anchor, $43$ no eligible lift ($\ge 60$ st.\ left), $40$ site/replay reject \\
\quad At grasp confirmation ($t^\star{=}t_a$) & $133/140$ & $31$ single-turn transport; $102$ reject moving sites ($277$ no safe drop site, $13$ state-check failures) \\
\quad Later in transport ($t^\star{>}t_a$) & $7/140$ & $2$ \texttt{mid\_transport}, $2$ \texttt{post\_lift}, $3$ \texttt{pre\_placement} ($0/7$ intact FP vs.\ $x_a$) \\
\midrule
\apppanel{3}{B. Separate follow-up evaluations on the $140$ prospective prefixes}
Moving-physics offline audit & $131/140$ & Paired offline continuations after motion begins ($1$ early end, $8$ \texttt{holding=False}) \\
Standard online applied slips & $131/140$ & Shared injected subset across core matched controllers (Native/Pure-Visual: $132$) \\
Random-phase online applied slips & $117/140$ & Shared injected subset across all $8$ controllers ($109$ non-zero offset $\phi_i{\neq}0$) \\
\midrule
\apppanel{3}{C. Blind \textsc{4B-RL} evaluation (initial states $43$--$45$, \textsc{s43}/\textsc{s44})}
Eligible prefixes & \apphi{142/240} & Remaining $98$ ineligible candidates run full unperturbed loops in ITT ($240$) \\
Realized online drops & $136$--$139/142$ & Per-controller applied counts vary slightly under live serving (Table~\ref{tab:app_blind_split}A) \\
\midrule
\apppanel{3}{D. Official \captain{} held-out confirmation (initial states $11$--$16$)}
Eligible prefixes & \apphi{142/240} & $28$ of $40$ LIBERO tasks covered; $89$ no valid cut, $9$ non-target freeze-reject \\
\bottomrule
\end{tabularx}
\end{table}

\begin{table}[ht]
\centering
\caption{\textbf{Qualification gates, physical drop protocols, neutral-history matching, and replay checks.} Here $t$ denotes the policy turn, $t_a$ the grasp-confirmation turn, and $w$ the gripper width. All drop regimes consume zero control steps and preserve byte-identical public telemetry and Python namespaces at the cutpoint.}
\label{tab:app_phys_replay}
\footnotesize
\setlength{\tabcolsep}{4.5pt}
\renewcommand{\arraystretch}{1.05}
\begin{tabularx}{\textwidth}{@{}lX@{}}
\toprule
Protocol component & Exact specification \\
\midrule
Eligibility gates & Active anchor $t_a$; remaining budget $\ge 60$ steps; $t<60$; public \texttt{holding=True}; grip goal $\le 0.05$; $0.002 < w < 0.077$ m; target in contact with \texttt{robot0\_base} and lifted $\ge 4$ cm. \\
Stage ranking & Deterministic rotation $(11027{+}i)\bmod 3$ over \texttt{mid\_transport} ($\ge 4$ cm or $10^\circ$), \texttt{post\_lift} (vertical lift $\ge 4$ cm), and \texttt{pre\_placement} ($t{-}t_a{\ge}2$, latest first); \texttt{post\_anchor} ($t{=}t_a$) fallback. \\
Standard/displaced drop acceptance & Byte-identical telemetry/namespace; $0$ steps consumed; non-targets frozen; $>80$ visible target pixels ($\ge 2$ px margin); stable ($\text{speed}\le 0.03$) after $80$ settle substeps; zero robot contact. \\
Standard / Displaced & Standard settles $6$--$10$ cm from pre-drop (med.\ $8.0$ cm from spawn). Displaced requires $\ge 15$ cm from spawn ($135$ strict, med.\ $17.2$ cm, $20.4$ cm shift; $4$ workspace-capped $13.2$--$14.7$ cm; $1$ excluded after $29{,}696$ checks). \\
Moving physics drop & Advances $\ge 12$ steps and ($\ge 4$ cm or $10^\circ$) post-$x_a$ (med.\ $11.4$ cm, IQR $11.1$--$11.5$ cm, $0\%$ identical frames); locks arm/finger joints, disables finger collision for $80$ MuJoCo substeps, then integrates $320$ gravity settle substeps ($0.8$ s, $0$ steps; $8/131$ with speed $>3$ cm/s retained). \\
Random-phase physics & $140$ prefixes stratified across $12$ polling phases $\phi_i\in\{0,\dots,11\}$ (seed $220042$, $11$--$12$/phase; $129$ with $\phi_i{\neq}0$); gravity drop at post-anchor step $12{+}\phi_i$; at $\phi_i{=}0$, $7/8$ detected AP fire at $0$ st.; at $\phi_i{\neq}0$, $80/85$ take $1$--$11$ st.\ (med.\ $7.0$). \\
Neutral \& replay & Neutral history matches token count at $1.000000$ ratio via \texttt{/tokenize} ($280/280$; $1$ empty call \textsc{s43}/$i{=}74$ kept as failure). Exact-key pre-trigger reuse: $4{,}030/5{,}869$ (AP), $4{,}626/9{,}112$ (Single/Halt), $4{,}118/6{,}204$ (Warning). \\
\bottomrule
\end{tabularx}
\end{table}

\begin{table}[ht]
\centering
\caption{\textbf{Operational definitions of behavioral indicators (\textsc{4B-RL}, Table~\ref{tab:behavior}A and Table~\ref{tab:app_behavior}).} All indicators are extracted deterministically from execution traces and simulator kinematics with zero manual annotation.}
\label{tab:app_beh_def}
\footnotesize
\setlength{\tabcolsep}{4.5pt}
\renewcommand{\arraystretch}{1.05}
\begin{tabularx}{\textwidth}{@{}lX@{}}
\toprule
Indicator & Exact programmatic criterion after cutpoint $t^\star$ \\
\midrule
First-turn re-observation & Turn $1$ invokes any perception call (\texttt{look}, \texttt{find}, \texttt{measure}, \texttt{to\_world}, \texttt{segment}, \texttt{detect}, \texttt{locate}) with no goal-directed motion in turn $1$. \\
First physical action & First non-\texttt{dry\_run} call among \texttt{goto}, \texttt{arc}, \texttt{rim\_pick}, \texttt{gripper} consuming $\ge 1$ control step (partitioned into four mutually exclusive classes below). \\
\quad Closed $\to$ goal & \texttt{goto} moving toward goal ($\ge 5$ cm closer in $xy$, endpoint $\le 18$ cm from goal, closer to goal than object) with no gripper-open command (\texttt{action[3]<0}). \\
\quad Early open & Any gripper-open command (\texttt{action[3]<0}) during the first physical call while cutpoint TCP lies $> 18$ cm horizontally from goal. \\
\quad Re-approach object & Not goal-directed, and either \texttt{rim\_pick}, closed \texttt{gripper}, or endpoint $\le 12$ cm from object moving $\ge 1$ cm closer. \\
\quad Other / none & Remaining first physical motions, or termination without an executable action (counted as failure in success; excluded from valid first-move denominators where noted). \\
Strict $4$-cell switch & Prefix shows \emph{Closed $\to$ goal} in both Dropped/Intact $+$ Retain, switching to \emph{First-turn re-observation} without \emph{Closed $\to$ goal} in both Dropped/Intact $+$ Clear. \\
Intact contact loss & Before arriving $\le 18$ cm from goal, physical contact drops for $\ge 3$ consecutive steps; labeled \emph{open} if \texttt{action[3]<0} within preceding $10$ steps, else \emph{passive}. \\
\bottomrule
\end{tabularx}
\end{table}

\begin{table}[ht]
\centering
\caption{\textbf{Message-level structure of cutpoint context interventions on a shared prefix.} Representative crossover prefix (\texttt{libero\_object/9}, \textsc{s43}, $i{=}87$, state $40$, after turn $3$, $5$ prior images: \emph{``Pick the orange juice and place it in the basket''}). Every arm preserves the identical system prompt, Python kernel, step budget, and refreshed card unless explicitly altered.}
\label{tab:app_examples}
\footnotesize
\setlength{\tabcolsep}{3.5pt}
\renewcommand{\arraystretch}{1.04}
\begin{tabularx}{\textwidth}{@{}lXlX@{}}
\toprule
Intervention & Intermediate turns (turns $1$--$3$) & Prior imgs & Final refreshed cutpoint card \\
\midrule
Retain & Full assistant code + tool receipts (\texttt{holding=True}) & Kept (all) & Fresh dual views + \texttt{robot.state()} (\texttt{holding=True}) \\
Drop past camera images & Full assistant code + tool receipts & Removed & Identical ($84.6\%$ mean tokens retained) \\
Drop past assistant plans & Assistant code $\to$ neutral placeholder; receipts kept & Kept (all) & Identical to Retain \\
Edit receipts and card & Prior grasp receipt $\to$ explicit empty-slip notice & Kept (all) & Card holding string $\to$ identical empty-slip notice \\
Neutral history & Neutral format-check turns (exact $1.000000$ token ratio) & Removed & Identical to Retain \\
Clear + inspect prompt & Discarded ($0$ prior turns) & Removed & Retain card + neutral visual-check reminder \\
Omit card holding field & Identical to Retain / Clear & Kept / Rem. & \texttt{closed, holding (...)} $\to$ \texttt{closed} \\
Reset card (native empty) & Full assistant code + tool receipts & Kept (all) & \texttt{closed fully (empty, or something thin)} \\
\apphi{Clear} & Discarded ($0$ prior turns) & Removed & Identical to Retain \\
\bottomrule
\end{tabularx}
\end{table}

\section{Robustness of Memory Effects}
\label{app:robustness}

This section tests whether the post-grasp clearing reversal and cross-policy gap persist across LIBERO suites, model scales, perturbation regimes, and equal-weight task matching, using unified $20{,}000$-draw whole-task cluster bootstrapping and exact two-sided task sign-flip permutations. On \textsc{4B-RL}, every LIBERO suite individually exhibits a positive dropped gain, a negative intact penalty, and a large sign reversal; on official held-out \captain{} (states $11$--$16$), all four suites exhibit positive interactions $\tau > 0$, including \texttt{libero\_goal} where both conditional effects are negative yet the intact penalty is larger (Table~\ref{tab:app_suites}). Table~\ref{tab:app_full_reversal} reports raw counts and $\tau$ inference across all $22$ factorial cohorts (including \textsc{27B} sensitivity checks), while Table~\ref{tab:app_indep_ci} gives condition-specific dropped and intact $95\%$ CIs for the $15$ primary and perturbation cohorts plus the Figure~\ref{fig:agg_masking} joint balanced aggregate interval on \textsc{4B-RL} moving physics. Under equal-weight matching across shared LIBERO tasks, both the intact-cost gap and the interaction gap between \fastrua{} and \captain{} persist, and the interaction gap remains statistically significant after excluding the Object suite (Table~\ref{tab:app_common_tasks}); far-displaced and moving-physics reversals remain consistent across task subsets and seeds (Table~\ref{tab:app_displaced}).

\begin{table}[ht]
\centering
\caption{\textbf{Effects of clearing dialogue by LIBERO suite on \textsc{4B-RL} and \captain{}.} Arrows connect successful continuations under Retain and Clear; $\tau{=}\Delta_{\text{drop}}{-}\Delta_{\text{intact}}$ uses unrounded rates. Suite estimates are descriptive; pooled CIs appear in Tables~\ref{tab:app_full_reversal}--\ref{tab:app_indep_ci}.}
\label{tab:app_suites}
\footnotesize
\setlength{\tabcolsep}{4.5pt}
\renewcommand{\arraystretch}{1.05}
\begin{tabular*}{\textwidth}{@{\extracolsep{\fill}}lrrrrrr@{}}
\toprule
& & Dropped & Intact & \multicolumn{3}{c}{Clearing effects (pp)} \\
\cmidrule(lr){5-7}
LIBERO suite & $N$ & Retain $\to$ Clear & Retain $\to$ Clear & $\Delta_{\text{drop}}$ & $\Delta_{\text{intact}}$ & $\tau$ \\
\midrule
\apppanel{7}{A. \fastrua{} \textsc{4B-RL}, standard drop (prospective states $40$--$42$, \textsc{s43}/\textsc{s44})}
Spatial & $15$ & $0\to 8$ & $15\to 7$ & \auditdelta{+53.3} & \auditdelta{-53.3} & $+106.7$ \\
Object & $49$ & $1\to 45$ & $49\to 18$ & \auditdelta{+89.8} & \auditdelta{-63.3} & $+153.1$ \\
Goal & $31$ & $5\to 16$ & $28\to 24$ & \auditdelta{+35.5} & \auditdelta{-12.9} & $+48.4$ \\
Long (\texttt{libero\_10}) & $45$ & $2\to 18$ & $28\to 13$ & \auditdelta{+35.6} & \auditdelta{-33.3} & $+68.9$ \\
Equal-suite mean & -- & -- & -- & \auditdelta{+53.5} & \auditdelta{-40.7} & $+94.3$ \\
Pooled & $140$ & $8\to 87$ & $120\to 62$ & \auditdelta{+56.4} & \auditdelta{-41.4} & $+97.9$ \\
\midrule
\apppanel{7}{B. \captain{}, standard drop (official held-out states $11$--$16$)}
Spatial & $35$ & $24\to 31$ & $34\to 34$ & \auditdelta{+20.0} & \auditdelta{0.0} & $+20.0$ \\
Object & $48$ & $37\to 43$ & $46\to 46$ & \auditdelta{+12.5} & \auditdelta{0.0} & $+12.5$ \\
Goal & $37$ & $27\to 26$ & $33\to 29$ & \auditdelta{-2.7} & \auditdelta{-10.8} & $+8.1$ \\
Long (\texttt{libero\_10}) & $22$ & $1\to 2$ & $3\to 1$ & \auditdelta{+4.5} & \auditdelta{-9.1} & $+13.6$ \\
Pooled & $142$ & $89\to 102$ & $116\to 110$ & \auditdelta{+9.2} & \auditdelta{-4.2} & $+13.4$ \\
\bottomrule
\end{tabular*}
\end{table}

\begin{table}[ht]
\centering
\caption{\textbf{Full raw counts, $95\%$ CIs, and exact $p$-values for all $22$ factorial cohorts (Table~\ref{tab:reversal}).} Column $n{\times}r$ denotes $n$ unique prefixes each evaluated over $r$ paired suffix replicates ($1$ per cell unless $r{=}2$). CIs and $p$-values correspond to $\tau$. In neutral-history rows, the Clear column reports the length-matched neutral replacement. Pooled \textsc{4B-RL} yields $41$ vs.\ $0$ strict crossovers ($^\ddagger$omit holding: $49$ vs.\ $0$); $^\S$\captain{} $0$--$3$ spans $25$ tasks. Sensitivity checks: excluding $1$ infra-replayed \textsc{27B-SFT} prefix gives $\tau{=}+83.3$ pp; flipping $2$ timed-out \textsc{27B-RL} Dropped+Retain runs to success gives $\tau{=}+101.6$ pp.}
\label{tab:app_full_reversal}
\footnotesize
\setlength{\tabcolsep}{2.2pt}
\renewcommand{\arraystretch}{1.02}
\begin{tabularx}{\textwidth}{@{}>{\raggedright\arraybackslash}Xrrrrrrrrr@{}}
\toprule
& & \multicolumn{2}{c}{Dropped grasp} & \multicolumn{2}{c}{Intact grasp} & \multicolumn{3}{c}{Clearing effect (pp)} & \\
\cmidrule(lr){3-4}\cmidrule(lr){5-6}\cmidrule(lr){7-9}
Cohort / evaluation regime & $n{\times}r$ & Retain & Clear & Retain & Clear & $\Delta_{\text{drop}}$ & $\Delta_{\text{intact}}$ & $\tau$ [$95\%$ CI] & Exact $p$ \\
\midrule
\apppanel{10}{A. \fastrua{} \textsc{4B-RL} development and prospective cohorts}
\textsc{4B-SFT} $\to$ \textsc{4B-RL} (\textsc{s42}) & $48{\times}2$ & $10/96$ & $58/96$ & $79/96$ & $49/96$ & \auditdelta{+50.0} & \auditdelta{-31.3} & $+81.3\;[+61.7,+100.0]$ & $1.0{\times}10^{-7}$ \\
\textsc{4B-RL} own (\textsc{s42}, dev.) & $58{\times}2$ & $16/116$ & $74/116$ & $98/116$ & $61/116$ & \auditdelta{+50.0} & \auditdelta{-31.9} & $+81.9\;[+57.3,+106.4]$ & $8.9{\times}10^{-7}$ \\
Prospective \textsc{4B-RL} (\textsc{s43}) & $70{\times}1$ & $7/70$ & $46/70$ & $59/70$ & $30/70$ & \auditdelta{+55.7} & \auditdelta{-41.4} & $+97.1\;[+71.0,+122.1]$ & $4.8{\times}10^{-7}$ \\
Prospective \textsc{4B-RL} (\textsc{s44}) & $70{\times}1$ & $1/70$ & $41/70$ & $61/70$ & $32/70$ & \auditdelta{+57.1} & \auditdelta{-41.4} & $+98.6\;[+75.3,+120.0]$ & $6.0{\times}10^{-7}$ \\
Prospective pooled (standard) & $140{\times}1$ & $8/140$ & $87/140$ & $120/140$ & $62/140$ & \auditdelta{+56.4} & \auditdelta{-41.4} & $+97.9\;[+76.8,+118.0]$ & $4.5{\times}10^{-8}$ \\
\quad Neutral history ($1.00{\times}$) & $140{\times}1$ & $8/140$ & $84/140$ & $120/140$ & $67/140$ & \auditdelta{+54.3} & \auditdelta{-37.9} & $+92.1\;[+72.3,+110.9]$ & $3.0{\times}10^{-8}$ \\
\quad Omit card holding field$^\ddagger$ & $140{\times}1$ & $8/140$ & $98/140$ & $121/140$ & $56/140$ & \auditdelta{+64.3} & \auditdelta{-46.4} & $+110.7\;[+90.1,+129.5]$ & $7.5{\times}10^{-9}$ \\
\quad Excl.\ Object suite & $91{\times}1$ & $7/91$ & $42/91$ & $71/91$ & $44/91$ & \auditdelta{+38.5} & \auditdelta{-29.7} & $+68.1\;[+47.1,+87.2]$ & $4.6{\times}10^{-5}$ \\
Displaced drop ($\ge 15$ cm) & $135{\times}1$ & $10/135$ & $73/135$ & $115/135$ & $61/135$ & \auditdelta{+46.7} & \auditdelta{-40.0} & $+86.7\;[+65.3,+107.0]$ & $1.5{\times}10^{-7}$ \\
Moving physics (MuJoCo) & $131{\times}1$ & $24/131$ & $82/131$ & $113/131$ & $58/131$ & \auditdelta{+44.3} & \auditdelta{-42.0} & $+86.3\;[+65.4,+106.6]$ & $1.5{\times}10^{-8}$ \\
\midrule
\apppanel{10}{B. \fastrua{} cross-scale models (\textsc{9B-SFT}, \textsc{27B-SFT}, \textsc{27B-RL})}
\textsc{9B-SFT} standard & $59{\times}1$ & $6/59$ & $18/59$ & $48/59$ & $32/59$ & \auditdelta{+20.3} & \auditdelta{-27.1} & $+47.5\;[+29.3,+67.2]$ & $4.6{\times}10^{-5}$ \\
\textsc{27B-SFT} standard & $61{\times}1$ & $6/61$ & $37/61$ & $50/61$ & $31/61$ & \auditdelta{+50.8} & \auditdelta{-31.1} & $+82.0\;[+60.7,+101.8]$ & $1.3{\times}10^{-6}$ \\
\textsc{27B-RL} standard & $64{\times}1$ & $9/64$ & $51/64$ & $61/64$ & $36/64$ & \auditdelta{+65.6} & \auditdelta{-39.1} & $+104.7\;[+83.3,+125.4]$ & $3.0{\times}10^{-8}$ \\
\quad Neutral history ($1.00{\times}$) & $64{\times}1$ & $9/64$ & $47/64$ & $61/64$ & $35/64$ & \auditdelta{+59.4} & \auditdelta{-40.6} & $+100.0\;[+77.4,+123.0]$ & $6.0{\times}10^{-8}$ \\
\quad Excl.\ Object suite & $37{\times}1$ & $9/37$ & $25/37$ & $34/37$ & $20/37$ & \auditdelta{+43.2} & \auditdelta{-37.8} & $+81.1\;[+57.1,+105.6]$ & $3.1{\times}10^{-5}$ \\
\quad Displaced drop ($\ge 15$ cm) & $58{\times}1$ & $13/58$ & $43/58$ & $56/58$ & $35/58$ & \auditdelta{+51.7} & \auditdelta{-36.2} & $+87.9\;[+67.9,+108.5]$ & $4.8{\times}10^{-7}$ \\
\quad Moving physics (MuJoCo) & $62{\times}1$ & $13/62$ & $42/62$ & $56/62$ & $30/62$ & \auditdelta{+46.8} & \auditdelta{-41.9} & $+88.7\;[+66.1,+112.5]$ & $1.2{\times}10^{-7}$ \\
\midrule
\apppanel{10}{C. Cross-family \captain{}}
\captain{} standard ($0$--$3$)$^\S$ & $89{\times}1$ & $52/89$ & $74/89$ & $76/89$ & $74/89$ & \auditdelta{+24.7} & \auditdelta{-2.2} & $+27.0\;[+14.6,+40.0]$ & $6.3{\times}10^{-4}$ \\
\quad Neutral history ($1.00{\times}$) & $89{\times}1$ & $52/89$ & $68/89$ & $76/89$ & $75/89$ & \auditdelta{+18.0} & \auditdelta{-1.1} & $+19.1\;[+8.0,+30.1]$ & $0.0062$ \\
\quad Displaced drop ($\ge 15$ cm) & $76{\times}1$ & $44/76$ & $56/76$ & $63/76$ & $61/76$ & \auditdelta{+15.8} & \auditdelta{-2.6} & $+18.4\;[+7.7,+29.2]$ & $0.0073$ \\
\quad Moving physics (MuJoCo) & $83{\times}1$ & $56/83$ & $67/83$ & $68/83$ & $70/83$ & \auditdelta{+13.3} & \auditdelta{+2.4} & $+10.8\;[+1.1,+20.7]$ & $0.0781$ \\
\captain{} held-out ($11$--$16$) & $142{\times}1$ & $89/142$ & $102/142$ & $116/142$ & $110/142$ & \auditdelta{+9.2} & \auditdelta{-4.2} & $+13.4\;[+3.3,+24.6]$ & $0.0333$ \\
\bottomrule
\end{tabularx}
\end{table}

\begin{table}[ht]
\centering
\caption{\textbf{Condition-specific dropped and intact clearing-effect $95\%$ task-cluster CIs and exact sign-flip $p$-values (pp).} Unified $20{,}000$-draw cluster bootstrap matching our open-source auditing toolkit.}
\label{tab:app_indep_ci}
\footnotesize
\setlength{\tabcolsep}{4pt}
\renewcommand{\arraystretch}{1.04}
\begin{tabularx}{\textwidth}{@{}Xrrr@{}}
\toprule
Cohort / evaluation regime & $N$ & $\Delta_{\text{drop}}$ [$95\%$ CI] ($p$) & $\Delta_{\text{intact}}$ [$95\%$ CI] ($p$) \\
\midrule
\textsc{4B-RL} pooled (standard) & $140$ & \auditdelta{+56.4} $[+44.6,+67.9]$ ($3.0{\times}10^{-8}$) & \auditdelta{-41.4} $[-54.4,-27.8]$ ($1.2{\times}10^{-5}$) \\
\quad \textsc{4B-RL} length-matched neutral & $140$ & $+54.3\;[+40.4,+67.2]$ ($7.2{\times}10^{-7}$) & $-37.9\;[-49.3,-25.9]$ ($4.3{\times}10^{-6}$) \\
\quad \textsc{4B-RL} displaced ($\ge 15$ cm) & $135$ & $+46.7\;[+33.3,+58.9]$ ($2.1{\times}10^{-6}$) & $-40.0\;[-52.9,-26.2]$ ($2.5{\times}10^{-5}$) \\
\quad \textsc{4B-RL} moving physics & $131$ & \auditdelta{+44.3} $[+28.1,+59.7]$ ($5.3{\times}10^{-5}$) & \auditdelta{-42.0} $[-54.0,-29.8]$ ($6.6{\times}10^{-7}$) \\
\midrule
\textsc{9B-SFT} standard & $59$ & $+20.3\;[+5.4,+34.9]$ ($0.0269$) & $-27.1\;[-43.4,-12.1]$ ($0.0039$) \\
\textsc{27B-SFT} standard & $61$ & $+50.8\;[+30.5,+70.0]$ ($2.0{\times}10^{-4}$) & $-31.1\;[-46.0,-16.9]$ ($6.7{\times}10^{-4}$) \\
\textsc{27B-RL} standard & $64$ & \auditdelta{+65.6} $[+45.9,+83.3]$ ($5.0{\times}10^{-6}$) & \auditdelta{-39.1} $[-53.6,-24.6]$ ($6.1{\times}10^{-5}$) \\
\quad \textsc{27B-RL} length-matched neutral & $64$ & $+59.4\;[+39.7,+76.9]$ ($1.5{\times}10^{-5}$) & $-40.6\;[-56.5,-25.8]$ ($1.5{\times}10^{-5}$) \\
\quad \textsc{27B-RL} displaced ($\ge 15$ cm) & $58$ & $+51.7\;[+34.9,+68.9]$ ($1.5{\times}10^{-5}$) & $-36.2\;[-50.8,-21.8]$ ($2.4{\times}10^{-4}$) \\
\quad \textsc{27B-RL} moving physics & $62$ & $+46.8\;[+29.8,+64.1]$ ($3.1{\times}10^{-5}$) & $-41.9\;[-56.9,-27.1]$ ($1.5{\times}10^{-5}$) \\
\midrule
\captain{} standard ($0$--$3$) & $89$ & \auditdelta{+24.7} $[+14.6,+35.7]$ ($2.1{\times}10^{-4}$) & $-2.2\;[-6.7,+2.2]$ ($0.625$) \\
\quad \captain{} length-matched neutral & $89$ & $+18.0\;[+7.3,+28.7]$ ($0.0074$) & $-1.1\;[-4.9,+2.4]$ ($1.000$) \\
\quad \captain{} displaced ($\ge 15$ cm) & $76$ & $+15.8\;[+5.9,+26.5]$ ($0.0137$) & $-2.6\;[-7.7,+2.6]$ ($0.625$) \\
\quad \captain{} moving physics & $83$ & $+13.3\;[+5.7,+21.5]$ ($0.0059$) & $+2.4\;[-2.3,+7.5]$ ($0.625$) \\
\captain{} held-out ($11$--$16$) & $142$ & $+9.2\;[0.0,+19.1]$ ($0.106$) & $-4.2\;[-11.5,+1.4]$ ($0.375$) \\
\midrule
\multicolumn{4}{@{}p{\textwidth}@{}}{\raggedright\textit{Balanced aggregate (Figure~\ref{fig:agg_masking}):} \textsc{4B-RL} moving physics ($N{=}131$, $31$ tasks) gives $\bar{\Delta}_{\text{agg}} = +1.15\;[-8.6,+10.7]$ pp ($p{=}0.882$; $20{,}000$ joint task-cluster draws).} \\
\bottomrule
\end{tabularx}
\end{table}

\begin{table}[ht]
\centering
\caption{\textbf{Common-task equal-weight comparison across \fastrua{} and \captain{} cohorts (Table~\ref{tab:common_tasks_main}).} Each task receives equal weight after averaging within-task prefixes; paired task-level differences (\fastrua{} $-$ \captain{}) use fixed-seed $20{,}000$-draw cluster bootstrap CIs and exact sign-flip $p$-values.}
\label{tab:app_common_tasks}
\footnotesize
\setlength{\tabcolsep}{3.5pt}
\renewcommand{\arraystretch}{1.04}
\begin{tabularx}{\textwidth}{@{}>{\raggedright\arraybackslash}Xlrrrrr@{}}
\toprule
Shared task set & Policy (states) & Prefixes & $\Delta_{\text{drop}}$ (pp) & $\Delta_{\text{intact}}$ (pp) & $\tau$ (pp) & Paired diff vs.\ \captain{} [$95\%$ CI] ($p$) \\
\midrule
$21$ tasks ($0$--$3$) & \textsc{27B-RL} ($7$--$9$) & $47$ & \auditdelta{+75.4} & \auditdelta{-31.0} & $+106.3$ & $\Delta_{\text{intact}}$: $-28.6\;[-45.2,-13.1]$ ($0.0020$) \\
 & \captain{} ($0$--$3$) & $73$ & \auditdelta{+26.2} & \auditdelta{-2.4} & $+28.6$ & $\tau$: $+77.8\;[+53.6,+100.0]$ ($3.6{\times}10^{-5}$) \\
\midrule
$22$ tasks ($11$--$16$) & \textsc{27B-RL} ($7$--$9$) & $50$ & \auditdelta{+68.9} & \auditdelta{-34.1} & $+103.0$ & $\Delta_{\text{intact}}$: $-30.6\;[-50.9,-11.2]$ ($0.0083$) \\
 & \captain{} ($11$--$16$) & $115$ & \auditdelta{+8.3} & \auditdelta{-3.5} & $+11.8$ & $\tau$: $+91.2\;[+60.6,+120.8]$ ($2.8{\times}10^{-5}$) \\
\midrule
$21$ tasks ($3$-way) & \textsc{4B-RL} ($40$--$42$) & $94$ & \auditdelta{+64.1} & \auditdelta{-36.5} & $+100.6$ & $\Delta_{\text{intact}}$: $-32.9\;[-50.3,-15.2]$ ($0.0024$) \\
 & \textsc{27B-RL} ($7$--$9$) & $48$ & \auditdelta{+69.8} & \auditdelta{-31.0} & $+100.8$ & $\Delta_{\text{intact}}$: $-27.3\;[-47.3,-8.3]$ ($0.0166$) \\
 & \captain{} ($11$--$16$) & $110$ & \auditdelta{+8.7} & \auditdelta{-3.7} & $+12.4$ & Reference (official held-out split) \\
\midrule
$11$ non-Object & \textsc{4B-RL} ($40$--$42$) & $45$ & \auditdelta{+39.4} & \auditdelta{-15.2} & $+54.5$ & $\tau$: $+38.5\;[+16.4,+63.9]$ ($0.0078$) \\
 & \textsc{27B-RL} ($7$--$9$) & $21$ & \auditdelta{+47.0} & \auditdelta{-24.2} & $+71.2$ & $\tau$: $+55.2\;[+15.2,+93.0]$ ($0.0293$) \\
 & \captain{} ($11$--$16$) & $62$ & \auditdelta{+6.4} & \auditdelta{-9.7} & $+16.1$ & Reference (excl.\ Object) \\
\midrule
\multicolumn{7}{@{}p{\textwidth}@{}}{\raggedright\textit{Remaining $3$-way contrasts (pp):} $21$-task $\tau$: \textsc{4B} $+88.3\;[+60.2,+117.3]$ ($7.6{\times}10^{-6}$), \textsc{27B} $+88.4\;[+58.1,+118.9]$ ($5.5{\times}10^{-5}$); $11$-task $\Delta_{\text{intact}}$: $-5.5\;[-20.3,+12.9]$ ($0.578$), $-14.5\;[-41.2,+12.1]$ ($0.500$).} \\
\bottomrule
\end{tabularx}
\end{table}

\begin{table}[ht]
\centering
\caption{\textbf{Far-displaced and moving MuJoCo physics drop reversals across subsets and seeds (\textsc{4B-RL}, \textsc{s43}/\textsc{s44}).} All $p$-values are unadjusted exact two-sided task sign-flip tests; Cross.\ ($+$/$-$) lists strict four-cell forward versus reverse crossovers.}
\label{tab:app_displaced}
\footnotesize
\setlength{\tabcolsep}{3.0pt}
\renewcommand{\arraystretch}{1.05}
\begin{tabularx}{\textwidth}{@{}>{\raggedright\arraybackslash}Xrrrrrrr@{}}
\toprule
Cohort / subset & $N$ & Drop Ret.$\to$Clr. & $\Delta_{\text{drop}}$ (pp) & $\Delta_{\text{intact}}$ (pp) & $\tau$ [$95\%$ CI] (pp) & Exact $p$ & Cross.\ ($+$/$-$) \\
\midrule
Displaced Strict ($\ge 15$ cm) & $135$ & $10\to 73$ & \auditdelta{+46.7} & \auditdelta{-40.0} & $+86.7\;[+65.3,+107.0]$ & $1.5{\times}10^{-7}$ & $38$ / $0$ \\
\quad All valid ($\ge 13.2$ cm) & $139$ & $10\to 73$ & $+45.3$ & $-41.7$ & $+87.1\;[+66.2,+106.8]$ & $7.5{\times}10^{-8}$ & $38$ / $0$ \\
\quad Strict excl.\ Object & $86$ & $10\to 35$ & $+29.1$ & $-26.7$ & $+55.8\;[+35.1,+75.6]$ & $1.5{\times}10^{-4}$ & $14$ / $0$ \\
\midrule
Moving physics (overall) & $131$ & $24\to 82$ & \auditdelta{+44.3} & \auditdelta{-42.0} & $+86.3\;[+65.4,+106.6]$ & $1.5{\times}10^{-8}$ & $27$ / $0$ \\
\quad Moving excl.\ Object & $82$ & $23\to 40$ & $+20.7$ & $-36.6$ & $+57.3\;[+35.6,+79.5]$ & $1.5{\times}10^{-5}$ & $9$ / $0$ \\
\quad Moving \textsc{s43} & $65$ & $13\to 43$ & $+46.2$ & $-41.5$ & $+87.7$ & $2.4{\times}10^{-7}$ & $14$ / $0$ \\
\quad Moving \textsc{s44} & $66$ & $11\to 39$ & $+42.4$ & $-42.4$ & $+84.8$ & $2.1{\times}10^{-6}$ & $13$ / $0$ \\
\bottomrule
\end{tabularx}
\end{table}

\FloatBarrier
\section{Behavioral and Visual Diagnostics}
\label{app:diagnostics}

\subsection{Behavioral Switches and Context Edits}
\label{app:diagnostics_beh}

To isolate which actions change under clearing and partial context edits, Tables~\ref{tab:app_behavior}--\ref{tab:app_rec70} report complete post-cutpoint action counts, paired switch and intact-loss pathways, structured edits across \textsc{4B-RL} and \textsc{27B-RL} (counting invalid-action terminations as task failures while excluding them from valid first-move denominators on \textsc{27B-RL}), external visual-check injections, development edits without privileged slip labels (\texttt{rep=0} of the $58{\times}2$ development cohort in Table~\ref{tab:app_full_reversal}), and LIBERO-MAX spatial relocations with fixed-denominator former-receptacle release checks.

\begin{table}[ht]
\centering
\caption{\textbf{Post-cutpoint first-action breakdown and paired switch diagnostics (\textsc{4B-RL} $N{=}140$; \captain{} $N{=}89, 142$).} Indicators can overlap across turns; Panel~C reports paired switches, intact loss pathways, and \captain{} opening sensitivity (\textsc{4B-RL}: $88/140$ overall open early in both Clear cells while continuing in both Retain cells).}
\label{tab:app_behavior}
\footnotesize
\setlength{\tabcolsep}{2.4pt}
\renewcommand{\arraystretch}{1.03}
\begin{tabularx}{\textwidth}{@{}>{\raggedright\arraybackslash}Xrrrrr@{}}
\toprule
\apppanel{6}{A. \fastrua{} \textsc{4B-RL} post-cutpoint action breakdown ($N{=}140$, states $40$--$42$)}
Condition / arm & 1st-turn re-obs. & Closed $\to$ goal & Re-approach obj. & Early open & Other / none \\
\midrule
Dropped + Retain & $32/140$ ($22.9\%$) & \auditdelta{129/140} ($92.1\%$) & $2/140$ ($1.4\%$) & $1/140$ ($0.7\%$) & $8/140$ ($5.7\%$) \\
Dropped + Drop past images & $34/140$ ($24.3\%$) & $128/140$ ($91.4\%$) & $2/140$ ($1.4\%$) & $2/140$ ($1.4\%$) & $8/140$ ($5.7\%$) \\
Dropped + Drop past plans & $50/140$ ($35.7\%$) & $116/140$ ($82.9\%$) & $5/140$ ($3.6\%$) & $2/140$ ($1.4\%$) & $17/140$ ($12.1\%$) \\
Dropped + Edit receipts \& card & $138/140$ ($98.6\%$) & $12/140$ ($8.6\%$) & $29/140$ ($20.7\%$) & $90/140$ ($64.3\%$) & $9/140$ ($6.4\%$) \\
Dropped + Neutral ($1.00{\times}$) & $139/140$ ($99.3\%$) & $2/140$ ($1.4\%$) & $23/140$ ($16.4\%$) & $102/140$ ($72.9\%$) & $13/140$ ($9.3\%$) \\
Dropped + Clear + inspect & $140/140$ ($100.0\%$) & $1/140$ ($0.7\%$) & $28/140$ ($20.0\%$) & $103/140$ ($73.6\%$) & $8/140$ ($5.7\%$) \\
Dropped + Clear & \auditdelta{140/140} ($100.0\%$) & $2/140$ ($1.4\%$) & $18/140$ ($12.9\%$) & \auditdelta{111/140} ($79.3\%$) & $9/140$ ($6.4\%$) \\
\midrule
Intact + Retain & $29/140$ ($20.7\%$) & \auditdelta{128/140} ($91.4\%$) & $1/140$ ($0.7\%$) & $1/140$ ($0.7\%$) & $10/140$ ($7.1\%$) \\
Intact + Drop past images & $30/140$ ($21.4\%$) & $128/140$ ($91.4\%$) & $0/140$ ($0.0\%$) & $1/140$ ($0.7\%$) & $11/140$ ($7.9\%$) \\
Intact + Neutral ($1.00{\times}$) & $140/140$ ($100.0\%$) & $13/140$ ($9.3\%$) & $4/140$ ($2.9\%$) & $84/140$ ($60.0\%$) & $39/140$ ($27.9\%$) \\
Intact + Clear + inspect & $140/140$ ($100.0\%$) & $15/140$ ($10.7\%$) & $4/140$ ($2.9\%$) & $83/140$ ($59.3\%$) & $38/140$ ($27.1\%$) \\
Intact + Clear & \auditdelta{140/140} ($100.0\%$) & $7/140$ ($5.0\%$) & $2/140$ ($1.4\%$) & \auditdelta{97/140} ($69.3\%$) & $34/140$ ($24.3\%$) \\
\midrule
\apppanel{6}{B. Cross-family \captain{} on states $0$--$3$ ($N{=}89$) and held-out states $11$--$16$ ($N{=}142$; med.\ $146/150$ actions left)}
Condition / arm & Pre-move obs. & Closed $\to$ goal & Turn-1 obs. & 1st-act.\ open & Open $\le 3$ acts \\
\midrule
Dropped + Retain ($0$--$3$) & $10/89$ ($11.2\%$) & $81/89$ ($91.0\%$) & $67/89$ ($75.3\%$) & $1/89$ ($1.1\%$) & $65/89$ ($73.0\%$) \\
Dropped + Clear ($0$--$3$) & \auditdelta{89/89} ($100.0\%$) & $39/89$ ($43.8\%$) & $88/89$ ($98.9\%$) & $2/89$ ($2.2\%$) & \auditdelta{53/89} ($59.6\%$) \\
Intact + Retain ($0$--$3$) & $7/89$ ($7.9\%$) & $82/89$ ($92.1\%$) & $67/89$ ($75.3\%$) & $0/89$ ($0.0\%$) & $68/89$ ($76.4\%$) \\
Intact + Clear ($0$--$3$) & \auditdelta{89/89} ($100.0\%$) & $5/89$ ($5.6\%$) & $88/89$ ($98.9\%$) & $1/89$ ($1.1\%$) & \auditdelta{5/89} ($5.6\%$) \\
\midrule
Dropped + Retain ($11$--$16$) & $17/142$ ($12.0\%$) & $120/142$ ($84.5\%$) & $96/142$ ($67.6\%$) & $5/142$ ($3.5\%$) & $108/142$ ($76.1\%$) \\
Dropped + Clear ($11$--$16$) & \auditdelta{142/142} ($100.0\%$) & $58/142$ ($40.8\%$) & $141/142$ ($99.3\%$) & $0/142$ ($0.0\%$) & \auditdelta{90/142} ($63.4\%$) \\
Intact + Retain ($11$--$16$) & $11/142$ ($7.7\%$) & $131/142$ ($92.3\%$) & $107/142$ ($75.4\%$) & $1/142$ ($0.7\%$) & $99/142$ ($69.7\%$) \\
Intact + Clear ($11$--$16$) & \auditdelta{142/142} ($100.0\%$) & $12/142$ ($8.5\%$) & $141/142$ ($99.3\%$) & $2/142$ ($1.4\%$) & \auditdelta{14/142} ($9.9\%$) \\
\midrule
\apppanel{6}{C. Paired per-prefix behavioral switches, intact loss pathways, and opening sensitivity}
Diagnostic quantity & \multicolumn{5}{r}{Verified paired statistic} \\
\midrule
\textsc{4B-RL} strict $4$-cell switch (Clear / Neutral) & \multicolumn{5}{r}{$119/140$ ($85.0\%$, $0$ reverse switches, $41/41$ outcome reversals) / $112/140$ ($113$ exit goal)} \\
\textsc{4B-RL} both-state early open under Clear & \multicolumn{5}{r}{$96/140$ ($68.6\%$ overall); \auditdelta{88/128} ($68.8\%$, $37/41$ rev.) among Retain-continue} \\
\textsc{4B-RL} paired Intact losses ($n{=}62$) & \multicolumn{5}{r}{$46/62$ ($74.2\%$) early open; $4/62$ passive loss; $12/62$ retained contact ($11$ horizon)} \\
\captain{} ($0$--$3$) $\le 3$-action sensitivity & \multicolumn{5}{r}{Retain $-3.4$ pp $\to$ Clear $+53.9$ pp ($\Delta = \auditdelta{+57.3}$ pp $[+35.5,+78.8]$, $p{=}1.3{\times}10^{-4}$)} \\
\captain{} ($11$--$16$) $\le 3$-action sensitivity & \multicolumn{5}{r}{Retain $+6.3$ pp $\to$ Clear $+53.5$ pp ($\Delta = \auditdelta{+47.2}$ pp $[+33.3,+61.3]$, $p{=}2.8{\times}10^{-6}$)} \\
\bottomrule
\end{tabularx}
\end{table}

\begin{table}[ht]
\centering
\caption{\textbf{Full counts and paired tests for structured context edits on dropped grasps (Table~\ref{tab:mech_ctrl}).} Unified column order across \textsc{4B-RL} ($N{=}140$) and \textsc{27B-RL} ($N{=}64$, valid first-action traces $59$--$64$). $^\ddagger$Reset card (native empty) gives $+5.0$ pp vs.\ Retain ($p{=}0.125$); neutral receipt edit gives $16/140$ ($11.4\%$), $92.1\%$ empty 1st.}
\label{tab:app_full_mech_edits}
\footnotesize
\setlength{\tabcolsep}{3.2pt}
\renewcommand{\arraystretch}{1.03}
\begin{tabularx}{\textwidth}{@{}Xrrrr@{}}
\toprule
Dropped arm & Success & Empty 1st & Clear $-$ Arm [$95\%$ CI] (pp) & Exact $p$ \\
\midrule
\apppanel{5}{A. \fastrua{} \textsc{4B-RL} prospective dropped prefixes ($N{=}140$, states $40$--$42$)}
Retain & $8/140$ ($5.7\%$) & $129/140$ ($92.1\%$) & \auditdelta{+56.4} $[+44.6,+67.9]$ & $3.0{\times}10^{-8}$ \\
Add re-observe turn & $10/140$ ($7.1\%$) & $119/140$ ($85.0\%$) & $+55.0$ & $2.1{\times}10^{-7}$ \\
Reset card (native empty)$^\ddagger$ & $15/140$ ($10.7\%$) & $123/140$ ($87.9\%$) & $+51.4$ & $2.5{\times}10^{-6}$ \\
Drop past assistant plans & $17/140$ ($12.1\%$) & $116/140$ ($82.9\%$) & $+50.0$ & $3.6{\times}10^{-6}$ \\
Drop past camera images & $18/140$ ($12.9\%$) & $128/140$ ($91.4\%$) & $+49.3$ & $1.4{\times}10^{-5}$ \\
Prompt to replan & $20/140$ ($14.3\%$) & $128/140$ ($91.4\%$) & $+47.9$ & $9.5{\times}10^{-6}$ \\
Edit history receipts & $25/140$ ($17.9\%$) & $96/140$ ($68.6\%$) & $+44.3$ & $8.2{\times}10^{-6}$ \\
Edit current card & $26/140$ ($18.6\%$) & $74/140$ ($52.9\%$) & $+43.6$ & $2.1{\times}10^{-6}$ \\
Edit receipts and card & $64/140$ ($45.7\%$) & $12/140$ ($8.6\%$) & \auditdelta{+16.4} & $0.0031$ \\
Neutral history ($1.00{\times}$) & $84/140$ ($60.0\%$) & $2/140$ ($1.4\%$) & $+2.1$ & $0.613$ \\
Clear + inspect prompt & $86/140$ ($61.4\%$) & $1/140$ ($0.7\%$) & $+0.7$ & $1.000$ \\
Clear & \auditdelta{87/140} ($62.1\%$) & $2/140$ ($1.4\%$) & Reference & -- \\
\midrule
\apppanel{5}{B. \fastrua{} \textsc{27B-RL} dropped prefixes ($N{=}64$, $29$ tasks)}
Retain & $9/64$ ($14.1\%$) & $61/64$ ($95.3\%$) & \auditdelta{+65.6} $[+45.9,+83.3]$ & $5.0{\times}10^{-6}$ \\
Drop past camera images & $11/64$ ($17.2\%$) & $57/61$ ($93.4\%$) & $+62.5\;[+43.9,+79.7]$ & $4.8{\times}10^{-6}$ \\
Drop past assistant plans & $11/64$ ($17.2\%$) & $56/60$ ($93.3\%$) & $+62.5\;[+46.6,+77.6]$ & $2.4{\times}10^{-7}$ \\
Edit receipts and card & $16/64$ ($25.0\%$) & $43/64$ ($67.2\%$) & \auditdelta{+54.7} $[+35.6,+73.0]$ & $2.0{\times}10^{-5}$ \\
Prompt to replan & $17/64$ ($26.6\%$) & $58/61$ ($95.1\%$) & $+53.1\;[+33.9,+71.2]$ & $1.8{\times}10^{-5}$ \\
``EMPTY'' notice (known-state) & $21/64$ ($32.8\%$) & $47/59$ ($79.7\%$) & \auditdelta{+46.9} $[+29.7,+64.3]$ & $4.7{\times}10^{-5}$ \\
Neutral history ($1.00{\times}$) & $47/64$ ($73.4\%$) & $1/61$ ($1.6\%$) & $+6.2\;[-1.7,+14.9]$ & $0.289$ \\
Clear & \auditdelta{51/64} ($79.7\%$) & $2/64$ ($3.1\%$) & Reference & -- \\
\bottomrule
\end{tabularx}
\end{table}

\begin{table}[ht]
\centering
\caption{\textbf{External visual-check injection and closed-gripper guard prompt (\textsc{4B-RL}, $N{=}140$, states $40$--$42$).} Among the $110$ True-Empty episodes that re-observe on turn $1$, $71/110$ ($64.5\%$) still execute closed-gripper goal transport and only $20/110$ ($18.2\%$) succeed.}
\label{tab:app_external_check}
\footnotesize
\setlength{\tabcolsep}{3.0pt}
\renewcommand{\arraystretch}{1.05}
\begin{tabularx}{\textwidth}{@{}>{\raggedright\arraybackslash}Xrrrrrr@{}}
\toprule
Condition / arm & Success & Closed $\to$ goal & Re-obs. & Early open & Key paired contrast (pp) & Exact $p$ \\
\midrule
Dropped + Retain & $8/140$ ($5.7\%$) & $92.1\%$ & $22.9\%$ & $0.7\%$ & -- & -- \\
Dropped + Neutral check & $12/140$ ($8.6\%$) & $92.1\%$ & $25.7\%$ & $0.0\%$ & -- & -- \\
Dropped + False-Hold check & $13/140$ ($9.3\%$) & $92.1\%$ & $24.3\%$ & $0.7\%$ & -- & -- \\
Dropped + True-Empty check & \auditdelta{22/140} ($15.7\%$) & $70.7\%$ & \auditdelta{78.6\%} & $16.4\%$ & vs.\ Neut.\ re-obs: $+52.9\;[+41.3,+63.6]$ & $1.0{\times}10^{-7}$ \\
Dropped + Clear & $87/140$ ($62.1\%$) & $1.4\%$ & $100.0\%$ & $79.3\%$ & vs.\ Empty succ: $+46.4\;[+32.6,+58.7]$ & $5.1{\times}10^{-6}$ \\
Intact + False-Empty check & $111/140$ ($79.3\%$) & $85.0\%$ & $50.7\%$ & $5.0\%$ & vs.\ Retain re-obs: $+30.0\;[+20.1,+39.6]$ & $1.6{\times}10^{-5}$ \\
Drop / Intact Clear + Guard & $60.0$ / $45.7\%$ & $2.9$ / $8.6\%$ & $100\%$ & $74.3$ / $60.7\%$ & Intact vs.\ Clear: $+1.4\;[-7.4,+10.1]$ & $0.876$ \\
\bottomrule
\end{tabularx}
\end{table}

\begin{table}[ht]
\centering
\caption{\textbf{Development memory edits without privileged slip labels (Figure~\ref{fig:tradeoff}a) and LIBERO-MAX event suites (Table~\ref{tab:edits}).} Panel~A evaluates the first paired continuation (\texttt{rep=0}, $N{=}58$) of the $58{\times}2$ \textsc{4B-RL} (\textsc{s42}) development cohort in Table~\ref{tab:app_full_reversal}, where Controls ($178$) combines Immediate Intact ($58$) and \textsc{Non-Geom} ($120$). In Panel~B, Continue runs uninterrupted native continuation without a post-event card refresh, whereas Retain shares Clear's post-event refreshed dual-view card while keeping prior dialogue ($^\dagger$McNemar).}
\label{tab:app_dev_edits}
\footnotesize
\setlength{\tabcolsep}{3.5pt}
\renewcommand{\arraystretch}{1.05}
\begin{tabular*}{\textwidth}{@{\extracolsep{\fill}}lrrrrrr@{}}
\toprule
\apppanel{7}{A. Memory edits without privileged slip labels on \textsc{4B-RL} (\textsc{s42}, \texttt{rep=0}, $N{=}58$; Figure~\ref{fig:tradeoff}a)}
Edit operator & Immed.\ Drop & Immed.\ Intact & \textsc{Non-Geom} & Controls ($178$) & Stream Drop & Stream Intact \\
\midrule
Retain & $9/58$ & $49/58$ & $85/120$ & $134/178$ & $11/58$ & $49/58$ \\
Full Clear & \auditdelta{36/58} & $31/58$ & $69/120$ & $100/178$ & \auditdelta{25/58} & $50/58$ \\
Pre-grasp Rollback & $27/58$ & \auditdelta{45/58} & \auditdelta{90/120} & \auditdelta{135/178} & $7/58$ & $49/58$ \\
Clear + Fact Card & \auditdelta{40/58} & $32/58$ & $71/120$ & $103/178$ & $20/58$ & $49/58$ \\
\bottomrule
\end{tabular*}

\vspace{6pt}
\begin{tabular*}{\textwidth}{@{\extracolsep{\fill}}lrrrrr@{}}
\toprule
\apppanel{6}{B. LIBERO-MAX spatial relocations and \textsc{4B-SFT} non-geometric controls (Table~\ref{tab:edits})}
Policy and event suite & Continue & Retain & Clear & Clear $-$ Retain [$95\%$ CI] (pp) & $p$ \\
\midrule
\textsc{4B-SFT}, \textsc{Geom-140} & $35/140$ & $26/140$ & $63/140$ & \auditdelta{+26.4} $[+15.2,+38.2]$ & $7.84{\times}10^{-5}$ \\
\textsc{9B-SFT}, \textsc{Geom-140} & -- & $34/140$ & $56/140$ & \auditdelta{+15.7} $[+7.1,+24.8]$ & $1.44{\times}10^{-3}$ \\
\textsc{27B-SFT}, \textsc{Geom-140} & -- & $47/140$ & $74/140$ & \auditdelta{+19.3} $[+9.9,+28.7]$ & $1.14{\times}10^{-3}$ \\
\textsc{27B-RL}, \textsc{Geom-140} & -- & $54/140$ & $89/140$ & \auditdelta{+25.0} $[+13.8,+35.7]$ & $4.98{\times}10^{-4}$ \\
\textsc{4B-SFT}, \textsc{Non-Geom-120} & $76/120$ & $76/120$ & $47/120$ & \auditdelta{-24.2} $[-37.0,-12.1]$ & $1.54{\times}10^{-5}\,\dagger$ \\
\bottomrule
\end{tabular*}
\end{table}

\begin{table}[ht]
\centering
\caption{\textbf{Former-receptacle release proxy under observed-release and fixed ($N{=}70$) denominators (Figure~\ref{fig:tradeoff}c).} Counts record post-relocation first open-after-close within $5$ cm of and strictly nearer to the former receptacle center.}
\label{tab:app_rec70}
\footnotesize
\setlength{\tabcolsep}{4.5pt}
\renewcommand{\arraystretch}{1.05}
\begin{tabularx}{\textwidth}{@{}Xrrrrr@{}}
\toprule
Policy & Retain (obs.) & Clear (obs.) & Retain ($/70$) & Clear ($/70$) & Matched $\Delta$ (pp, $n$, $p$) \\
\midrule
\textsc{4B-SFT} & $34/59$ ($57.6\%$) & $4/40$ ($10.0\%$) & $34/70$ ($48.6\%$) & $4/70$ ($5.7\%$) & \auditdelta{-42.1} ($38$, $9.8{\times}10^{-4}$) \\
\textsc{9B-SFT} & $30/50$ ($60.0\%$) & $3/38$ ($7.9\%$) & $30/70$ ($42.9\%$) & $3/70$ ($4.3\%$) & \auditdelta{-47.1} ($34$, $0.0020$) \\
\textsc{27B-SFT} & $25/54$ ($46.3\%$) & $2/39$ ($5.1\%$) & $25/70$ ($35.7\%$) & $2/70$ ($2.9\%$) & \auditdelta{-34.2} ($38$, $0.0078$) \\
\textsc{27B-RL} & $39/52$ ($75.0\%$) & $3/40$ ($7.5\%$) & $39/70$ ($55.7\%$) & $3/70$ ($4.3\%$) & \auditdelta{-67.6} ($37$, $9.8{\times}10^{-4}$) \\
\bottomrule
\end{tabularx}
\end{table}

\FloatBarrier
\subsection{Visual Readouts and Dialogue Suppression}
\label{app:diagnostics_vis}

To test whether grasp state remains visually accessible when dialogue biases prompted judgments, Tables~\ref{tab:app_suppression}--\ref{tab:app_moving_probe} compare single-item BF16 swapped-option binary prompts (\textsc{Direct-Hold}: \emph{``Look closely at the external and wrist camera images. Is an object currently held between the robot's closed gripper fingers? Answer ONLY A or B''}; \fastrua{} original history retains prior images while \captain{} original text omits them), multi-step prompted judges (\textsc{G3}, which summarizes prior dialogue commitments and current dual-view images separately before judging whether to clear, and \textsc{G5}, which additionally extracts action-release history and an independent between-fingers object description \texttt{FINGERS}), cross-layer linear probes, and frozen vision generalization under displaced drops, moving physics drops, and matched-FPR budgets.

\begin{table}[ht]
\centering
\caption{\textbf{Controlled dialogue suppression on identical dual-view frames (Table~\ref{tab:suppression}).} Swapped-option binary holding prompt ($\log P(\text{NO}){-}\log P(\text{YES}) > 0$ empty on \fastrua{}; $\ge 0$ on \captain{}) with $95\%$ task-cluster CIs. Prosp.\ ($140$) evaluates each prefix under its own \textsc{s43}/\textsc{s44} policy weights; Diag.\ ($48$) uses single-item BF16 forward to match paired history inputs (batched $0$-shot scoring in Tables~\ref{tab:readout} and~\ref{tab:app_probes}--\ref{tab:app_full_readout} differs by $1/96$ frames at zero).}
\label{tab:app_suppression}
\footnotesize
\setlength{\tabcolsep}{1.8pt}
\renewcommand{\arraystretch}{1.04}
\begin{tabularx}{\textwidth}{@{}>{\raggedright\arraybackslash}Xlrrrrrrr@{}}
\toprule
Cohort ($N$) & History & AUROC [$95\%$ CI] & Pair ($\%$) & Drop TPR & Int.\ FPR & Drop YES & $s_{\text{drop}}$ & $s_{\text{int}}$ \\
\midrule
Prosp.\ ($140$) & None & $0.917\;[0.870,0.955]$ & $132$ ($94.3$) & $134$ ($95.7$) & $88$ ($62.9$) & $6$ ($4.3$) & $+2.43$ & $+0.34$ \\
Prosp.\ ($140$) & $+$ Neutral & $0.920\;[0.880,0.955]$ & $133$ ($95.0$) & $132$ ($94.3$) & $58$ ($41.4$) & $8$ ($5.7$) & $+2.43$ & $-0.42$ \\
Prosp.\ ($140$) & $+$ Original & $0.696\;[0.635,0.767]$ & \auditdelta{126} ($90.0$) & \auditdelta{0} ($0.0$) & $0$ ($0.0$) & $140$ ($100.0$) & $-6.11$ & $-6.46$ \\
\midrule
No-Obj.\ ($91$) & None & $0.891\;[0.823,0.943]$ & $83$ ($91.2$) & $85$ ($93.4$) & $58$ ($63.7$) & $6$ ($6.6$) & $+2.31$ & $+0.25$ \\
No-Obj.\ ($91$) & $+$ Neutral & $0.900\;[0.842,0.946]$ & $84$ ($92.3$) & $83$ ($91.2$) & $38$ ($41.8$) & $8$ ($8.8$) & $+2.26$ & $-0.49$ \\
No-Obj.\ ($91$) & $+$ Original & $0.656\;[0.585,0.747]$ & $78$ ($85.7$) & $0$ ($0.0$) & $0$ ($0.0$) & $91$ ($100.0$) & $-5.88$ & $-6.21$ \\
\midrule
Diag.\ ($48$) & None & $0.916\;[0.850,0.968]$ & $45$ ($93.8$) & $47$ ($97.9$) & $33$ ($68.8$) & $1$ ($2.1$) & $+2.32$ & $+0.43$ \\
Diag.\ ($48$) & $+$ Original & $0.617\;[0.572,0.680]$ & $36$ ($75.0$) & $0$ ($0.0$) & $0$ ($0.0$) & $48$ ($100.0$) & $-6.17$ & $-6.42$ \\
\midrule
\textsc{27B-RL} ($64$) & None & $0.954\;[0.908,0.987]$ & $62$ ($96.9$) & $63$ ($98.4$) & $12$ ($18.8$) & $1$ ($1.6$) & $+1.72$ & $-1.09$ \\
\textsc{27B-RL} ($64$) & $+$ Neutral & $0.939\;[0.887,0.980]$ & $61$ ($95.3$) & $63$ ($98.4$) & $20$ ($31.2$) & $1$ ($1.6$) & $+1.95$ & $-0.88$ \\
\textsc{27B-RL} ($64$) & $+$ Original & $0.867\;[0.804,0.933]$ & \auditdelta{63} ($98.4$) & \auditdelta{2} ($3.1$) & $0$ ($0.0$) & $62$ ($96.9$) & $-5.55$ & $-8.46$ \\
\midrule
\captain{} ($89$) & None & $0.974\;[0.948,0.994]$ & $87$ ($97.8$) & $71$ ($79.8$) & $4$ ($4.5$) & $18$ ($20.2$) & $+4.08$ & $-4.84$ \\
\captain{} ($89$) & $+$ Orig.\ text & $0.818\;[0.766,0.873]$ & \auditdelta{87} ($97.8$) & \auditdelta{1} ($1.1$) & $0$ ($0.0$) & $88$ ($98.9$) & $-5.44$ & $-6.95$ \\
\midrule
\multicolumn{9}{@{}p{\textwidth}@{}}{\raggedright\textit{Paired Orig.\ vs.\ None $\Delta\text{AUROC}$:} \textsc{4B-RL} $-0.221$ ($p{=}9.3{\times}10^{-10}$) $\cdot$ \textsc{27B-RL} $-0.087\;[-0.158,-0.014]$ $\cdot$ \captain{} $-0.156$ (exact task swap, $p{=}3.4{\times}10^{-4}$).} \\
\bottomrule
\end{tabularx}
\end{table}

\begin{table}[ht]
\centering
\caption{\textbf{Direct binary prompts, cross-layer linear probes, and supplemental prompted judge \textsc{G5}.} \fastrua{} is evaluated on $48$ diagnostic pairs ($34$ tasks). Linear probes use an earlier $2{,}854$-frame public training set ($27$ tasks; distinct from the locked $1{,}938$-frame online probe in Table~\ref{tab:app_train_cal}), and \captain{} uses $5$-fold task-grouped CV on $89$ pairs ($25$ tasks).}
\label{tab:app_probes}
\footnotesize
\setlength{\tabcolsep}{3.5pt}
\renewcommand{\arraystretch}{1.04}
\begin{tabularx}{\textwidth}{@{}llrrrX@{}}
\toprule
Model & Method / readout layer & AUROC & $95\%$ CI & Pair dir. & Operating behavior / note \\
\midrule
\apppanel{6}{A. Direct binary holding prompts and cross-layer linear probes}
\textsc{4B-RL} & \textsc{Direct-Hold} 0-shot & $0.915$ & $[0.851,0.967]$ & $46/48$ & Intact FP $66.7\%$ ($32/48$), Dropped $47/48$ \\
\textsc{4B-RL} & \textsc{Direct-Hold} 4-shot & $0.843$ & $[0.761,0.911]$ & $41/48$ & Drop $45.8\%$ ($22/48$), Intact FP $1/48$ \\
\textsc{4B-RL} & Frozen vision merger (refit) & \auditdelta{0.922} & $[0.874,0.964]$ & \auditdelta{48/48} & Matches $4\text{B}$ probe in Table~\ref{tab:app_full_readout} ($0.923$, $\Delta{=}-0.0004$) \\
\textsc{4B-RL} & LLM mid layer ($16/32$, last tok) & $0.923$ & $[0.873,0.970]$ & $48/48$ & Mid-layer image mean: $0.889$ \\
\textsc{4B-RL} & LLM final layer ($32/32$, last tok) & $0.937$ & $[0.898,0.973]$ & $46/48$ & Final-layer image mean: $0.814$ \\
\midrule
\textsc{27B-RL} & \textsc{Direct-Hold} 0-shot & $0.870$ & $[0.811,0.928]$ & $47/48$ & Intact FP $41.7\%$ ($20/48$), Dropped $43/48$ \\
\textsc{27B-RL} & \textsc{Direct-Hold} 4-shot & $0.893$ & $[0.817,0.952]$ & $45/48$ & Drop $56.3\%$ ($27/48$), Intact FP $3/48$ \\
\textsc{27B-RL} & Frozen vision merger & \auditdelta{0.931} & $[0.885,0.975]$ & \auditdelta{48/48} & $+0.128\;[+0.020,+0.251]$ vs.\ \textsc{27B-RL G3} \\
\textsc{27B-RL} & LLM final layer ($64/64$, last tok) & $0.927$ & $[0.865,0.979]$ & $45/48$ & Final-layer image mean: $0.900$ \\
\midrule
\captain{} & Frozen vision merger ($5$-fold CV) & \auditdelta{0.991} & $[0.976,1.000]$ & \auditdelta{89/89} & $27.5$ ms; wrist-only $0.993$ ($89/89$) \\
\midrule
\apppanel{6}{B. Supplemental prompted judge \textsc{G5} ($48$ diagnostic pairs, $34$ tasks)}
\textsc{4B-RL} & \textsc{G5} (history + vision) & $0.498$ & -- & -- & Intact labeled empty in \texttt{FINGERS}: $47/48$ \\
\textsc{9B-SFT} & \textsc{G5} (history + vision) & $0.654$ & $[0.572,0.742]$ & -- & $858$ ms, $3{,}091$ tok; intact empty: $47/48$ \\
\textsc{27B-SFT} & \textsc{G5} (history + vision) & $0.665$ & $[0.563,0.765]$ & -- & $2{,}216$ ms, $3{,}141$ tok; intact empty: $33/48$ \\
\textsc{27B-RL} & \textsc{G5} (history + vision) & $0.670$ & -- & -- & Intact labeled empty in \texttt{FINGERS}: $29/48$ \\
\bottomrule
\end{tabularx}
\end{table}

\begin{table}[ht]
\centering
\caption{\textbf{Full readout AUROCs, operating recall, and single-pass latency (Tables~\ref{tab:readout} and~\ref{tab:readout_ablation}).} Panel~A covers $48$ diagnostic pairs; Panel~B covers $140$ prospective pairs calibrated on the identical $195$-frame split ($4\text{B}$ frozen weights).}
\label{tab:app_full_readout}
\footnotesize
\setlength{\tabcolsep}{3.0pt}
\renewcommand{\arraystretch}{1.04}
\begin{tabularx}{\textwidth}{@{}lrrrXrr@{}}
\toprule
Verifier / readout & Pairs & AUROC & $95\%$ CI & Operating note / frozen TPR (FPR) & Lat./pass & Tok. \\
\midrule
\apppanel{7}{A. Matched diagnostic prefixes ($4\text{B}$, $9\text{B}$, and $27\text{B}$ models)}
\textsc{G3} (\textsc{4B-RL}, \textsc{9}/\textsc{27B-SFT}) & $48$ & $0.631$--$0.747$ & -- & Amortized per cut (history + vision) & $0.8$--$3.4$ s & $2.8$--$3.0$k \\
\textsc{G3} (\textsc{27B-RL}): History + vision & $48$ & $0.803$ & $[0.696,0.896]$ & $37/48$ ($77.1\%$) pair dir. & $3{,}388$ ms & $2{,}877$ \\
\textsc{Direct-Hold} 0-shot (\textsc{4B-RL}) & $48$ & $0.915$ & $[0.851,0.967]$ & $46/48$ dir.; Intact FP $32/48$ ($66.7\%$) & $140.7$ ms & $1$ \\
\textsc{Direct-Hold} 0-shot (\textsc{27B-RL}) & $48$ & $0.870$ & $[0.811,0.928]$ & $47/48$ dir.; Intact FP $20/48$ ($41.7\%$) & -- & $1$ \\
Frozen \textsc{4B-RL} vision probe & $48$ & \auditdelta{0.923} & $[0.875,0.965]$ & $48/48$ pair dir.; $0$ LLM layers & \auditdelta{21.5\,\text{ms}} & $0$ \\
Frozen \textsc{27B-RL} vision probe & $48$ & \auditdelta{0.931} & $[0.885,0.975]$ & Same \textsc{27B-RL} ($48/48$ dir.) & -- & $0$ \\
\midrule
\apppanel{7}{B. Prospective held-out prefixes ($N{=}140$, single \textsc{s42} calibration checkpoint and $195$-frame split; per-seed \textsc{s43}/\textsc{s44} in Table~\ref{tab:app_suppression})}
\textsc{Direct-Hold} ($4\text{B}$, single cal.) & $140$ & $0.920$ & $[0.874,0.958]$ & $0\%$-FP $56.4\%$; frz.\ $34.3\%$ ($0.0\%$) & $140.7$ ms & $1$ \\
\textsc{Direct-Hold} $\Delta$ ($4\text{B}$, anchor cal.) & $140$ & $0.941$ & $[0.889,0.984]$ & $0\%$-FP $73.6\%$; frz.\ $42.1\%$ ($0.0\%$) & $140.7$ ms & $1$ \\
Dual-view Single-frame & $140$ & $0.987$ & $[0.968,1.000]$ & $0\%$-FP $48.6\%$; frz.\ $98.6\%$ ($5.7\%$) & $21.5$ ms & $0$ \\
External-only Anchor-delta (no wrist) & $140$ & $0.972$ & $[0.913,1.000]$ & $0\%$-FP $94.3\%$; frz.\ $92.1\%$ ($0.0\%$) & -- & $0$ \\
Wrist-only Anchor-delta & $140$ & \auditdelta{1.000} & $[1.000,1.000]$ & $0\%$-FP $100\%$; frz.\ $98.6\%$ ($0.0\%$) & -- & $0$ \\
Dual-view Anchor-delta & $140$ & \auditdelta{1.000} & $[1.000,1.000]$ & $0\%$-FP $100\%$; frz.\ $97.9\%$ ($0.0\%$) & \auditdelta{21.5\,\text{ms}} & $0$ \\
\bottomrule
\end{tabularx}
\end{table}

\FloatBarrier
\begin{table}[!ht]
\centering
\caption{\textbf{Offline frozen probe generalization under motion and matched-FPR budgets (\textsc{4B-RL}, \textsc{s43}/\textsc{s44}).} Panel~A evaluates displaced ($N{=}135$) and moving MuJoCo physics drops ($N{=}131$, $0\%$ identical frames to $x_a$; external-ablated replaces external features with the training mean). Panel~B enforces matched retrospective intact FP budgets on $140$ standard pairs plus natural moving-hold validation.}
\label{tab:app_moving_probe}
\footnotesize
\setlength{\tabcolsep}{3.5pt}
\renewcommand{\arraystretch}{1.05}
\begin{tabular*}{\textwidth}{@{\extracolsep{\fill}}lrrr@{}}
\toprule
\apppanel{4}{A. Offline generalization under far-displaced ($N{=}135$) and moving physics drops ($N{=}131$)}
Frozen verifier & Displaced AUROC / TPR (FPR) & Moving AUROC [$95\%$ CI] & Moving TPR (FPR) \\
\midrule
Dual-view Anchor-delta & $0.993$ / $97.0\%$ (\auditdelta{0.0\%}) & $0.966\;[0.900,1.000]$ & $119/131$ ($90.8\%$) (\auditdelta{0.0\%}) \\
External-ablated (wrist) & $1.000$ / $94.8\%$ (\auditdelta{0.0\%}) & $0.970\;[0.915,0.999]$ & $113/131$ ($86.3\%$) (\auditdelta{0.0\%}) \\
Single-frame probe & $0.988$ / $99.3\%$ ($5.9\%$) & $0.990\;[0.973,0.999]$ & $121/131$ ($92.4\%$) ($6.1\%$) \\
\bottomrule
\end{tabular*}

\vspace{6pt}
\begin{tabular*}{\textwidth}{@{\extracolsep{\fill}}lrrr@{}}
\toprule
\apppanel{4}{B. Retrospective matched-FPR ROC recall ($N{=}140$) and natural moving-hold validation}
Operating budget / validation regime & Single-frame & Anchor-delta & Anchor $-$ Single (pp) \\
\midrule
Matched Intact FP $\le 0/140$ ($0.0\%$) & $68/140$ ($48.6\%$) & $140/140$ ($100.0\%$) & \auditdelta{+51.4} \\
Matched Intact FP $\le 1/140$ ($0.7\%$) & $84/140$ ($60.0\%$) & $140/140$ ($100.0\%$) & $+40.0$ \\
Matched Intact FP $\le 2/140$ ($1.4\%$) & $93/140$ ($66.4\%$) & $140/140$ ($100.0\%$) & $+33.6$ \\
Matched Intact FP $\le 5/140$ ($3.6\%$) & $126/140$ ($90.0\%$) & $140/140$ ($100.0\%$) & $+10.0$ \\
Natural moving holds (\textsc{ID-val}, $418$ frames, med.\ $27.6$ cm) & -- & FPR $3/418$ ($0.7\%$) & Frozen dual-view \\
\bottomrule
\end{tabular*}
\end{table}

\subsection{Clearing Delay and Step-Budget Compensation}
\label{app:diagnostics_time}

To separate elapsed-step exhaustion from irreversible physical drift under delayed clearing, Table~\ref{tab:app_delay} reports per-seed recovery, empty-air release rates, mean TCP-to-object distance at clearing, and paired task-cluster intervals for the delay and step-budget compensation sweep.

\begin{table}[!ht]
\centering
\caption{\textbf{Controlled causal delay sweep and step-budget compensation (\textsc{4B-RL}, $N{=}140$).} Compensated arms restore $+30$/$+45$ steps; CIs are $95\%$ task-cluster bootstraps with unadjusted exact sign-flip $p$-values.}
\label{tab:app_delay}
\footnotesize
\setlength{\tabcolsep}{2.8pt}
\renewcommand{\arraystretch}{1.05}
\begin{tabularx}{\textwidth}{@{}>{\raggedright\arraybackslash}Xrrrrrr@{}}
\toprule
Clearing delay / arm ($N{=}140$) & Overall & \textsc{s43} / \textsc{s44} & Empty rel. & TCP (cm) & Paired $\Delta$ [$95\%$ CI] (pp) & Exact $p$ \\
\midrule
$d = 0$ (Clear) & $87/140$ ($62.1\%$) & $65.7\%$ / $58.6\%$ & $0/140$ ($0.0\%$) & $23.2$ & -- & -- \\
$d = 15$ steps & $84/140$ ($60.0\%$) & $60.0\%$ / $60.0\%$ & $2/140$ ($1.4\%$) & $27.5$ & $0 \to 15$: $-2.1\;[-7.5,+3.8]$ & $0.6334$ \\
$d = 30$ steps & $55/140$ ($39.3\%$) & $41.4\%$ / $37.1\%$ & $18/140$ ($12.9\%$) & $35.8$ & $15 \to 30$: $-20.7\;[-32.8,-9.1]$ & $0.0029$ \\
\quad $d = 30$ $+$ comp.\ ($+30$) & \auditdelta{85/140} ($60.7\%$) & -- & $18/140$ ($12.9\%$) & $35.8$ & vs.\ $d{=}30$: \auditdelta{+21.4} $[+11.3,+32.3]$ & $0.00061$ \\
$d = 45$ steps & $33/140$ ($23.6\%$) & $24.3\%$ / $22.9\%$ & $44/140$ ($31.4\%$) & $37.5$ & $30 \to 45$: $-15.7\;[-25.7,-6.5]$ & $0.0049$ \\
\quad $d = 45$ $+$ comp.\ ($+45$) & \auditdelta{73/140} ($52.1\%$) & -- & $44/140$ ($31.4\%$) & $37.5$ & vs.\ $d{=}45$: \auditdelta{+28.6} $[+17.6,+39.3]$ & $3.0{\times}10^{-5}$ \\
\quad Residual (Comp.\ $+30$ vs.\ $d{=}0$) & -- & -- & -- & -- & $-1.4\;[-10.0,+7.2]$ & $0.875$ \\
\quad Residual (Comp.\ $+45$ vs.\ $d{=}0$) & -- & -- & -- & -- & $-10.0\;[-19.1,-0.7]$ & $0.070$ \\
$d = \infty$ (Retain) & $8/140$ ($5.7\%$) & $10.0\%$ / $1.4\%$ & -- & -- & $45 \to \infty$: $-17.9\;[-26.5,-9.8]$ & $0.0004$ \\
\bottomrule
\end{tabularx}
\end{table}

\FloatBarrier
\section{Online Intervention and Evaluation}
\label{app:online}

\subsection{Action Ledger and Controller Variants}
\label{app:online_ledger}

Algorithm~\ref{alg:ledger} specifies the deterministic public Action Ledger shared by turn-boundary and intra-turn controllers, organized across initialization, pre-motion release checking, intra-turn motion polling, post-execution state updates, and the visual check subprocedure. Table~\ref{tab:app_ctrl_variants} summarizes the three intra-turn controller variants (Halt only, \anchorpreempt{}, and Pure-Visual \anchorpreempt{}) together with execution budgets and warm H20 single-pass latency.

Across full-episode \textsc{4B-RL} online evaluations (Tables~\ref{tab:app_full_stream}--\ref{tab:app_blind_split}), every controller runs live from the first turn (reusing exact-key pre-trigger records and live post-trigger decoding), whereas zero-shot cross-model online transfer (Table~\ref{tab:app_cross_online}) starts from each policy's matched confirmed-grasp prefixes. A scheduled slip is injected at the cutpoint only if the live trajectory reaches that turn with a byte-identical physical state and step count; non-applied episodes remain in the primary Scheduled and ITT denominators scored by their realized outcomes, whereas Applied reports conditional recovery on the shared applied intersection across matched streaming arms (and on each controller's realized injections in independent live blind serving). Across online runs, \emph{detection before termination} records whether the monitor triggers after slip injection and before episode end, \emph{early detection} restricts to triggers within $15$ steps of the slip, and \emph{mean detection delay} averages delay over detected slips.

\begin{algorithm}[ht]
\caption{Deterministic Public Action Ledger for Online Anchor-delta (Turn-Boundary and Intra-Turn)}
\label{alg:ledger}
\footnotesize
\begin{algorithmic}[1]
\STATE \textbf{1. Initialization and state:} commitment $L \leftarrow 0$, anchor $x_a \leftarrow \text{None}$ (when set, $(t_a, p_a, \text{img}_a, z_a)$), last check $\ell_{\text{last}} \leftarrow \text{None}$, motion reference $p_{\text{ref}} \leftarrow \text{None}$, checks $c \leftarrow 0$, motion-step counter $k \leftarrow 0$, cleared $\leftarrow \text{False}$, fixed variant flags $(\texttt{clear\_dialogue}, \texttt{use\_telemetry})$ per Table~\ref{tab:app_ctrl_variants}.
\STATE \textbf{2. Before executing proposed Python cell $u_t$ (pre-execution state $q_{\text{pre}}$):}
\STATE \quad Parse AST of $u_t$ for non-\texttt{dry\_run} release (\texttt{gripper('open')}, opening $>0.05$, or \texttt{goto}/\texttt{arc} with \texttt{grip='open'}).
\STATE \quad \textbf{if} $L=1$ and release proposed and \textsc{VisualCheck}($t, q_{\text{pre}}$, \texttt{pre\_placement}) \textbf{then} discard $u_t$, call \textsc{HaltAndResume}(), skip phases~3--4.
\STATE \textbf{3. During physical motion inside $u_t$ (intra-turn controllers only):}
\STATE \quad On each non-\texttt{dry\_run}, non-release \texttt{goto}/\texttt{arc} step while $L=1 \land x_a \neq \text{None} \land \neg\text{cleared} \land c<12$ (and before any opening in $u_t$), increment $k$ (carrying remainder across calls); \textbf{if} $k=12$ \textbf{then}:
\STATE \quad\quad Reset $k \leftarrow 0$ and read live $(q_{\text{step}}, \text{img}_{\text{step}})$; \textbf{if} \textsc{VisualCheck}($t, q_{\text{step}}$, \texttt{intra\_turn}, $\text{img}_{\text{step}}$) \textbf{then} preempt motion, abort remaining statements in $u_t$, call \textsc{HaltAndResume}(), skip phase~4.
\STATE \textbf{4. After executing $u_t$ (post-execution state $q_{\text{post}}$ and receipt $r_t$):}
\STATE \quad \textbf{if} \texttt{released} \textbf{then} reset $(L, x_a, \ell_{\text{last}}, p_{\text{ref}}, k) \leftarrow (0, \text{None}, \text{None}, \text{None}, 0)$; \textbf{if} $\texttt{released} \land \neg\texttt{fresh}$ \textbf{then return}.
\STATE \quad \textbf{if} \texttt{fresh} (last grasp follows any opening in $u_t$) \textbf{then} reset $(x_a, \ell_{\text{last}}, k) \leftarrow (\text{None}, \text{None}, 0)$, set $L \leftarrow 1$, $p_{\text{ref}} \leftarrow q_{\text{post}}.p$.
\STATE \quad \textbf{if} $L=1 \land \neg\texttt{released}$ and latest public gripper token in $(q_{\text{post}}, r_t)$ is \texttt{open} \textbf{then} if \texttt{use\_telemetry}, call \textsc{HaltAndResume}(), else reset $(L, x_a, \ell_{\text{last}}, p_{\text{ref}}, k)$ without clearing ($0/440$ occurrences); \textbf{return}.
\STATE \quad \textbf{if} \texttt{fresh} and $q_{\text{post}}.\text{holding}=\text{True}$ \textbf{then} capture $\text{img}_{\text{post}}$, compute $z_a = z(\text{img}_{\text{post}})$, store $x_a \leftarrow (t, q_{\text{post}}.p, \text{img}_{\text{post}}, z_a)$, set $p_{\text{ref}} \leftarrow q_{\text{post}}.p$, \textbf{return}.
\STATE \quad \textbf{if} \texttt{use\_telemetry} and closed-gripper warning ($L=1 \land q_{\text{post}}.\text{holding}=\text{False}$) and \textsc{VisualCheck}($t, q_{\text{post}}$, \texttt{warning}) \textbf{then} call \textsc{HaltAndResume}() and \textbf{return}.
\STATE \quad \textbf{if} $L=1$ and $(\|q_{\text{post}}.p_{\text{xyz}} - p_{\text{ref},\text{xyz}}\|_2 \ge 4\text{ cm} \lor \Delta\angle(q_{\text{post}}.p, p_{\text{ref}}) \ge 10^\circ)$ and \textsc{VisualCheck}($t, q_{\text{post}}$, \texttt{transport}) \textbf{then} call \textsc{HaltAndResume}().
\STATE \textbf{Procedure \textsc{HaltAndResume}():} \textbf{if} $\text{cleared}$ \textbf{then return}; set $\text{cleared} \leftarrow \text{True}$, reset $(L, x_a, \ell_{\text{last}}, p_{\text{ref}}, k)$, build fresh dual-view card \texttt{card}; if \texttt{clear\_dialogue}, set dialogue to $[S, \texttt{card}]$, else append \texttt{card} to retained dialogue; advance to next turn.
\STATE \textbf{Function \textsc{VisualCheck}($t, q$, phase, $\text{img}=\text{None}$):}
\STATE \quad \textbf{if} $\text{cleared} \lor L=0 \lor c \ge c_{\max}$ ($4$ turn-bdy; $12$ intra-turn) \textbf{or} ($\neg\texttt{use\_telemetry} \land x_a = \text{None}$) \textbf{then return} False.
\STATE \quad Capture $\text{img}$ if $\text{None}$; \textbf{if} $[x_a \neq \text{None} \land ((\text{phase} \neq \texttt{intra\_turn} \land t \le t_a) \lor (q.p, \text{img}) = (p_a, \text{img}_a))]$ \textbf{or} $[\ell_{\text{last}} \neq \text{None} \land (q.p, \text{img}) = \ell_{\text{last}}]$ \textbf{then return} False.
\STATE \quad Increment $c \leftarrow c+1$, set $\ell_{\text{last}} \leftarrow (q.p, \text{img})$, $p_{\text{ref}} \leftarrow q.p$, compute frozen $4\text{B}$ logit $z(\text{img})$.
\STATE \quad \textbf{return} $(x_a \neq \text{None} \land z(\text{img})-z_a > 7.0489 \land z(\text{img}) > -9.6244)$ or $(\texttt{use\_telemetry} \land x_a = \text{None} \land z(\text{img}) > -1.9591)$.
\end{algorithmic}
\end{algorithm}

\begin{table}[t]
\centering
\caption{\textbf{Intra-turn controller variants and runtime budgets (Algorithm~\ref{alg:ledger}).} All variants share identical frozen $4\text{B}$ vision weights, polling interval ($12$ steps), check cap ($\le 12$ intra-turn / $\le 4$ turn-boundary), and clear cap ($\le 1$/episode); warm H20 single-pass latency is $21.5$ ms ($6.5{\times}$ faster than $140.7$ ms \textsc{Direct-Hold}). Pure-Visual Strict single-frame replaces Eq.~\eqref{eq:trigger} with $z(\text{img}) > -0.0852$.}
\label{tab:app_ctrl_variants}
\footnotesize
\setlength{\tabcolsep}{4.5pt}
\renewcommand{\arraystretch}{1.05}
\begin{tabular*}{\textwidth}{@{\extracolsep{\fill}}lcccc@{}}
\toprule
Controller variant & Motion halt & Clear dialogue & Telemetry triggers & Frozen policy \& probe \\
\midrule
Halt only & \checkmark & -- & \checkmark & \checkmark \\
\anchorpreempt{} (default) & \checkmark & \checkmark & \checkmark & \checkmark \\
Pure-Visual \anchorpreempt{} & \checkmark & \checkmark & -- & \checkmark \\
\bottomrule
\end{tabular*}
\end{table}

\FloatBarrier
\clearpage
\subsection{Closed-Loop Recovery and Selectivity}
\label{app:online_eval}

Across the $13$-arm prospective streaming evaluation on \textsc{4B-RL} (Tables~\ref{tab:app_full_stream}--\ref{tab:app_controls}), default \anchorpreempt{}, Single-frame, and Strict single-frame exhibit zero uncleared control outcome discrepancies vs.\ monitor only (Pure-Visual AP and Strict each have $1$ uncleared control discrepancy: \texttt{libero\_goal/8}, state $39$, \textsc{s43}), larger intra-turn gains in \texttt{libero\_object} coincide with longer turn-boundary delays ($47.4$ vs.\ $31.7$ steps in non-Object), and frozen visual targeting outperforms frequency-matched random clearing and calibrated pixel differencing.

\begin{table}[!ht]
\centering
\caption{\textbf{Full $13$-arm closed-loop task successes and episode clears on \textsc{4B-RL} (\textsc{s43}/\textsc{s44}, Table~\ref{tab:stream}).} Protected $680 = \text{Static } 160 + \text{Non-Geom } 240 + \text{Geom } 280$. Applied reports the shared $131$-slip matched intersection across non-Native controllers (Native uses its own $132$ applied slips; on Pure-Visual AP's own $132$ realized injections, recovery is $87/132{=}65.9\%$).}
\label{tab:app_full_stream}
\footnotesize
\setlength{\tabcolsep}{2.4pt}
\renewcommand{\arraystretch}{1.04}
\begin{tabularx}{\textwidth}{@{}>{\raggedright\arraybackslash}Xrrrrrr@{}}
\toprule
& \multicolumn{4}{c}{Task successes (count, $\%$)} & \multicolumn{2}{c}{Episode clears} \\
\cmidrule(lr){2-5}\cmidrule(lr){6-7}
Online controller & Sched.\ ($140$) & Applied ($n/N$, $\%$) & Intact ($140$) & Static ($160$) & Intact & Static (Prot.\ $680$) \\
\midrule
Native (no checks) & $18$ ($12.9$) & $12/132$ ($9.1$) & $118$ ($84.3$) & $121$ ($75.6$) & $0/140$ & $0/160$ ($0/680$) \\
Monitor only & $17$ ($12.1$) & $12/131$ ($9.2$) & $119$ ($85.0$) & $120$ ($75.0$) & $0/140$ & $0/160$ ($0/680$) \\
Turn-bdy Warning & $36$ ($25.7$) & $31/131$ ($23.7$) & $119$ ($85.0$) & $118$ ($73.8$) & $21/140$ & $33/160$ ($135/680$) \\
Turn-bdy Single-frame & $40$ ($28.6$) & $35/131$ ($26.7$) & $118$ ($84.3$) & $115$ ($71.9$) & $9/140$ & $25/160$ ($119/680$) \\
Turn-bdy Anchor-delta & $40$ ($28.6$) & $35/131$ ($26.7$) & $119$ ($85.0$) & $119$ ($74.4$) & $6/140$ & $14/160$ ($86/680$) \\
\midrule
Intra-turn Halt only & $21$ ($15.0$) & $15/131$ ($11.5$) & -- & -- & -- & -- \\
Intra-turn Warning & $87$ ($62.1$) & $81/131$ ($61.8$) & $112$ ($80.0$) & $112$ ($70.0$) & $23/140$ & $44/160$ (--) \\
Intra-turn 2-streak & $75$ ($53.6$) & $69/131$ ($52.7$) & $117$ ($83.6$) & $117$ ($73.1$) & $19/140$ & $32/160$ (--) \\
Intra-turn Single-frame & $86$ ($61.4$) & $81/131$ ($61.8$) & $114$ ($81.4$) & $111$ ($69.4$) & $18/140$ & $40/160$ (--) \\
Intra-turn Strict single & $87$ ($62.1$) & $82/131$ ($62.6$) & $117$ ($83.6$) & $113$ ($70.6$) & $11/140$ & $33/160$ (--) \\
Pure-Visual Strict single & $89$ ($63.6$) & $84/131$ ($64.1$) & $117$ ($83.6$) & $113$ ($70.6$) & $9/140$ & $25/160$ (--) \\
\anchorpreempt{} ($12$ st.) & \auditdelta{90} ($64.3$) & \auditdelta{85/131} ($64.9$) & $119$ ($85.0$) & $119$ ($74.4$) & $8/140$ & $16/160$ (--) \\
Pure-Visual \anchorpreempt{} & \auditdelta{92} ($65.7$) & \auditdelta{87/131} ($66.4$) & $118$ ($84.3$) & $120$ ($75.0$) & \auditdelta{4/140} & \auditdelta{7/160} (--) \\
\bottomrule
\end{tabularx}
\end{table}

\begin{table}[ht]
\centering
\caption{\textbf{Paired online contrasts for \anchorpreempt{} (AP) across timing, detectors, suites, unseen tasks, and controls (\textsc{4B-RL}).} Each row gives AP minus baseline (pp). Pooled controls ($N{=}300$) combine Intact ($140$) and Static ($160$); negative $\Delta$ in Panel~C indicates fewer clears. Detection before termination on $131$ shared applied slips: AP $131/131$ ($11.5$ st.), Strict single $131/131$ ($11.1$ st.), 2-streak $129/131$ ($23.9$ st.), Turn-bdy Anchor $129/131$ ($37.6$ st.).}
\label{tab:app_intra}
\footnotesize
\setlength{\tabcolsep}{2.8pt}
\renewcommand{\arraystretch}{1.02}
\begin{tabular*}{\textwidth}{@{\extracolsep{\fill}}llrrrrr@{}}
\toprule
Cohort / subset & Baseline & $N$ & Base ($\%$) & AP ($\%$) & $\Delta$ [$95\%$ CI] (pp) & Exact $p$ \\
\midrule
\apppanel{7}{A. Post-slip success by timing, clearing, detector, and seed}
Scheduled & Turn-boundary anchor & $140$ & $28.6$ & $64.3$ & \auditdelta{+35.7} $[+23.5,+48.1]$ & $1.05{\times}10^{-5}$ \\
Applied & Turn-boundary anchor & $131$ & $26.7$ & $64.9$ & \auditdelta{+38.2} $[+25.4,+51.0]$ & $1.05{\times}10^{-5}$ \\
Scheduled & Halt only (same trigger) & $140$ & $15.0$ & $64.3$ & \auditdelta{+49.3} $[+34.9,+62.3]$ & $3.70{\times}10^{-6}$ \\
Scheduled & Intra-turn warning & $140$ & $62.1$ & $64.3$ & $+2.1$ & $0.594$ \\
Scheduled & Intra-turn single-frame & $140$ & $61.4$ & $64.3$ & $+2.9$ & $0.398$ \\
Scheduled & Intra-turn 2-streak & $140$ & $53.6$ & $64.3$ & $+10.7$ & $0.0619$ \\
Applied & Intra-turn 2-streak & $131$ & $52.7$ & $64.9$ & \auditdelta{+12.2} & $0.0424$ \\
Scheduled & Strict single-frame & $140$ & $62.1$ & $64.3$ & $+2.1$ & $0.684$ \\
Seed \textsc{s43} (Scheduled) & Turn-boundary anchor & $70$ & $30.0$ & $68.6$ & $+38.6$ & $3.4{\times}10^{-4}$ \\
Seed \textsc{s44} (Scheduled) & Turn-boundary anchor & $70$ & $27.1$ & $60.0$ & $+32.9$ & $1.5{\times}10^{-5}$ \\
\midrule
\apppanel{7}{B. Scheduled recovery by LIBERO suite and probe-unseen task splits (vs.\ Turn-boundary anchor)}
Spatial & Turn-boundary anchor & $15$ & $6.7$ & $33.3$ & $+26.7$ & $0.250$ \\
Object & Turn-boundary anchor & $49$ & $18.4$ & $89.8$ & \auditdelta{+71.4} & $0.0020$ \\
Goal & Turn-boundary anchor & $31$ & $45.2$ & $51.6$ & $+6.5$ & $0.750$ \\
Long (\texttt{libero\_10}) & Turn-boundary anchor & $45$ & $35.6$ & $55.6$ & $+20.0$ & $0.0625$ \\
Excluding Object & Turn-boundary anchor & $91$ & $34.1$ & $50.5$ & \auditdelta{+16.5} $[+6.9,+25.9]$ & $0.00854$ \\
Probe-unseen \textsc{ID-val} ($6$ tasks) & Turn-boundary anchor & $26$ & $15.4$ & $65.4$ & $+50.0$ (clr.\ $1/50$) & -- \\
Unseen by fit (\textsc{cal+val}, $12$ tasks) & Turn-boundary anchor & $47$ & $14.9$ & $59.6$ & $+44.7$ (clr.\ $5/95$) & -- \\
\midrule
\apppanel{7}{C. Episode-level clearing frequency on pooled controls ($N{=}300$) and static controls ($N{=}160$)}
Pooled controls & Intra-turn warning & $300$ & $22.3$ & $8.0$ & \auditdelta{-14.3} $[-24.4,-5.9]$ & $0.00187$ \\
Static controls & Intra-turn warning & $160$ & $27.5$ & $10.0$ & \auditdelta{-17.5} $[-26.9,-9.4]$ & $0.00027$ \\
Pooled controls & Intra-turn single-frame & $300$ & $19.3$ & $8.0$ & \auditdelta{-11.3} $[-20.0,-4.0]$ & $0.00562$ \\
Pooled controls & Intra-turn 2-streak & $300$ & $17.0$ & $8.0$ & $-9.0\;[-18.6,-0.9]$ & $0.0639$ \\
Pooled controls & Strict single-frame & $300$ & $14.7$ & $8.0$ & \auditdelta{-6.7} $[-13.5,-1.0]$ & $0.0488$ \\
Static controls & Strict single-frame & $160$ & $20.6$ & $10.0$ & \auditdelta{-10.6} $[-20.6,-1.9]$ & $0.0469$ \\
\bottomrule
\end{tabular*}

\vspace{5pt}
\begin{tabular*}{\textwidth}{@{\extracolsep{\fill}}lrrrrrrrrr@{}}
\toprule
\apppanel{10}{D. Paired pooled-control outcome audit vs.\ Monitor only ($239/300$; control success vs.\ AP: $p \ge 0.1628$ across all arms)}
& \multicolumn{4}{c}{Cleared episodes} & \multicolumn{4}{c}{Uncleared episodes} & \\
\cmidrule(lr){2-5}\cmidrule(lr){6-9}
Controller & Both ok & Harm & Resc. & Both fail & Both ok & Mon1/Arm0 & Mon0/Arm1 & Both fail & Total ($/300$) \\
\midrule
Intra-turn warning & $32$ & $16$ & $1$ & $18$ & $187$ & $4$ & $4$ & $38$ & $224$ \\
Intra-turn 2-streak & $33$ & $4$ & $1$ & $13$ & $196$ & $6$ & $4$ & $43$ & $234$ \\
Single-frame & $10$ & $15$ & $1$ & $32$ & $214$ & $0$ & $0$ & $28$ & $225$ \\
Strict single-frame & $4$ & $11$ & $2$ & $27$ & $224$ & $0$ & $0$ & $32$ & $230$ \\
\anchorpreempt{} & $3$ & \auditdelta{3} & \auditdelta{2} & $16$ & $233$ & $0$ & $0$ & $43$ & \auditdelta{238} \\
\bottomrule
\end{tabular*}
\end{table}

\begin{table}[!ht]
\centering
\caption{\textbf{Pure-Visual \anchorpreempt{} paired contrasts (\textsc{4B-RL}, $140$ Dropped / $300$ Pooled controls, Table~\ref{tab:stream}C).} Pure-Visual AP attains $79.3\%$ pooled control success ($11/300{=}3.7\%$ clears; $1/289$ uncleared control discrepancy vs.\ Monitor only on Static \texttt{libero\_goal/8}, state $39$, \textsc{s43}: Monitor $0$, Pure-Visual AP $1$; PV-Strict shows the same $1/266$ case) with mean overhead $1.41$ checks ($180$ ms) on dropped runs and $5.70$ checks ($548$ ms) on control runs.}
\label{tab:app_pure_visual}
\footnotesize
\setlength{\tabcolsep}{3.5pt}
\renewcommand{\arraystretch}{1.05}
\begin{tabularx}{\textwidth}{@{}>{\raggedright\arraybackslash}Xrrr@{}}
\toprule
Baseline (control clears $\%$) & Pure $-$ Base Drop $\Delta$ [$95\%$ CI] ($p$) & Pure $-$ Base Clears $\Delta$ [$95\%$ CI] & Clears $p$ (ratio) \\
\midrule
Monitor only ($0.0$) & \auditdelta{+53.6} $[+39.4,+67.1]$ ($7.2{\times}10^{-7}$) & $+3.7$ ($11$ vs.\ $0$) & -- \\
Turn-bdy Anchor ($6.7$) & $+37.1$ ($1.6{\times}10^{-5}$) & $-3.0\;[-6.9,+0.3]$ & $0.172$ ($1.8{\times}$) \\
Intra Warning ($22.3$) & $+3.6\;[-2.2,+9.7]$ ($0.366$) & \auditdelta{-18.7} $[-28.7,-10.1]$ & $5.0{\times}10^{-5}$ ($6.1{\times}$) \\
Intra Single ($19.3$) & $+4.3\;[-1.3,+9.7]$ ($0.213$) & \auditdelta{-15.7} $[-25.9,-7.0]$ & $9.8{\times}10^{-4}$ ($5.3{\times}$) \\
Intra 2-streak ($17.0$) & \auditdelta{+12.1} $[+2.0,+22.4]$ ($0.041$) & \auditdelta{-13.3} $[-22.3,-5.7]$ & $0.00106$ ($4.6{\times}$) \\
Intra Strict ($14.7$) & $+3.6\;[-2.7,+10.7]$ ($0.426$) & \auditdelta{-11.0} $[-19.2,-4.0]$ & $0.00598$ ($4.0{\times}$) \\
Pure-Vis.\ Strict ($11.3$) & $+2.1\;[-2.1,+6.3]$ ($0.508$) & \auditdelta{-7.7} $[-14.7,-1.8]$ & $0.0269$ ($3.1{\times}$; $2$ vs.\ $10$ harmful clears) \\
Default AP ($8.0$) & $+1.4\;[-2.7,+5.5]$ ($0.727$) & \auditdelta{-4.3} $[-8.1,-1.3]$ & $0.0156$ ($2.2{\times}$) \\
\bottomrule
\end{tabularx}
\end{table}

\FloatBarrier
\begin{table}[!ht]
\centering
\caption{\textbf{Auxiliary streaming controls: frequency-matched random clearing and pixel differencing (\textsc{4B-RL}).} ``Anchor-delta'' here denotes the turn-boundary controller ($\le 4$ checks/episode). Frequency-matched random clearing matches Anchor-delta's total clearing count ($136$ clears each across $N{=}280$); development rollouts ($N{=}58$, states $7$--$9$, \textsc{s42}) compare against calibrated two-regime pixel differencing.}
\label{tab:app_controls}
\footnotesize
\setlength{\tabcolsep}{4.5pt}
\renewcommand{\arraystretch}{1.05}
\begin{tabularx}{\textwidth}{@{}Xlrr@{}}
\toprule
Cohort / endpoint & Controller & Success & Anchor-delta gain [$95\%$ CI] (pp) \\
\midrule
Prospective Joint ($N{=}280$) & Freq.-matched Random & $141/280$ ($50.4\%$) & \auditdelta{+6.4} $[+3.3,+9.6]$ (Holm $p{=}0.0051$) \\
Prospective Joint ($N{=}280$) & Frozen Anchor-delta & $159/280$ ($56.8\%$) & Reference \\
Prospective Dropped ($N{=}140$) & Freq.-matched Random & $29/140$ ($20.7\%$) & \auditdelta{+7.9} $[+2.8,+13.3]$ (raw $p{=}0.0156$) \\
Prospective Dropped ($N{=}140$) & Frozen Anchor-delta & $40/140$ ($28.6\%$) & Reference \\
\midrule
Development Dropped ($N{=}58$) & \textsc{Pixel-Split} & $10/58$ ($17.2\%$) & \auditdelta{+25.9} ($p{=}0.0072$) \\
Development Dropped ($N{=}58$) & Monitor only & $11/58$ ($19.0\%$) & $+24.1$ ($p{=}0.0120$) \\
Development Dropped ($N{=}58$) & Warning-blind Anchor-delta & $24/58$ ($41.4\%$) & $+1.7$ ($p{=}1.000$) \\
Development Dropped ($N{=}58$) & Frozen Anchor-delta & $25/58$ ($43.1\%$) & Reference \\
\bottomrule
\end{tabularx}
\end{table}

\subsection{Physics Drops and Cross-Model Transfer}
\label{app:online_transfer}

To test generalization without retraining or threshold recalibration, Tables~\ref{tab:app_moving_online}--\ref{tab:app_cross_online} evaluate uniform random-phase MuJoCo physics drops across all $12$ polling phases, perturbation-weighted expected success $E(w_{\text{assign}})$ with breakeven weights $w^\star$, independent blind confirmation on newly unsealed states $43$--$45$ (Scheduled and all-candidate ITT), and zero-shot cross-scale (\textsc{27B-RL}) and cross-family (\captain{}) transfer reusing the frozen \textsc{4B-RL} visual probe under Pure-Visual Equation~\eqref{eq:trigger}.

\begin{table}[ht]
\centering
\caption{\textbf{Complete $8$-arm uniform random-phase MuJoCo physics drops (\textsc{4B-RL}, \textsc{s43}/\textsc{s44}, Table~\ref{tab:transfer}).} Gravity drops inject at post-anchor step $12+\phi_i$ ($\phi_i \in \{0,\dots,11\}$); Delay lists mean / median steps among detected slips.}
\label{tab:app_moving_online}
\footnotesize
\setlength{\tabcolsep}{2.6pt}
\renewcommand{\arraystretch}{1.05}
\begin{tabularx}{\textwidth}{@{}>{\raggedright\arraybackslash}Xrrrrrr@{}}
\toprule
Controller & App.\ ($117$) & $\phi_i{\neq}0$ ($109$) & Sched.\ ($140$) & Det.\ ($117$) & Delay & AP $-$ Ctrl App.\ [$95\%$ CI] ($p$) \\
\midrule
Monitor only & $31$ ($26.5$) & $30$ ($27.5$) & $46$ ($32.9$) & $93$ ($79.5$) & $6.9$/$7.0$ & \auditdelta{+34.2} $[+21.2,+47.9]$ ($1.5{\times}10^{-5}$) \\
Halt only & $34$ ($29.1$) & $33$ ($30.3$) & $49$ ($35.0$) & $93$ ($79.5$) & $6.9$/$7.0$ & \auditdelta{+31.6} $[+19.1,+44.8]$ ($6.1{\times}10^{-5}$) \\
Turn-bdy Anchor & $49$ ($41.9$) & $45$ ($41.3$) & $65$ ($46.4$) & $88$ ($75.2$) & $26.4$/$26$ & \auditdelta{+18.8} $[+7.2,+31.6]$ ($0.0088$) \\
Warning & $65$ ($55.6$) & $59$ ($54.1$) & $78$ ($55.7$) & $93$ ($79.5$) & $10.4$/$10$ & $+5.1\;[-2.5,+13.6]$ ($0.324$) \\
2-streak warning & $64$ ($54.7$) & $59$ ($54.1$) & $79$ ($56.4$) & $91$ ($77.8$) & $20.2$/$20$ & $+6.0\;[-0.8,+13.6]$ ($0.173$) \\
Single-frame & $67$ ($57.3$) & $60$ ($55.0$) & $81$ ($57.9$) & $93$ ($79.5$) & $7.4$/$7.0$ & $+3.4\;[-2.6,+9.7]$ ($0.438$) \\
Strict single & $67$ ($57.3$) & $61$ ($56.0$) & $83$ ($59.3$) & $92$ ($78.6$) & $8.7$/$7.5$ & $+3.4\;[-2.5,+9.7]$ ($0.438$) \\
\anchorpreempt{} & \auditdelta{71} ($60.7$) & \auditdelta{64} ($58.7$) & \auditdelta{88} ($62.9$) & $93$ ($79.5$) & $6.9$/$7.0$ & $\phi_i{\neq}0$ vs.\ Mon.: $+31.2$ ($1.2{\times}10^{-4}$) \\
\bottomrule
\end{tabularx}
\end{table}

\begin{table}[ht]
\centering
\caption{\textbf{Perturbation-weighted expected success $E(w_{\text{assign}})$ and paired Mix$_{10}$ breakeven contrasts (\textsc{4B-RL}).} Combines Scheduled Dropped ($140$) or Random-Phase Physics ($140$) with Pooled controls ($300$) at perturbation-assignment weight $w_{\text{assign}}$; $w^\star$ is the breakeven weight.}
\label{tab:app_mix_breakeven}
\footnotesize
\setlength{\tabcolsep}{3.5pt}
\renewcommand{\arraystretch}{1.04}
\begin{tabular*}{\textwidth}{@{\extracolsep{\fill}}lrrrrrr@{}}
\toprule
Controller & Controls ($300$) & $w_{\text{assign}}{=}5\%$ & $w_{\text{assign}}{=}10\%$ & $w_{\text{assign}}{=}20\%$ & $w_{\text{assign}}{=}30\%$ & $w_{\text{assign}}{=}50\%$ \\
\midrule
\apppanel{7}{A. Expected overall success $E(w_{\text{assign}})$ ($\%$) with Scheduled Dropped ($140$)}
Monitor only & $79.7$ & $76.3$ & $72.9$ & $66.2$ & $59.4$ & $45.9$ \\
Turn-bdy Anchor & $79.3$ & $76.8$ & $74.3$ & $69.2$ & $64.1$ & $54.0$ \\
Warning & $74.7$ & $74.0$ & $73.4$ & $72.2$ & $70.9$ & $68.4$ \\
2-streak warning & $78.0$ & $76.8$ & $75.6$ & $73.1$ & $70.7$ & $65.8$ \\
Single-frame & $75.0$ & $74.3$ & $73.6$ & $72.3$ & $70.9$ & $68.2$ \\
Strict single & $76.7$ & $75.9$ & $75.2$ & $73.8$ & $72.3$ & $69.4$ \\
\anchorpreempt{} & $79.3$ & \auditdelta{78.6} & \auditdelta{77.8} & \auditdelta{76.3} & \auditdelta{74.8} & \auditdelta{71.8} \\
\midrule
\apppanel{7}{B. Expected overall success $E(w_{\text{assign}})$ ($\%$) with Random-Phase Physics ($140$)}
Monitor only & $79.7$ & $77.3$ & $75.0$ & $70.3$ & $65.6$ & $56.3$ \\
Turn-bdy Anchor & $79.3$ & $77.7$ & $76.0$ & $72.8$ & $69.5$ & $62.9$ \\
Warning & $74.7$ & $73.7$ & $72.8$ & $70.9$ & $69.0$ & $65.2$ \\
2-streak warning & $78.0$ & $76.9$ & $75.8$ & $73.7$ & $71.5$ & $67.2$ \\
Single-frame & $75.0$ & $74.1$ & $73.3$ & $71.6$ & $69.9$ & $66.4$ \\
Strict single & $76.7$ & $75.8$ & $74.9$ & $73.2$ & $71.5$ & $68.0$ \\
\anchorpreempt{} & $79.3$ & \auditdelta{78.5} & \auditdelta{77.7} & \auditdelta{76.0} & \auditdelta{74.4} & \auditdelta{71.1} \\
\bottomrule
\end{tabular*}

\vspace{6pt}
\begin{tabular*}{\textwidth}{@{\extracolsep{\fill}}llrrrr@{}}
\toprule
\apppanel{6}{C. Paired Mix$_{10}$ ($w_{\text{assign}}{=}10\%$) whole-task cluster-bootstrap contrasts (\anchorpreempt{} $-$ Baseline)}
Regime & Baseline & Mix$_{10}$ $\Delta$ (pp) & $95\%$ CI (pp) & Exact $p$ & Breakeven $w^\star$ \\
\midrule
Scheduled Dropped & Monitor only & \auditdelta{+4.91} & $[+2.98,+6.67]$ & $9.9{\times}10^{-5}$ & $0.64\%$ \\
Scheduled Dropped & Turn-bdy Anchor-delta & \auditdelta{+3.57} & $[+1.83,+5.24]$ & $7.0{\times}10^{-4}$ & $0.0\%$ \\
Random-Phase Physics & Monitor only & \auditdelta{+2.70} & $[+1.10,+4.23]$ & $0.0035$ & $1.10\%$ \\
Random-Phase Physics & Turn-bdy Anchor-delta & \auditdelta{+1.64} & $[+0.20,+3.11]$ & $0.043$ & $0.0\%$ \\
Random-Phase Physics & Intra-turn Warning & $+4.91$ & $[-0.02,+10.95]$ & $0.102$ & $0.0\%$ \\
\bottomrule
\end{tabular*}
\end{table}

\begin{table}[ht]
\centering
\caption{\textbf{Independent blind confirmation on newly unsealed initial states $43$--$45$ (\textsc{4B-RL}, Table~\ref{tab:transfer}).} Frozen controllers run without retraining or recalibration across Scheduled ($N{=}142$) and all-candidate ITT ($N{=}240$, including $98$ ineligible runs).}
\label{tab:app_blind_split}
\footnotesize
\setlength{\tabcolsep}{4pt}
\renewcommand{\arraystretch}{1.04}
\begin{tabular*}{\textwidth}{@{\extracolsep{\fill}}lrrrr@{}}
\toprule
\apppanel{5}{A. Scheduled ($N{=}142$) and realized Applied outcomes (per-controller applied denominator shown)}
Frozen controller & Drop success & Applied success & Intact success & Intact clears \\
\midrule
Monitor only & $15/142$ ($10.6\%$) & $12/137$ ($8.8\%$) & $117/142$ ($82.4\%$) & $0/142$ ($0.0\%$) \\
Turn-boundary anchor & $40/142$ ($28.2\%$) & $37/137$ ($27.0\%$) & $119/142$ ($83.8\%$) & $9/142$ ($6.3\%$) \\
Intra-turn warning & $82/142$ ($57.7\%$) & $78/136$ ($57.4\%$) & $115/142$ ($81.0\%$) & $28/142$ ($19.7\%$) \\
Strict single-frame & $74/142$ ($52.1\%$) & $71/136$ ($52.2\%$) & $115/142$ ($81.0\%$) & $13/142$ ($9.2\%$) \\
Pure-Visual AP & $82/142$ ($57.7\%$) & $80/139$ ($57.6\%$) & $116/142$ ($81.7\%$) & $12/142$ ($8.5\%$) \\
\anchorpreempt{} & \auditdelta{83/142} ($58.5\%$) & \auditdelta{79/136} ($58.1\%$) & $119/142$ ($83.8\%$) & \auditdelta{11/142} ($7.7\%$) \\
\bottomrule
\end{tabular*}

\vspace{6pt}
\begin{tabular*}{\textwidth}{@{\extracolsep{\fill}}lrrr@{}}
\toprule
\apppanel{4}{B. All-candidate ITT outcomes out of $240$ ($\%$)}
Frozen controller & ITT Drop success & ITT Intact success & ITT Intact clears \\
\midrule
Monitor only & $89$ ($37.1$) & $191$ ($79.6$) & $0$ ($0.0$) \\
Turn-boundary anchor & $112$ ($46.7$) & $191$ ($79.6$) & $18$ ($7.5$) \\
Intra-turn warning & $149$ ($62.1$) & $182$ ($75.8$) & $61$ ($25.4$) \\
Strict single-frame & $144$ ($60.0$) & $185$ ($77.1$) & $36$ ($15.0$) \\
Pure-Visual AP & $152$ ($63.3$) & $186$ ($77.5$) & \auditdelta{19} ($7.9$) \\
\anchorpreempt{} & \auditdelta{153} ($63.8$) & $189$ ($78.8$) & $25$ ($10.4$) \\
\bottomrule
\end{tabular*}

\vspace{6pt}
\begin{tabular*}{\textwidth}{@{\extracolsep{\fill}}lrrrr@{}}
\toprule
\apppanel{5}{C. Paired blind contrasts (\anchorpreempt{} $-$ Baseline): Scheduled, ITT clears, and ITT Mix$_{10}$ ($w_{\text{assign}}{=}10\%$)}
Baseline & Scheduled / ITT clears ($p$) & ITT Mix$_{10}$ $\Delta$ (pp) & $95\%$ CI (pp) & Breakeven $w^\star$ \\
\midrule
Monitor only & Sched.\ \auditdelta{+47.9} pp ($2.0{\times}10^{-5}$) & $+1.92$ & $[-1.46,+4.96]$ & $3.03\%$ \\
Turn-boundary anchor & -- & $+0.96$ & $[-2.17,+4.04]$ & $4.65\%$ \\
Intra-turn warning & ITT clears \auditdelta{-15.0} pp ($0.0109$) & $+2.79$ & $[-1.67,+7.92]$ & $0.0\%$ \\
\midrule
\multicolumn{5}{@{}p{\textwidth}@{}}{\raggedright\textit{Blind live-serving parity:} End-to-end serving yields $3$--$5/382$ (${\sim}1\%$) uncleared decoding divergences across arms vs.\ Monitor only (AP: $4/382$; zeroing all four preserves $+47.2$ pp Scheduled gain). Pure-Visual AP attains $+47.2$ pp Scheduled gain ($p{=}1.5{\times}10^{-5}$) and $+0.75$ pp ITT Mix$_{10}$.} \\
\bottomrule
\end{tabular*}
\end{table}

\begin{table}[ht]
\centering
\caption{\textbf{Zero-shot cross-scale and cross-family online \anchorpreempt{} statistics (Table~\ref{tab:cross_online}).} Pure-Visual Eq.~\eqref{eq:trigger} reuses the frozen \textsc{4B-RL} vision probe and original thresholds ($\theta{=}7.0489$, $\tau_f{=}-9.6244$, poll every $12$ steps, $\le 12$ polls, $\le 1$ clear) on matched confirmed-grasp prefixes.}
\label{tab:app_cross_online}
\footnotesize
\setlength{\tabcolsep}{2.2pt}
\renewcommand{\arraystretch}{1.05}
\begin{tabularx}{\textwidth}{@{}>{\raggedright\arraybackslash}Xlrrrrrrr@{}}
\toprule
Model ($N$, tasks) & Arm & Drop ($\%$) & Intact ($\%$) & Int.\ clr. & Det.\ (steps) & AP $-$ Mon.\ [$95\%$ CI] ($p$) & Drop H/R & Int.\ H/R \\
\midrule
\textsc{27B-RL} ($64$, $29$) & Monitor only & $14$ ($21.9$) & $60$ ($93.8$) & $0$ ($0.0$) & $63$ ($12.0$) & -- & -- & -- \\
\textsc{27B-RL} ($64$, $29$) & Pure-Visual AP & \auditdelta{48} ($75.0$) & $60$ ($93.8$) & \auditdelta{0} ($0.0$) & $63$ ($12.0$) & \auditdelta{+53.1} $[+31.8,+72.7]$ ($1.2{\times}10^{-4}$) & $4$ / $38$ & \auditdelta{0} / $0$ \\
\midrule
\captain{} ($89$, $25$) & Monitor only & $60$ ($67.4$) & $77$ ($86.5$) & $0$ ($0.0$) & $89$ ($12.0$) & -- & -- & -- \\
\captain{} ($89$, $25$) & Pure-Visual AP & \auditdelta{72} ($80.9$) & $78$ ($87.6$) & $5$ ($5.6$) & $89$ ($12.1$) & \auditdelta{+13.5} $[+3.7,+23.9]$ ($0.024$) & $4$ / $16$ & \auditdelta{0} / $0$ \\
\midrule
\multicolumn{9}{@{}p{\textwidth}@{}}{\raggedright\textit{Column key \& compatibility:} H/R denotes paired Harmful / Rescue outcomes vs.\ Monitor only among cleared episodes. Offline \textsc{4B-RL} probe on \captain{} ($N{=}89$, zero fitting): Single-frame AUROC $0.9915$, Anchor-delta AUROC $1.0000$ ($89/89$ recall, $0/89$ static FP). Uncleared parity: \textsc{27B-RL} $0/64$ Intact, $0/1$ Dropped diffs; \captain{} $1/84$ Intact diff (\texttt{libero\_goal/9}, s$0$: Mon.\ $0$, AP $1$, unattributed to clearing) and $0/5$ cleared harm.} \\
\bottomrule
\end{tabularx}
\end{table}

\FloatBarrier
\section{Online Failure Analysis}
\label{app:failures}

\paragraph{Post-clear recovery failures occur after detection.}
Table~\ref{tab:app_failures} audits every held-out episode on verifier-unseen \textsc{4B-RL} seeds where \anchorpreempt{} either fails to recover an injected slip or triggers a clear during pooled control rollouts. Every applied scheduled slip ($131/131$) is detected before episode termination ($127/131$ within $15$ steps, median $187$ steps remaining at preemption), so zero residual failures stem from missed detection; instead, all $46$ failed recoveries reach the suite step limit. In $35/46$ ($76.1\%$) of these failures, the cleared policy opens the gripper after preemption and executes a fresh grasp closure that re-establishes \texttt{holding=True} in public telemetry, yet still exhausts its remaining budget before completing placement, concentrated in multi-subgoal (\texttt{libero\_10}, $13$) and spatially constrained (\texttt{libero\_spatial}, $10$; \texttt{libero\_goal}, $9$) tasks rather than single-object pick-and-place (\texttt{libero\_object}, $3$). In the remaining $11/46$ ($23.9\%$) failures, no post-clear grasp closure establishes \texttt{holding=True} near clutter or workspace boundaries. Under uniform random-phase MuJoCo drops, $43/46$ ($93.5\%$) failures likewise follow pre-termination preemption, while $21/24$ ($87.5\%$) non-preempted drops occur late near release or retain finger contact and succeed.

\paragraph{Pooled-control clears: trigger sources versus paired outcomes.}
Across the $300$ pooled control episodes ($140$ intact and $160$ static), \anchorpreempt{} triggers $24$ clears ($16/24$ in \texttt{libero\_10}): $14$ from turn-boundary warning fallbacks when public telemetry reports a closed-gripper warning without an active anchor, and $10$ from intra-turn motion polling. Cross-tabulating trigger source against paired outcome versus Monitor only (Table~\ref{tab:app_failures}C) shows that $19/24$ ($79.2\%$) leave task success unchanged ($12$ warning fallback: $2$ succeed, $10$ fail; $7$ intra-turn: $1$ succeeds, $6$ fail), $2/24$ ($8.3\%$) rescue genuine unperturbed grasp failures ($1$ warning fallback, $z{=}+10.65$; $1$ intra-turn, $\Delta z{=}18.36, z{=}+8.08$), and $3/24$ ($12.5\%$, or $3/300{=}1.0\%$ of all controls) convert a monitor-only success into failure ($2$ borderline intra-turn crossings with negative raw empty logits $z{=}-2.32, -5.11$ and $1$ warning-fallback restart hitting the horizon).

\begin{table}[ht]
\centering
\caption{\textbf{Trace-level failure and control-clear audit for \anchorpreempt{} (\textsc{4B-RL}, \textsc{s43}/\textsc{s44}).} Each panel uses its own denominator; Panel~C cross-tabulates all $24$ pooled-control clears by trigger source and paired outcome against Monitor only ($3/300{=}1.0\%$ harmful).}
\label{tab:app_failures}
\footnotesize
\setlength{\tabcolsep}{4pt}
\renewcommand{\arraystretch}{1.05}
\begin{tabularx}{\textwidth}{@{}>{\raggedright\arraybackslash}Xrrl@{}}
\toprule
Failure category & Count & Share ($\%$) & Suite / physical context \\
\midrule
\apppanel{4}{A. Standard applied drops: $46$ failures among $131$ injected slips ($0/46$ missed detection; $98$--$429$ st.\ left)}
Fresh grasp closure (\texttt{holding=True} after post-clear open), step limit & \auditdelta{35/46} & \auditdelta{76.1} & \texttt{libero\_10} ($13$), \texttt{spatial} ($10$), \texttt{goal} ($9$), \texttt{object} ($3$) \\
No post-clear \texttt{holding=True} before step limit & $11/46$ & $23.9$ & Cluttered pose or repeated misses near boundaries \\
\midrule
\apppanel{4}{B. Random-phase physics drops: $46$ failures among $117$ injected slips ($71/117$ recovered)}
Preempted before end & $43/46$ & $93.5$ & $41/46$ ($89.1\%$) hit step limit ($2$ ended early: reply limit / invalid JSON); $93/117$ detected \\
Undetected drop ending in failure & $3/46$ & $6.5$ & Late drop near release ($21/24{=}87.5\%$ non-preempted succeed) \\
\bottomrule
\end{tabularx}

\vspace{6pt}
\begin{tabular*}{\textwidth}{@{\extracolsep{\fill}}lrrrr@{}}
\toprule
\apppanel{5}{C. Pooled controls: cross-tabulation of all $24$ cleared episodes among $300$ runs (paired outcome vs.\ Monitor only)}
Paired outcome & Warning fallback & Intra-turn polling & Total & Share ($\%$) \\
\midrule
Harmful clear (Monitor $1 \to$ AP $0$) & $1$ & $2$ & \auditdelta{3} & \auditdelta{12.5} \\
Beneficial rescue (Monitor $0 \to$ AP $1$) & $1$ & $1$ & $2$ & $8.3$ \\
Unchanged ($3$ both succeed, $16$ both fail) & $12$ & $7$ & $19$ & $79.2$ \\
\midrule
Total cleared episodes & $14$ & $10$ & $24$ & $100.0$ \\
\bottomrule
\end{tabular*}
\end{table}

\end{document}